\documentclass{article}

\usepackage[main, final]{neurips_2026}

\usepackage[utf8]{inputenc} %
\usepackage[T1]{fontenc}    %
\usepackage{hyperref}       %
\usepackage{url}            %
\usepackage{booktabs}       %
\usepackage{amsfonts}       %
\usepackage{nicefrac}       %
\usepackage{microtype}      %
\usepackage[dvipsnames]{xcolor} %

\usepackage{algorithmic}
\usepackage{algorithm}
\usepackage{amsmath}
\usepackage{amssymb}
\usepackage{mathtools}
\usepackage{amsthm}
\usepackage{booktabs}
\usepackage{colortbl}
\usepackage{multirow}
\usepackage{siunitx}
\usepackage{xcolor}
\definecolor{rowblue}{RGB}{220,235,247}
\usepackage{esvect}

\usepackage{wrapfig}
\usepackage{microtype}
\usepackage{graphicx}
\usepackage{subcaption}
\usepackage{booktabs}
\usepackage{hyperref}

\usepackage{aliascnt}
\usepackage[capitalize,noabbrev]{cleveref}

\theoremstyle{plain}
\newtheorem{theorem}{Theorem}[section]
\newaliascnt{proposition}{theorem}
\newtheorem{proposition}[proposition]{Proposition}
\aliascntresetthe{proposition}
\newaliascnt{lemma}{theorem}
\newtheorem{lemma}[lemma]{Lemma}
\aliascntresetthe{lemma}
\newaliascnt{corollary}{theorem}
\newtheorem{corollary}[corollary]{Corollary}
\aliascntresetthe{corollary}
\theoremstyle{definition}
\newaliascnt{definition}{theorem}

\aliascntresetthe{definition}
\newaliascnt{assumption}{theorem}
\newtheorem{assumption}[assumption]{Assumption}
\aliascntresetthe{assumption}
\theoremstyle{remark}
\newaliascnt{remark}{theorem}
\newtheorem{remark}[remark]{Remark}
\aliascntresetthe{remark}

\crefname{proposition}{Proposition}{Propositions}
\Crefname{proposition}{Proposition}{Propositions}
\crefname{lemma}{Lemma}{Lemmas}
\Crefname{lemma}{Lemma}{Lemmas}
\crefname{corollary}{Corollary}{Corollaries}
\Crefname{corollary}{Corollary}{Corollaries}
\crefname{definition}{Definition}{Definitions}
\Crefname{definition}{Definition}{Definitions}
\crefname{assumption}{Assumption}{Assumptions}
\Crefname{assumption}{Assumption}{Assumptions}
\crefname{remark}{Remark}{Remarks}
\Crefname{remark}{Remark}{Remarks}

\newif\ifdraft
\drafttrue
\ifdraft
\usepackage[dvipsnames]{xcolor}
\definecolor{blush}{rgb}{0.87, 0.36, 0.51}
\usepackage{xargs}
\newif\ifcomments
\commentstrue         %

\ifcomments
  \newcommand{\nik}[1]{%
    \textcolor{ForestGreen}{\textbf{Nik:} #1}%
  }
  \newcommand{\cc}[1]{%
    \textcolor{teal}{\textbf{CC:} #1}%
  }
  \newcommand{\lw}[1]{%
    \textcolor{red}{\textbf{LW:} #1}%
  }
\else
  \newcommand{\nik}[1]{}
  \newcommand{\cc}[1]{}
  \newcommand{\lw}[1]{}
\fi
\fi %

\usepackage{amsmath,amsfonts,amssymb,amsthm,bm,dsfont,mathtools}
\usepackage{nicefrac}
\usepackage{physics}
\usepackage{ bbold }

 \usepackage[textwidth=60pt]{todonotes}

\usepackage{bm}

\usepackage{enumitem}   
\usepackage{wrapfig}
\usepackage{cleveref}
\usepackage{float}
\usepackage{url}
\usepackage{upgreek}
\usepackage{tikz-cd}
\usepackage{physics}

\usepackage{graphicx}
\usepackage{subcaption}
\usepackage{caption}

\usepackage{adjustbox}

\newcommand{\cP}{\mathcal{P}}

\newcommand{\E}{\mathbb{E}}
\newcommand{\cT}{\mathcal{T}}

\newcommand{\cN}{\mathcal N}

\newcommand{\ps}[1]{\langle #1 \rangle}

\newcommand{\cH}{\mathcal{H}}
\newcommand{\cL}{\mathcal{L}}

\newcommand{\cS}{\mathcal{S}}

\newcommand{\1}{\mathbb{1}}

\renewcommand{\d}{\mathrm{d}}

\newcommand{\Hk}{\mathcal{H}}

\newcommand{\Var}{\mathop{\mathrm{Var}}\nolimits}

\newcommand{\R}{\mathbb{R}}

\renewcommand{\top}{\intercal}

\newcommand{\kB}{M}

 \definecolor{blush}{rgb}{0.87, 0.36, 0.51}

\newcommand{\fpi}{\vec{\pi}}
\newcommand{\fX}{\vec{X}}
\newcommand{\fpits}{\fpi_{t|\star}}
\newcommand{\fv}{\vec{v}}%
\newcommand{\fR}{R}

\newcommand{\cev}[1]{\reflectbox{$\vec{\reflectbox{\!$#1$}}$}}
\newcommand{\bpi}{\,\cev{\pi}}%
\newcommand{\bX}{\,\cev{X}}%

\newcommand{\bv}{\,\cev{v}}%

\newcommand{\Xs}{X_{\star}}
\newcommand{\xs}{x_{\star}}
\newcommand{\pis}{\pi_{\star}}

\newcommand{\coo}{m} %

\newcommand{\dspi}{W^{1,2}(\fpi_t)}

\newcommand{\tiH}{\widetilde \cH_t}
\newcommand{\tik}{\widetilde k_t}

\newcommand{\loss}{\mathcal{L}}
\newcommand{\vsol}[1][]{%
\hat{v}_{\if\relax\detokenize{#1}\relax
\lambda
\else
#1,\lambda
\fi}
}
\renewcommand{\coo}{\ell} %

\newif\ifmathreview
\mathreviewfalse
\definecolor{mathreviewnew}{RGB}{0,65,167}
\newcommand{\revnew}[1]{\ifmathreview{\color{mathreviewnew}#1}\else#1\fi}
\hypersetup{hidelinks}

\title{Stein Transport for Generative Data Augmentation}

\author{%
  Cl\'ementine Chazal\thanks{Equal contribution.} \\
  CREST, ENSAE, IP Paris \\
  Palaiseau, France \\
  \texttt{clementine.chazal@ensae.fr} \\
  \And
  Linfeng Wang\footnotemark[1] \\
  Department of Mathematics \\
  King's College London \\
  London, United Kingdom \\
  \texttt{linfeng.2.wang@kcl.ac.uk} \\
  \AND
  Nikolas N\"usken \\
  Department of Mathematics \\
  King's College London \\
  London, United Kingdom \\
  \texttt{nikolas.nusken@kcl.ac.uk} \\
  \And
  Anna Korba \\
  CREST, ENSAE, IP Paris \\
  Palaiseau, France \\
  \texttt{anna.korba@ensae.fr} \\
}

\hypersetup{
  pdftitle={Stein Transport for Generative Data Augmentation},
  pdfauthor={Cl\'ementine Chazal, Linfeng Wang, Anna Korba, Nik N\"usken}
}

\begin{document}

\maketitle

\begin{abstract}
Generating additional samples from limited observations is important when data acquisition or Monte Carlo simulation is costly.
We propose a nonparametric approach to generative modeling based on Stein operators and probability transport that learns from target samples alone.
Using an Ornstein--Uhlenbeck probability path, we derive a tractable conditional regression objective for learning the transport field, without evaluating the target density or its gradient.
Restricting the field to a reproducing kernel Hilbert space yields closed-form kernel ridge regression solutions at each time step, with deterministic, stochastic, and coordinatewise variants.
We establish convergence rates for the excess conditional Stein risk and show that the regression targets are noise-free given the augmented inputs, identifying a structural distinction from denoising score matching.
Experiments on Gaussian mixtures and Bayesian posterior emulation show effective generation in small-data regimes and greater robustness to hyperparameter choices than kernel score matching.
On tabular benchmarks, we obtain competitive downstream predictive performance and explore the use of generated samples for data augmentation.
\end{abstract}

\section{Introduction}

Generative modeling aims to produce new samples from a target probability distribution given a finite set of observations.
Recent progress in this area has been dominated by neural approaches such as diffusion models~\citep{ho2020denoising,song2020score} or flow matching~\citep{lipman2023flow,liu2023flow,albergo2023stochastic}. However, generative modeling is often  designed and studied in large-data regimes, where highly expressive neural architectures can be trained effectively. 
While very successful in large-scale settings such as image generation, these methods often require substantial training effort, careful architectural choices, and large datasets, which can limit their applicability in alternative scientific and statistical settings~\citep{kotelnikov2023tabddpm}. 

In this work, we focus on a different regime: generative modeling where the available number of samples from the target distribution is small or moderate. This situation arises naturally in scientific applications where data acquisition is expensive. 
For instance, one may wish to augment a limited dataset of observations in order to improve the stability or generalisation of predictive models~\citep{wang2025comprehensive}. This has recently led to the development of generative data augmentation, which scales datasets by obtaining synthetic labeled examples from a trained conditional generative model~\citep{yamaguchi2020effective,zheng2023toward,trabucco2023effective}. 
In Bayesian inference, generating posterior samples with Markov Chain Monte Carlo (MCMC)~\citep{roberts2004general} can be costly, motivating the use of generative models to produce additional samples.

We propose a kernel-based approach to generative modeling using Stein transport and probability paths.
Our aim is to learn a reusable sampler from a limited dataset, enabling the generation of additional synthetic observations for downstream tasks.
The kernel formulation provides explicit regularisation and reduces estimation of the transport field to solving linear systems at each time step.
Our method is inspired by recent developments in Stein transport for Bayesian inference~\citep{nusken2024stein}, where interacting particle systems are used to transform a reference distribution into a target distribution by solving a continuity equation driven by a Stein operator.
Previously developed Stein transport methods~\citep{nusken2024stein,liu2016stein} typically assume access to the target density or its gradient, which is standard in a Bayesian inference setting, but which makes them unsuitable for purely sample-based settings.

Conceptually, our method learns a transport field along an Ornstein--Uhlenbeck probability path, whose forward dynamics progressively transform the target distribution towards a Gaussian reference. We fit the action of the conditional Stein operator on this field to an explicit target derived from the path's Gaussian conditional densities. This yields a tractable regression objective using only target samples and added Gaussian noise. Whereas score matching estimates the marginal space score~\citep{song2020score}, our formulation learns the transport field through a regression involving its divergence and the conditional space score. 

\paragraph{Contributions.}
Our main contributions are as follows:
\begin{itemize}
    \item We introduce a Stein transport framework for generative modeling from target samples alone. Using an Ornstein--Uhlenbeck probability path, we derive a tractable conditional regression objective for learning the transport field.
    \item We derive closed-form estimators of the transport field in a reproducing kernel Hilbert space and develop deterministic and stochastic sampling algorithms. We also introduce vectorised variants that fit each component of the field through a separate scalar regression.
    \item We establish convergence rates for the excess conditional Stein risk at each fixed time. We also show that the regression targets are noise-free given the augmented inputs comprising the original and noised samples, and discuss this property in relation to denoising score matching.
    \item We evaluate the methods on Gaussian mixtures, Bayesian posterior emulation, and tabular data augmentation. The Gaussian mixture and posterior experiments show greater robustness to hyperparameter choices than kernel score matching. On tabular benchmarks, we obtain competitive downstream predictive performance and investigate the benefits of augmenting real data with generated samples.
\end{itemize}

The remainder of the paper presents the diffusion background and Stein transport formulation (\Cref{sec:gen_model,sec:learning_pb}), followed by the kernel algorithms (\Cref{sec:stein transport generative}), theoretical analysis (\Cref{sec:comparison}), and numerical experiments (\Cref{sec:experiments}).

\paragraph{Notation.}
Let $\cP(\R^d)$ denote the set of  probability measures  on $\R^d$.  We denote by $\gamma_d$ the standard Gaussian on $\R^d$. 
For any $\pi \in \cP(\R^d)$, $L^2(\pi)$ is the Hilbert space of (equivalence classes of) functions $f : \R^d \to \R$ such that $\int |f|^2  \, \d \pi < \infty$. 
We denote by $\Vert \cdot \Vert_{L^2(\pi)}$ and $\ps{\cdot,\cdot}_{L^2(\pi)}$ the norm and the inner product of $L^2(\pi)$. 
For vector-valued functions $g: \R^d \to \R^p$, we abuse the notation of $L^2(\pi)$ and claim $g \in L^2(\pi)$ if $g_i \in L^2(\pi)$ for all $i = 1, \ldots, p$ along with $ \|g \|^2_{L^2(\pi)} := \sum_{i=1}^p \|g_i \|^2_{L^2(\pi)}$. If $f: \R^d \to \R$ is differentiable, we denote by $\nabla f$ the gradient of $f$. For a vector-valued function $g: \R^d \to \R^d$, if $g_i$ is differentiable for all $i = 1, \cdots, d$, $\nabla \cdot g$ denotes the divergence of $g$. We also denote by $\Delta f$ the Laplacian of $f$, where $\Delta f = \nabla \cdot\nabla f$. 

\section{Background: Ornstein--Uhlenbeck paths and reverse dynamics}\label{sec:gen_model}

Given samples from a probability distribution of interest, the goal of generative modeling is to generate additional samples from the same distribution. A popular approach~\citep{song2020score} is to learn to transform samples from a standard Gaussian distribution into samples from the data distribution, using the time-reversal of an Ornstein-Uhlenbeck process.

\paragraph{Ornstein--Uhlenbeck path.}
Let $\pis$ denote the target distribution from which the observed data are assumed to be drawn. 
For a fixed time horizon $T>0$, we construct a forward probability path 
$(\fpi_t)_{t\in[0,T]}$ by evolving samples from $\pis$ according to the Ornstein--Uhlenbeck process
\begin{equation}\label{eq:OU SDE}
    \d \fX_t = - \fX_t \,\d t + \sqrt{2}\,\d B_t,
    \qquad \fX_0\sim \pis,
\end{equation}
where $B_t$ is a standard Brownian motion in $\R^d$, and we set 
$\fpi_t := \mathrm{Law}(\fX_t)$. By construction, this gives $\fpi_0=\pis$. Moreover, for each fixed 
$t\in[0,T]$, conditional on the initial data point $\Xs=\fX_0$, the distribution at time $t$ satisfies
\begin{equation}\label{eq : OU process}
    \fX_t \mid \fX_0=\Xs
    \;\overset{d}{=}\;
    e^{-t}\Xs + \sigma_t \varepsilon,
    \qquad 
    \varepsilon\sim\gamma_d,\quad 
    \sigma_t^2 = 1-e^{-2t}.
\end{equation}
Here, $\varepsilon$ is independent of $\Xs$.

Thus the path gradually reduces the contribution of the initial sample while adding Gaussian noise.
For sufficiently large $T$, $\fpi_T$ is close to $\gamma_d$, since the Ornstein--Uhlenbeck process converges exponentially fast to its invariant distribution $\gamma_d$ \citep[Section 4.4]{pavliotis2014stochastic}.

\paragraph{Reverse dynamics.}
The time reversal of the Ornstein--Uhlenbeck process in 
\eqref{eq:OU SDE} over the interval $[0,T]$ satisfies, for $0\le t<T$,
\begin{equation}\label{eq:reverse_sde}
    \d \bX_t 
    = \left(\bX_t + 2 \nabla \log \bpi_t(\bX_t)\right)\,\d t 
    + \sqrt{2}\,\d B_t,
    \qquad 
    \bX_0\sim\fpi_T,
\end{equation}
where $\bpi_t:=\mathrm{Law}(\bX_t)=\fpi_{T-t}$ 
\citep{haussmann1986time}. As the time reversal of the continuous forward OU process, the exact reverse process has continuous trajectories on $[0,T]$ and terminal law $\pis$. In practice, one instead initialises
from Gaussian noise, $\bX_0\sim\gamma_d$, using the approximation 
$\gamma_d\approx\fpi_T$ for large $T$. The terminal variable $\bX_T$ is then 
approximately distributed according to $\pis$, so the reverse dynamics define a 
generative model from Gaussian noise to data.

Implementing this model requires discretising \eqref{eq:reverse_sde} in time, for 
example by Euler--Maruyama, and estimating the scores $\nabla \log \bpi_t$. 
These scores can be learned by score matching 
\citep{hyvarinen2005estimation,vincent2011connection}, typically using neural 
networks \citep{song2020score}. As an  alternative to \eqref{eq:reverse_sde}, one may use the deterministic 
probability flow \citep{chen2023probability}, 
which, when initialised from $\fpi_T$, has the same time marginals $(\bpi_t)_{t\in[0,T]}$ as the reverse SDE and evolves, for $0\le t<T$, according to the ODE
\begin{equation}\label{eq: backward process}
    \d \bX_t = \bv_t(\bX_t)\,\d t,
    \qquad 
    \bv_t(x) = x + \nabla \log \bpi_t(x).
\end{equation}
After time discretisation, \eqref{eq: backward process} yields another generative process: starting 
from Gaussian noise at time $0$, it produces an approximate sample from $\pis$ at 
time $T$.

These constructions reduce generative modeling to learning a vector field whose dynamics reproduce, in reverse order, the marginals of the forward Ornstein--Uhlenbeck process. In the next section, we formulate this learning problem using Stein equations.

\section{Learning to transport with Stein equations}\label{sec:learning_pb}

The reverse dynamics in \Cref{sec:gen_model} realise a prescribed probability path. We now formulate the problem of learning such vector fields using Stein equations~\citep{nusken2024stein}.

To present the method in a general context, we consider 
dynamics of the form
\begin{equation}\label{eq:general_transport_dynamics}
    \d X_t = v_t(X_t)\,\d t + \sqrt{2\alpha}\,\d W_t,
    \qquad X_0\sim \pi_0,
\end{equation}
Here, $\alpha\ge0$ controls diffusion: $\alpha=0$ gives deterministic dynamics, while $\alpha=1$ recovers the diffusion coefficient in \eqref{eq:reverse_sde}. Writing $\rho_t:=\mathrm{Law}(X_t)$, we seek $v_t$ such that $\rho_t=\pi_t$ for a prescribed path $(\pi_t)_{t\in[0,T]}$. Its densities must therefore satisfy the Fokker--Planck equation
\begin{equation}\label{eq:general_fp}
    \partial_t \pi_t + \nabla\cdot(\pi_t v_t)
    = \alpha \Delta \pi_t .
\end{equation}
Dividing \eqref{eq:general_fp} by $\pi_t$ yields the \emph{Stein equation}
\begin{equation}\label{eq:general_stein_equation}
    S_{\pi_t}v_t 
    = - \partial_t\log\pi_t
    + \alpha \frac{\Delta \pi_t}{\pi_t},
\end{equation}
where the \emph{Stein operator}~\citep{anastasiou2023stein} is defined by
\begin{equation}
\label{eq:Stein op}
S_{\pi_t}v
    := \frac{1}{\pi_t}\nabla\cdot(\pi_t v)
    = \nabla\log\pi_t \cdot v + \nabla\cdot v,
\end{equation}
for strictly positive differentiable densities $\pi_t$, mapping vector fields to scalar fields. We call $\partial_t\log\pi_t$ the \emph{time score} and $\nabla\log\pi_t$ the \emph{space score}. We learn a driving field $v_t$ by minimising the \emph{Stein transport} objective
\begin{equation}\label{eq:general_risk}
   L_t(v_t)
    :=
    \mathbb{E}_{X\sim\pi_t}
    \left[
    \left(
        S_{\pi_t}v_t(X)
        + \partial_t\log\pi_t(X)
        - \alpha \frac{\Delta\pi_t}{\pi_t}(X)
    \right)^2
    \right].
\end{equation}
The following extends \citet[Proposition~1]{nusken2024stein} from deterministic dynamics to $\alpha\ge0$:
\begin{proposition}[Path matching]
\label{prop:path matching}
Fix $\alpha\ge0$ and a sufficiently regular path $(\pi_t)_{t\in[0,T]}$ of strictly positive densities. Assume \eqref{eq:general_transport_dynamics} is well defined and its Fokker--Planck equation has a unique solution with initial law $\pi_0$. If $L_t(v_t)=0$ for all $t\in[0,T]$, then $\mathrm{Law}(X_t)=\pi_t$ throughout $[0,T]$.
\end{proposition}

The marginal densities and their derivatives are unknown in generative modeling; \Cref{sec:stein transport generative} therefore constructs a tractable conditional surrogate along the OU path.

\section{Stein transport in the context of generative modeling}
\label{sec:stein transport generative}

In this section, we adapt the Stein transport objective \eqref{eq:general_risk} to generative modeling and propose tractable schemes based on kernel methods and ridge regression. We allow $\alpha\ge0$, covering deterministic ($\alpha=0$) and stochastic ($\alpha>0$) dynamics.

Following Section \ref{sec:gen_model}, we would like to minimise the Stein transport objective \eqref{eq:general_risk} along the reverse OU path
$(\bpi_t)_{t\in[0,T]}$, connecting an approximate auxiliary Gaussian at $t=0$ to the data distribution at $t = T$. Recall that this path is induced by the forward dynamics \eqref{eq:OU SDE} via  $\fpi_t=\mathrm{Law}(\fX_t)$ and time reversal: $\bpi_t := \fpi_{T-t}$.

\paragraph{Learning the backward drift from the forward process.} In the deterministic case when trying to solve the Stein equation from the forward process with $\alpha=0$, the velocity field of the backward process is simply given by $\bv_t = -\fv_{T-t}$. However, in the stochastic case, given a drift $(\fv_t)_t$ of the forward process, a backward drift is given by $\bv_t = - \fv_{T-t} + 2 \alpha \nabla \log \fpi_{T-t}$. To avoid having to use the expression $\nabla \log \fpi_{T-t}$ we instead consider the loss
\begin{equation}\label{eq:general_risk forward}
    R_t(v_t)  := \mathbb{E}_{\fX_t\sim\fpi_t}
    \left[ \left( S_{\fpi_t}v_t(\fX_t)+ \partial_t\log\fpi_t(\fX_t)+ \alpha \frac{\Delta\fpi_t}{\fpi_t}(\fX_t) \right)^2 \right],
\end{equation}
where the sign before the stochastic term has been changed. This ensures that a drift for the backward process is given by $\bv_t = - \fv_{T-t}$ where $\fv_t$ is a minimizer of \Cref{eq:general_risk forward} (this is not a drift for the forward process).
The positive sign of the diffusion term follows from the substitutions $\bv_s=-v_{T-s}$ and $\bpi_s=\fpi_{T-s}$ in \eqref{eq:general_risk}: the Stein and time-derivative terms change sign, and the overall minus sign disappears upon squaring.

\paragraph{The conditioning trick.}
Evaluating $R_t$ requires the space score $\nabla\log\fpi_t$, time score $\partial_t\log\fpi_t$, and density Laplacian ratio $\Delta\fpi_t/\fpi_t$ of the forward marginal, all of which are unknown. However, conditional on $\Xs=\fX_0$, the forward OU distribution is Gaussian by \eqref{eq : OU process}. For $t>0$, the corresponding conditional quantities are explicit:
\begin{align}
    \nabla_x\log\fpits(x|\Xs) &= -\frac{x-e^{-t}\Xs}{\sigma_t^2},
    \label{eq:conditional_space_score_ou}\\
    \partial_t\log\fpits(x|\Xs) &= - d\frac{e^{-2t}}{\sigma_t^2} - \frac{e^{-t}}{\sigma_t^2} ( x-e^{-t}\Xs) \cdot \Xs + \frac{e^{-2t}}{\sigma_t^4} \left\|x-e^{-t}\Xs\right\|^2,
    \label{eq:conditional_time_score_ou}\\
    \frac{\Delta \fpits(x|\Xs)}{\fpits(x|\Xs)} &= \frac{\|x - e^{-t}\Xs\|^2}{\sigma_t^4} - \frac{d}{\sigma_t^2}.\notag
\end{align}
Here, $\partial_t$ is taken at fixed $x$, and $\sigma_t^2 = 1-e^{-2t}$.
Define the shorthand
\begin{equation*}
    \Psi_t(x_t, \xs) =  - \partial_t\log\fpits(x_t|\xs) - \alpha \frac{\Delta \fpits(x_t|\xs)}{\fpits(x_t|\xs)}.
\end{equation*}
Conditioning the forward marginal quantities on $\Xs$ leads to the following surrogate objective.

\begin{proposition}[Conditional Stein surrogate]
\label{prop:conditioning trick}
Fix $t\in(0,T]$ and let $(\fX_s)_{s\geq 0}$ be the OU process in \eqref{eq:OU SDE}, with
$\fpi_t=\mathrm{Law}(\fX_t)$. Then, for any sufficiently regular vector field $v$,
\begin{equation}\label{eq:conditional_stein_bound}
    \fR_t(v)
    \leq
    \fR_t^c(v),
\end{equation}
where
\begin{equation}\label{eq:conditional_stein_risk}
    \fR_t^c(v)
    :=
    \mathbb{E}_{\Xs\sim\pis,\;\varepsilon_t\sim\gamma_d}
    \left[\left((S_{\fpits}v)(\fX_t|\Xs)-\Psi_t(\fX_t,\Xs)\right)^2\right],
\end{equation}
with $\fX_t=e^{-t}\Xs+\sigma_t\varepsilon_t$ and with the conditional Stein operator defined as a natural modification of \eqref{eq:Stein op}:
\begin{equation}
\label{eq:cond Stein op}
(S_{\fpits}v)(x_t|\xs)
    :=  \nabla\log\fpits(x_t|\xs) \cdot v(x_t) + (\nabla\cdot v)(x_t).
\end{equation}
\end{proposition}

 The proof is deferred to \Cref{sec:proof surrogate obj} and follows from Jensen's 
inequality; similar ideas are common in the literature on denoising diffusion models \citep{vincent2011connection,song2019generative}.
The conditional objective upper-bounds the marginal Stein risk but need not share its minimisers. For $\alpha=0$, it corresponds to the fixed-time form of the squared conditional divergence-matching loss of \citet[Appendix~D]{huang2026improving}, expressed here using conditional Stein operators. The additional diffusion correction accommodates $\alpha>0$.
The surrogate objective \eqref{eq:conditional_stein_risk} is tractable from 
samples $\Xs \sim \pi_\star$ and Gaussian noise $\varepsilon \sim \gamma_d$, and minimising it encourages the vector field $v$ to push the dynamics along the prescribed path $(\bpi_t)_{t \in [0,T]}$, according to \eqref{eq:conditional_stein_bound} and Proposition \ref{prop:path matching}.

\paragraph{Solution in an RKHS.}

We now minimise a regularised empirical version of \eqref{eq:conditional_stein_risk} in a vector-valued reproducing kernel Hilbert space (RKHS). Let $k:\mathbb{R}^d\times\mathbb{R}^d\to\mathbb{R}$ be a
positive definite kernel with continuous first derivatives and continuous mixed derivatives $\partial_{x_i}\partial_{y_j}k$ for all $i,j$, and let $\Hk$ be its reproducing kernel Hilbert space,
with inner product $\langle\cdot,\cdot\rangle_{\Hk}$ and norm
$\|\cdot\|_{\Hk}$;
 see \citet[Chapter 4]{steinwart2008support} for background.
We write $\Hk^d$ for the product RKHS of vector fields
$v=(v_1,\ldots,v_d)$ with $v_i\in\Hk$, equipped with inner product
$ \langle v,w\rangle_{\Hk^d}
    =
    \sum_{\ell=1}^d \langle v_\ell,w_\ell\rangle_{\Hk}$.
For any fixed $t\in(0,T]$, we construct the \emph{regularised empirical counterpart} of
\eqref{eq:conditional_stein_risk}:
\begin{equation}\label{eq:discret_pb}
    \widehat R_{t,\lambda}^c(v) :=  \frac{1}{n}\sum_{j=1}^n \left( (S_{\fpits}v)(\fX_t^{(j)}|\Xs^{(j)}) - \Psi_t(\fX_t^{(j)},\Xs^{(j)}) \right)^2 + \lambda \|v\|_{\Hk^d}^2,
\end{equation}
where $\lambda > 0$ is a regularisation parameter.
The least-squares objective \eqref{eq:discret_pb} is based on 
iid samples
$(\Xs^{(j)},\varepsilon^{(j)})_{j=1}^n$ from $\pis\otimes\gamma_d$ and the OU noising relation 
$\fX_t^{(j)}
 =
e^{-t}\Xs^{(j)}+\sigma_t\varepsilon_t^{(j)}$ from \eqref{eq : OU process}. Our approach crucially rests on the fact that the minimiser of \eqref{eq:discret_pb} can be obtained in closed form:
\begin{proposition}[Kernel ridge regression for conditional Stein operators]
\label{prop:rkhs_closed_form_sol}
The (unique) minimiser of \eqref{eq:discret_pb} over $\Hk^d$ is given by
\begin{equation}\label{eq:rkhs_solution}
\vsol[t] = \frac{1}{n} \sum_{j=1}^n \phi_j \left(- k(\cdot,\fX_t^{(j)})\frac{\varepsilon^{(j)}}{\sigma_t} + \nabla_2 k(\cdot,\fX_t^{(j)}) \right),
\end{equation}
where the weights $\phi=(\phi_1,\ldots,\phi_n)^\top\in\mathbb{R}^n$ are determined by the linear system
\begin{equation}\label{eq:rkhs_linear_system}
    \left(\frac{1}{n}\Xi_t+\lambda I_n\right)\phi = \bm{\Psi}_t.
\end{equation}
Here, $I_n$ is the $n\times n$ identity matrix, $(\bm{\Psi}_t)_j := \Psi_t(\fX_t^{(j)},\Xs^{(j)})$ for $j=1,\ldots,n$, and $\Xi_t\in\mathbb{R}^{n\times n}$ has entries

\begin{equation*}
\resizebox{\textwidth}{!}{$
\begin{aligned}
    (\Xi_t)_{ij} &=  k(\fX_t^{(i)},\fX_t^{(j)})  \frac{\varepsilon^{(i)}\cdot\varepsilon^{(j)}}{\sigma_t^2} +
    \nabla_1\cdot\nabla_2 k(\fX_t^{(i)},\fX_t^{(j)}) - \frac{\varepsilon^{(i)}}{\sigma_t}\cdot \nabla_2 k(\fX_t^{(i)},\fX_t^{(j)}) -  \frac{\varepsilon^{(j)}}{\sigma_t}\cdot \nabla_1 k(\fX_t^{(i)},\fX_t^{(j)}).
\end{aligned}$}
\label{eq:rkhs_gram_entries}
\end{equation*}
\end{proposition}

The proof uses the representer theorem \citep{wahba1990spline,scholkopf2001generalized}; see \Cref{sec: proof rkhs closd form sol}. 

We are now ready to combine the OU paths from Section \ref{sec:gen_model} with
the path matching result from Proposition \ref{prop:path matching} and the exact
solution to the regularised objective from Proposition
\ref{prop:rkhs_closed_form_sol}, finally arriving at Algorithm \ref{alg:DST}. We
use an Euler--Maruyama discretisation of backward dynamics of the form \eqref{eq:general_transport_dynamics},
using the velocity field \eqref{eq:rkhs_solution}, estimated at backward time
$t_i$ from noised data samples $\fX_{T-t_i}^{(j)}$ at the corresponding forward
noising time $T-t_i$.

\begin{algorithm}[ht]
\centering
\begin{algorithmic}[1]
\REQUIRE time grid $\{0=t_0<t_{1}<\cdots<t_{m} = T\}$, training samples $(\Xs^{(j)})_{j=1}^{n}$, number of generated samples $p$, regularisation parameter $\lambda > 0$, stochastic parameter $\alpha\ge0$.
\ENSURE synthetic samples $(\bX_{T}^{(r)})_{r=1}^p$.
\STATE Initialize $\bX_0^{(r)}\sim \gamma_d$ for $r=1,\dots, p$.
\FOR{$i = 0$ to $m-1$}
\STATE Simulate noised training samples $\fX_{T - t_{i}}^{(j)} = \Xs^{(j)} e^{-(T-t_{i})} + \sigma_{T-t_{i}} \varepsilon_{T - t_{i}}^{(j)}, \quad \varepsilon_{T-t_i}^{(j)}\sim\gamma_d$, for $j=1,\ldots,n$.
\STATE Assemble and solve the linear system \eqref{eq:rkhs_linear_system} at forward time $T-t_{i}$, return $\vsol[T-t_i]$ using \eqref{eq:rkhs_solution}.
\STATE Evolve synthetic samples: $\bX_{ t_{i+1}}^{(r)}= \bX_{t_{i}}^{(r)} -(t_{i+1}-t_{i})\vsol[T - t_i](\bX_{t_{i}}^{(r)}) +\sqrt{2\alpha(t_{i+1}-t_{i})}\eta_{t_{i}}^{(r)}$, $\eta_{t_{i}}^{(r)}\sim\gamma_{d}$.
\ENDFOR
\end{algorithmic}
\caption{Stein Transport (ST)}
\label{alg:DST}
\end{algorithm}
\paragraph{Vectorised form.} 
We further adopt a vectorisation strategy similar to that of 
\citet[Section 3.2]{yu2025density}, who propose a vectorised formulation of their learning objective. In particular, the original surrogate objective derived in \Cref{prop:conditioning trick} can be rewritten as 
\begin{equation*}
\fR^c_{t}(v) = \mathbb{E}_{\Xs,\varepsilon_{t}} \left[ \left( \sum_{\coo=1}^{d} \Bigl( (S^{\coo}_{\fpits} v^{\coo})(\fX_{t},\Xs) - \Psi_t^{\; \coo}(\fX_{t},\Xs) \Bigr) \right)^{2} \right],
\end{equation*}
where $v^{\coo}$ denotes the $\coo$-th coordinate of $v$, 
and we have the coordinate-wise contributions
\begin{align*}
S^{\coo}_{\fpits} v^{\coo}(\fX_{t},\Xs)
&=
(\partial_{\coo} v^{\coo})(\fX_{t})
-
\frac{\varepsilon_{t}^{\coo}}{\sigma_{t}}\, v^{\coo}(\fX_{t}),
\\
 \Psi_t^{\; \coo} (\fX_{t},\Xs) 
&= \frac{e^{-t}}{\sigma_{t}}\, \Xs^{\coo}\varepsilon_{t}^{\coo}
+\frac{e^{-2t}+\alpha}{\sigma_{t}^{2}}\bigl(1-(\varepsilon_{t}^{\coo})^{2}\bigr), \qquad \coo = 1,\ldots,d.
\end{align*}
Here, $\Xs^{\coo}$ and $\varepsilon_{t}^{\coo}$ denote the $\coo$-th components of the vectors $\Xs$ and $\varepsilon_{t}$, respectively, and
$\partial_{\coo} v^{\coo} := \frac{\partial v^{\coo}}{\partial x^{\coo}}$
denotes the $\coo$-th partial derivative of the $\coo$-th component of $v$; for details, see \Cref{sec:vectorization}. 

The key idea is that the learning problem can be \emph{vectorised} by constructing an objective over the $d$ coordinate directions. Specifically, we define the vectorised surrogate risk as
\begin{align}\label{eq:vec_surr_risk}
\fR^{\mathrm{vec}}_{t}(v) &:= \sum_{\coo=1}^{d} \mathbb{E}_{\Xs,\varepsilon} \left[ \left( S^{\coo}_{\fpits} v^{\coo}(\fX_{t},\Xs) - \Psi_t^{\; \coo} (\fX_{t},\Xs) \right)^{2} \right].
\end{align}
Note that the square and sum have been swapped with respect to $\fR_t^c$. Thus,
while $\fR_t^c$ penalises the sum of the coordinate residuals, the vectorised objective penalises each coordinate residual separately. Identifying
$\fR^{\mathrm{vec}}_{t}(v):=\sum_{\coo=1}^d \fR^{\mathrm{vec},\,\coo}_{t}(v^{\coo})$, minimising $\fR^{\mathrm{vec}}_{t}(v)$ is equivalent to minimising, independently for each coordinate $\coo = 1,\ldots,d$, the scalar regression objective $\fR^{\mathrm{vec},\,\coo}_{t}(v^{\coo})$. By Cauchy--Schwarz and \eqref{eq:conditional_stein_bound}, $\fR_t(v)\leq\fR_t^c(v)\leq d\,\fR_t^{\mathrm{vec}}(v)$, so the vectorised objective also controls the marginal Stein risk.

In practice, for each coordinate $\coo=1,\ldots,d$, we consider the regularised empirical risk minimisation problem in the RKHS $\mathcal{H}$:
\begin{equation}\label{eq:vec pb}
\frac{1}{n} \sum_{j=1}^{n} \left(S^{\coo}_{\fpits} v^{\coo}(\fX_{t}^{(j)},\Xs^{(j)})
- \Psi_t^{\; \coo} (\fX_{t}^{(j)},\Xs^{(j)}) \right)^{2} + \lambda \lVert v^{\coo} \rVert_{\mathcal{H}}^{2},
\end{equation}
which again admits a closed-form solution by the representer theorem; the explicit expression is deferred to \Cref{prop: rkhs closed form sol vdst} in \Cref{sec:vectorization}. 

This vectorised trick yields alternative Stein transport algorithms. For instance, we present the vectorised counterpart of  Stein transport (\Cref{alg:DST}) in \Cref{sec:vdst}.

\section{Theoretical guarantees for Stein transport}\label{sec:comparison} 

In this section, we provide theoretical insights about Stein transport and discuss its connection with (kernelised) score matching. 

\paragraph{Score matching.} 
It is instructive to compare the Stein transport objective in 
\Cref{prop:conditioning trick} with denoising score matching, the central loss 
used in score-based generative modelling \citep{song2020score}. We state the 
comparison along the forward OU path $(\fpi_t)_{t\in[0,T]}$, where the conditional 
noising distributions are explicit. By the denoising score matching identity 
\citep{vincent2011connection}, minimising 
$\|s-\nabla\log\fpi_t\|_{L^2(\fpi_t)}^2$ is equivalent, up to an additive constant 
independent of $s$, to minimising
\begin{equation}\label{eq:cond_sm_objective}
   \loss^{SM}_c(s) := \E_{\Xs,\varepsilon_t} \left[ \left\|  s(\fX_t)+ \frac{\varepsilon_t}{\sigma_t} \right\|^2 \right],
\end{equation}
where $\fX_t=e^{-t}\Xs+\sigma_t\varepsilon_t$. The score-matching objective and its conditional counterpart have the same minimisers, since they differ only by a constant independent of $s$; see Appendix~\ref{sec: conv rates sm}. This equivalence does not generally hold for the Stein transport objective and its conditional counterpart.

In an RKHS, the regularised empirical problem decouples over coordinates:
\begin{equation}
\label{eq:sm kernel_main}
\frac{1}{n} \sum_{j=1}^n 
\left( 
    s^\coo(\fX_t^{(j)}) 
    + \frac{\varepsilon_t^{\coo,(j)}}{\sigma_t}
\right)^2 
+ \lambda \Vert s^{\coo} \Vert^2_{\mathcal{H}},
\qquad \coo=1,\ldots,d,
\end{equation}
which is standard kernel ridge regression 
\citep[Section 3.2]{kanagawa2018gaussian}. Its minimiser is
\begin{equation}\label{eq:sm_linear_system}
s_t^{\coo,*} = \frac{1}{n} \sum_{j=1}^n \phi^{\coo,j} k(\cdot,\fX_t^{(j)}), \qquad \left(\frac{1}{n}K+\lambda I_n\right)\phi^\coo = -\frac{\varepsilon_t^\coo}{\sigma_t},
\end{equation}
where $K_{ij}=k(\fX_t^{(i)},\fX_t^{(j)})$. The resulting score estimate can be 
used in reverse-time stochastic or deterministic dynamics; we refer to these 
baselines as kernel score matching and kernel probability flow, respectively, 
and give details in \Cref{sec:sm_algo}.

\paragraph{Bias-variance tradeoff.} 
Both Stein transport and score matching lead to regularised least-squares 
problems, but with different regression targets. Kernelised denoising score 
matching regresses against the conditional space score
$-\frac{\varepsilon_t}{\sigma_t}$,
using $\fX_t$ as input. By contrast, Stein transport regresses the conditional 
Stein operator against the target $\Psi_t$ defined above,
with the regression design depending on the noised sample $\fX_t$ and the conditioning 
variable $\Xs$. This difference affects the noise level of the corresponding 
least-squares problems. In particular, the score matching target remains random 
even after conditioning on $\fX_t$, whereas the Stein target is deterministic 
once the variables entering the conditional Stein regression are fixed:
\begin{proposition}
\label{lem:var_targets}

\textbf{(a)} The score matching target is generally noisy:
$ \operatorname{Cov}\!\left( -\frac{\varepsilon_t}{\sigma_t} \,\middle|\, \fX_t \right) \ne 0$,
except when $\pis$ is a point mass. Moreover, if
\(
\Xs \sim \mathcal{N}(0,I),
\)
then this conditional covariance is
\(
\mathcal{O}(t^{-1})
\)
as \(t \to 0\).

\vspace{0.2em}

\textbf{(b)} The Stein target \(\Psi_t\) is a deterministic function of
\(
(\Xs,\varepsilon_t),
\)
and therefore
$
\Var(\Psi_t \mid \Xs,\varepsilon_t)=0.
$

\end{proposition}

\revnew{The proof is given in \Cref{sec:solving st in tiH}. Proposition \ref{lem:var_targets} suggests a possible bias--variance tradeoff: the conditional Stein surrogate may introduce bias, but its target is deterministic given the augmented input.}

\revnew{We now analyse the excess conditional Stein risk at a fixed time $t>0$.}
\revnew{To this end, we consider $S_{\fpits}$ on the Sobolev space $\dspi$ defined in \eqref{eq:def W}--\eqref{eq:def W norm}.}

\begin{assumption}\label{asspt:Xstar second moment finite}
    $\E[ \|\Xs \|^2] < \infty$.
\end{assumption}

\begin{assumption}[Kernel regularity]\label{asspt:regularity of k}
The kernel $k$ is twice continuously differentiable, and there exists $\kB>0$
such that $k$ and all its first- and second-order partial derivatives are bounded by $\kB$. 
\end{assumption}
\Cref{asspt:regularity of k} is satisfied by many commonly used kernels, including the Gaussian (RBF) kernel.

\begin{assumption}\label{asspt:H^d dense in W12}
    $\cH^d$ is dense in $\dspi$. 
\end{assumption}

\revnew{For every fixed $t>0$, \Cref{asspt:H^d dense in W12} is satisfied by the Gaussian kernel with any positive bandwidth. Indeed, the Gaussian RKHS is dense in $C_0^1(\R^d)$, with uniform convergence of functions and their first derivatives, by \citet[Theorem~17]{simon2018kernel}. Since $\fpi_t$ has a smooth, strictly positive density, $C_c^\infty(\R^d)$ is dense in $W^{1,2}(\fpi_t)$. These two approximation properties imply the required density of $\cH^d$ in $\dspi$.}

Let $\tiH = S_{\fpits} \cH^d \subset L^2(\pi_{\fX_t,\Xs})$ be the Stein-transformed RKHS, \revnew{and let $\tik$ denote its reproducing kernel (see \Cref{prop: stein conditional rkhs})}. By the orthogonal decomposition
$L^2(\pi_{\fX_t,\Xs}) = \overline{\tiH} \overset{\bot}{\oplus} \tiH^{\bot},$
the Stein target admits a unique decomposition $\Psi_t = h_t + h_t^{\bot}$ where $h_t \in \overline{\tiH}$ and $h_t^{\bot} \in \tiH^{\bot}$.
Here, $h_t$ is the component of the target that can be approximated by conditional Stein features, while $h_t^{\bot}$ is the residual orthogonal to their closed span.

\revnew{For both kernel score matching and Stein transport, we bound the excess risk by separating two contributions, following the bias-variance analysis of \citet[Section~7.6]{bach2024learning}. The bias term measures how well the regression function can be approximated and is treated much as in Bach. The second term plays the role of a variance term, but its analysis depends on the regression problem. For both Stein transport (Appendix~D.3) and kernel score matching (\Cref{sec: conv rates sm}), the assumptions used by Bach to control the variance term do not all hold. In particular, neither setting guarantees a uniform bound on the conditional noise variance of the kind used by Bach. We therefore bound the term that plays the role of the variance differently in each proof.

Stein transport presents an additional difficulty. Even when $k$ is bounded, the Stein kernel $\tik$ is unbounded because its features contain the Gaussian conditional score. To control both terms, we introduce a threshold $B$ and split the analysis according to whether $\tik(z_t,z_t)\leq B^2$. Below the threshold, we use bounded-kernel estimates as in kernel score matching. Above the threshold, Gaussian tail bounds make the event rare. We use these bounds together with a moment bound on $\tik(z_t,z_t)$ to control the kernel's contribution.}
\begin{assumption}\label{asspt:h ortho L2q}
There exists $q>1$ such that $h_t^{\bot} \in L^{2q}(\pi_{\fX_t,\Xs})$. 
\end{assumption}

\begin{theorem}\label{thm: rate ST} Fix $t>0$ and $0<\lambda\le e^{-1}$. Suppose that Assumptions \ref{asspt:Xstar second moment finite} to \ref{asspt:h ortho L2q} are true. Then,
\begin{align*}
     &\E \left[ \fR^c_{t}(\vsol[t]) - \inf_{v \in \dspi} \fR^c_{t}(v) \right] \\ &\lesssim \left(\left(1 + \frac{\log(1/\lambda)}{\lambda n } \right)^2+ \lambda^{1/(q-1)} \right) \inf_{g \in \tiH} \left\{\norm{h_t-g}_{L^2(\pi_{\fX_t,\Xs})}^2 + \lambda \norm{g}_{\tiH}^2 \right\} \\
     & + \frac{\log(1/\lambda)}{\lambda n } \left(2 + \frac{\log(1/\lambda)}{\lambda n } \right) +  \left(\lambda^{1/(q-1)} + \lambda^2\right) .
\end{align*}
\end{theorem}
\revnew{The expectation is over the training sample; constants may depend on $t$ and fixed problem parameters, but not on $n$ or $\lambda$. Bounds on cumulative excess risk over $[0,T]$ remain open. Under the corresponding coordinatewise assumptions, the vectorised objective has the same rate in $n$, with a factor $d$ if the constants are uniform across coordinates.}

Let $T: L^2(\pi_{\fX_t,\Xs}) \rightarrow L^2(\pi_{\fX_t,\Xs})$, $u \rightarrow \int u(z) \tik(.,z) \dd \pi_{\fX_t,\Xs}(z)$ denote the integral operator in $L^2(\pi_{\fX_t,\Xs})$ associated with $\tik$. For $r > 0$, we write $[\tiH]^r = \text{Range}(T^r)$. We refer to \cite{steinwart2012mercer} for the theory on powers of kernels and integral operators. 

\begin{corollary}\label{corr:convergence rate}
Suppose the assumptions of \Cref{thm: rate ST} hold. In addition suppose that $h_t \in [\tiH]^r$ for $0 < r < \frac12$. Taking $\lambda=n^{-1/2}$,
\begin{equation*}
\mathbb{E} \left[ R_t^c(\hat v_{t,\lambda})-\inf_{v\in W^{1,2}(\fpi_t)} R_t^c(v) \right] = O(n^{-r}).
\end{equation*}
\end{corollary}
A proof of \Cref{corr:convergence rate} is given in \Cref{sec:proof conv rate}. \revnew{For comparison, \Cref{sec: conv rates sm} applies the bounded-kernel analysis to kernel score matching and obtains the same exponent in $n$, under a source condition on the space score rather than on $h_t$.}

\section{Experiments}\label{sec:experiments}
In this section, we evaluate the proposed methods against several competing approaches on both toy and real-data experiments. We compare six generative methods: deterministic Stein transport (DST, Algorithm \ref{alg:DST} with $\alpha=0$), vectorised deterministic Stein transport (VDST, Algorithm \ref{alg:VDST} with $\alpha=0$), stochastic Stein transport (SST, Algorithm \ref{alg:DST} with $\alpha=1$), vectorised stochastic Stein transport (VSST, Algorithm \ref{alg:VDST} with $\alpha=1$), kernel score matching (SM, Algorithm \ref{alg:SM}), and kernel probability flow (PF, Algorithm \ref{alg:PF}). Computational cost and inference latency are discussed in \Cref{app:computational_cost}.

\paragraph{Synthetic Gaussian mixture.}%
We first consider a four-component Gaussian mixture model (GMM) in dimension $d=10$.  We also include a kernel density estimation (KDE) baseline, which generates samples directly from its fitted Gaussian mixture. We use training set sizes ranging from $40$ to $970$. For each training size, all methods use the same training dataset, and 
the performance is evaluated using $2{,}000$ generated samples against a reference dataset of size $2{,}000$. A grid search over $(s,\lambda)$ is performed for each training size; see \Cref{sec:details_mog} for details.
\begin{figure}[htbp]
    \centering
    \includegraphics[width=\linewidth]{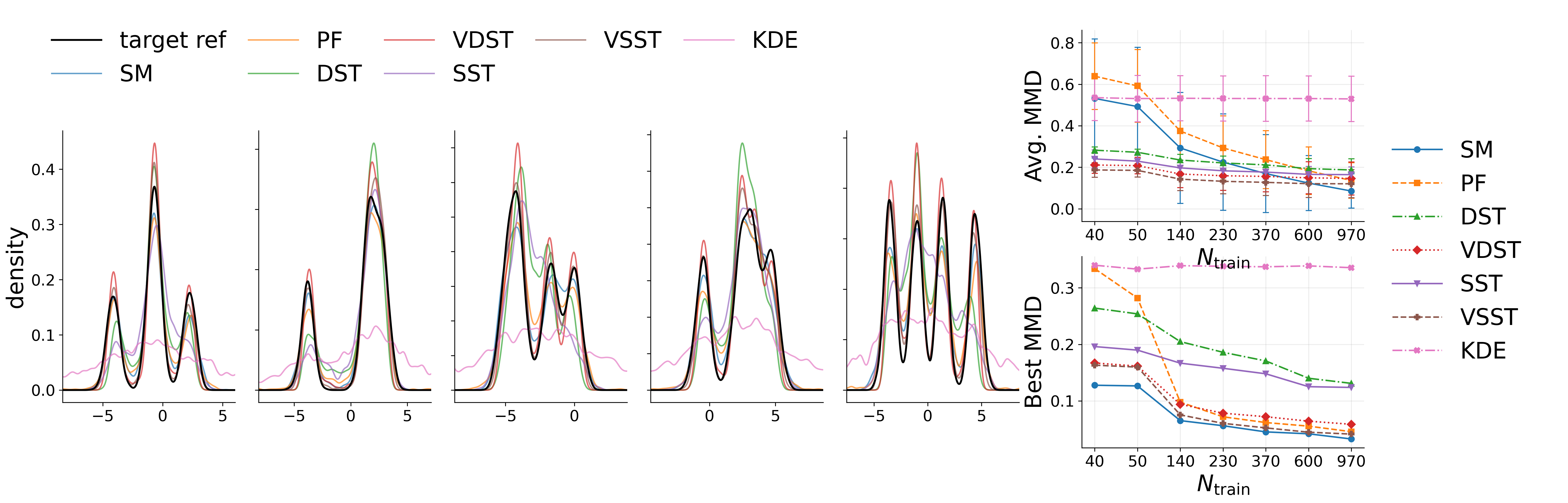}
    \caption{10D Gaussian mixture. Left: kernel density estimates of the first five marginals. Right: mean MMD (top) and minimum MMD (bottom) versus $N_{\mathrm{train}}$. Statistics are computed over the hyperparameter grid.}
    \label{fig:10dgm}
\end{figure}
Figure \ref{fig:10dgm} shows marginal density estimates at $N_{\mathrm{train}}=970$ and maximum mean discrepancy (MMD) versus training size.  Vectorised variants generally achieve lower grid-averaged MMD than their non-vectorised counterparts, while stochastic variants achieve lower MMD than their deterministic counterparts in this experiment. Although SM achieves the lowest MMD  at the best configuration in the tested grid, we found that Stein transport methods were much more robust across the parameter grid, see \Cref{sec:details_mog}. Additionally, for smaller training sizes (approximately $40$ to $230$), all Stein transport methods achieve lower parameter-averaged MMD %
compared to SM and PF.

\paragraph{Posterior emulation.}
We next learn from a limited set of approximate posterior samples generated by HMC~\citep{betancourt2017conceptual}, aiming to generate additional approximate draws without further MCMC simulation.
\begin{figure}[ht]
    \centering
\includegraphics[width=\linewidth]{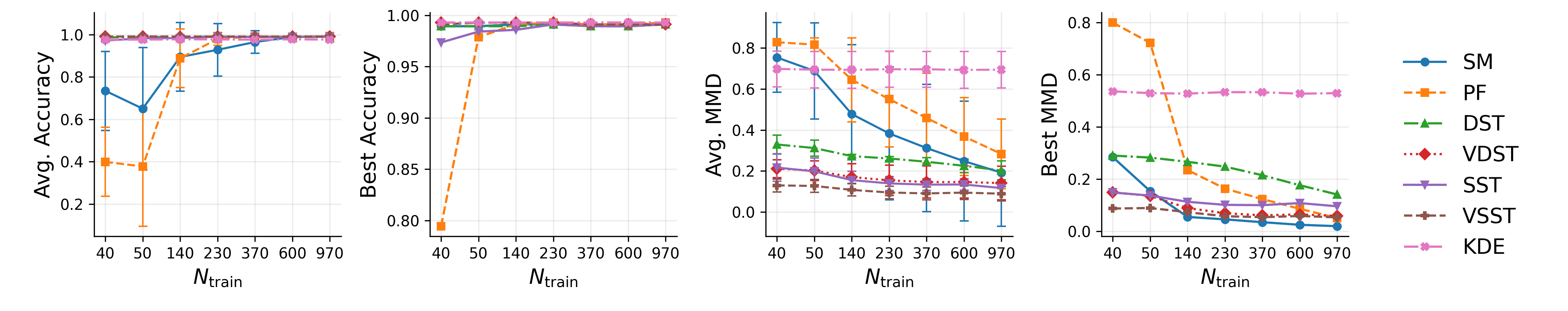}
    \caption{BLR on the breast cancer dataset. From left to right: mean accuracy, maximum accuracy, mean MMD, and minimum MMD versus $N_{\mathrm{train}}$. Statistics are computed over the hyperparameter grid.}    \label{fig:metric_bc}
\end{figure}

We consider Bayesian Logistic Regression (BLR) on the UCI \texttt{breast\_cancer} dataset (\(d=30\)) with Gaussian prior%
; see \Cref{sec:details_posterior_emulation} for details. Using \(2{,}000\) HMC samples as reference, we evaluate VDST, DST, VSST, SST, SM, PF, and KDE across training set sizes ranging from \(40\) to \(970\). Methods are assessed using predictive accuracy of the Bayesian model average and MMD relative to the HMC reference samples. Results in \Cref{fig:metric_bc} are consistent with those of the GMM example, with
Stein transport methods exhibiting greater robustness in this more challenging setting and good performance especially in the small data regime.

\paragraph{Generative data augmentation.}%
We finally consider a generative data augmentation (GDA) experiment for real-valued datasets%
. GDA~\citep{yamaguchi2020effective,zheng2023toward}   enlarges a training dataset by adding synthetic input--response pairs.
Following recent evaluation protocols for synthetic data generation~\citep{kotelnikov2023tabddpm,manousakas2023usefulness}, we evaluate both the fidelity of the generated samples and their utility for downstream learning tasks, referred to as ML (machine learning) efficiency. 
 For conciseness, we focus on VDST and SM as representatives of the two approaches.   
We also include %
additional neural-network-based generative modeling baselines \citep{xu2019modeling} for tabular data: 
a generative adversarial network (CTGAN) 
and a variational autoencoder (TVAE).
We work on four tabular regression datasets: Yacht Hydrodynamics (YAC), Diabetes (DIA),  California Housing (CAL) and Song Popularity (SON). See \Cref{sec:details expe data augmentation} for details.%

\begin{figure}[htbp]
\centering

\begin{minipage}[t]{0.55\textwidth}
\centering
\vspace{0pt}

\definecolor{rowblue}{RGB}{220,235,247}

\renewcommand{\arraystretch}{1.2}

\resizebox{0.9\linewidth}{!}{%
\begin{tabular}{lcccc}
\toprule
 & \textbf{YAC} & \textbf{DIA} & \textbf{CAL} & \textbf{SON} \\
\midrule

\rowcolor{rowblue}
\textbf{Real} 
& 1.05 {\scriptsize $\pm$ 0.32} 
& 58.69 {\scriptsize $\pm$ 3.92} 
& 0.41 {\scriptsize $\pm$ 0.02} 
& 15.23 {\scriptsize $\pm$ 0.76} \\

VDST  
& \textbf{3.69 {\scriptsize $\pm$ 1.02}} 
& \textbf{58.09 {\scriptsize $\pm$ 4.54}} 
& \textbf{0.45 {\scriptsize $\pm$ 0.02}} 
& 16.16 {\scriptsize $\pm$ 0.79} \\

SM   
& 5.29 {\scriptsize $\pm$ 1.91} 
& 59.09 {\scriptsize $\pm$ 3.10} 
& 0.47 {\scriptsize $\pm$ 0.04} 
& \textbf{16.06 {\scriptsize $\pm$ 0.62}} \\

CTGAN
& 17.98 {\scriptsize $\pm$ 2.78} 
& 77.90 {\scriptsize $\pm$ 9.44} 
& 0.84 {\scriptsize $\pm$ 0.06} 
& 16.85 {\scriptsize $\pm$ 1.09} \\

TVAE 
& 8.88 {\scriptsize $\pm$ 2.09} 
& 65.43 {\scriptsize $\pm$ 6.22} 
& 0.49 {\scriptsize $\pm$ 0.04} 
& 17.04 {\scriptsize $\pm$ 0.82} \\

\bottomrule
\end{tabular}%
}

\renewcommand{\arraystretch}{1}

\captionof{table}{
RMSE obtained by training Random Forest on real versus synthetic data.
}
\label{table:RF}

\end{minipage}
\hfill
\begin{minipage}[t]{0.43\textwidth}
\centering
\vspace{-1pt}

\includegraphics[width=\linewidth]{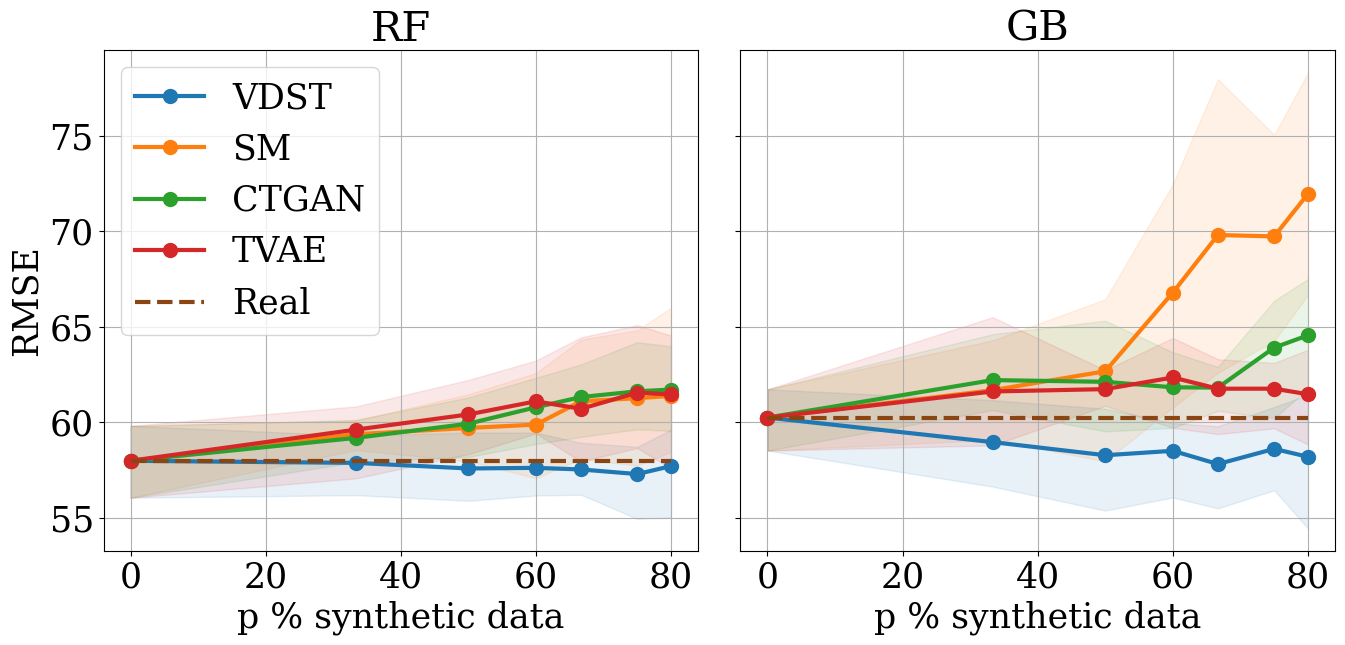}

\captionof{figure}{
Diabetes RMSE versus synthetic proportion $p=N_{\mathrm{synthetic}}/(N_{\mathrm{real}}+N_{\mathrm{synthetic}})$ (\%).
}
\label{fig:perc synth data}
\end{minipage}
\end{figure}

We evaluate downstream utility by training models on synthetic data only and testing on held-out real data, using real training sets of the same size as a baseline. For each of five random $80/20$ train/test splits, we generate five synthetic datasets per method, train a model on each, and report mean RMSE and standard deviation across splits. Results for a Random Forest model are shown in \Cref{table:RF}, while additional models are deferred to \Cref{sec:details expe data augmentation}.  Among the synthetic-data methods, VDST achieves the lowest mean RMSE on three of the four datasets.

We next augment a fixed real training set with increasing numbers of synthetic samples. \Cref{fig:perc synth data} shows RMSE versus the synthetic proportion, with a dashed line for training on real data alone. Shaded regions denote 20-80\% quantiles. Additional datasets and models are deferred to \Cref{sec:details expe data augmentation}.  We observe that augmenting real data with synthetic samples does not systematically improve predictive performance, and may even degrade it. Note that these findings are consistent with previous studies on ML efficiency for tabular synthetic data~\citep{manousakas2023usefulness,kotelnikov2023tabddpm}.  On Diabetes, VDST augmentation yields lower mean RMSE than the real-data baseline at several augmentation levels for both Random Forest and Gradient Boosting, although the uncertainty bands overlap.

\paragraph{Limitations and outlook.}
While our focus is on small-sample regimes, extending the proposed methods to larger datasets would benefit from scalable kernel approximations such as Nystr\"om or random-feature methods. Another promising direction is to develop principled hybrid objectives interpolating between score matching and Stein transport, combining the strengths of both approaches. Finally, a complete theoretical analysis should couple the statistical properties of the regression problems with the dynamical error induced by the learned transport, for instance through a mean-field analysis of the generated particle system.

\clearpage
\paragraph{Statement of AI Usage.} Version 5.5 of ChatGPT was used to help correct the proof of \Cref{thm: rate ST}, following the discovery of errors in it after the initial submission. It assisted in generating ideas and carrying out calculations to establish intermediate results in the proof of \Cref{thm: rate ST}, including the lemmas in Section D.2. However, the idea of distinguishing between the cases of bounded and unbounded kernels in the expectation analysis originated with the authors. The same version of ChatGPT was also used to perform probability and integral calculations in Sections D.1.2 and D.1.3. The same version of Codex available through ChatGPT was used to implement the algorithms and conduct the numerical experiments in Section \ref{sec:experiments}.

We confirm that the overall structure of the proof, the steps required to develop it, and the design and interpretation of the numerical experiments are entirely the work of the authors. The authors take full responsibility for all results presented in this paper.

\section{Acknowledgments}

A. Korba and C. Chazal acknowledge the support of ANR PEPR PDE-AI.

L. Wang acknowledges the King's Computational Research, Engineering and Technology Environment (CREATE) for the support of computational resources.

\bibliography{biblio}
\bibliographystyle{apalike}

\medskip

\newpage
\appendix
\onecolumn
\section{Proof of \Cref{prop:conditioning trick}}\label{sec:proof surrogate obj}
We use the fact that the conditional distribution of $\fX_t$ given $\Xs$ is $\fpits = \cN(e^{-t} \Xs, \sigma_t^2 I_d)$ (see \eqref{eq : OU process}). With this, we see that
\begin{align*}
	\partial_t\log\fpi_t(x_t)
	&= \frac{1}{\fpi_t(x_t)}
	\int \partial_t\fpits(x_t\mid\xs)\,\pis(\dd\xs) \\
	&= \int \partial_t\log\fpits(x_t\mid\xs)\,
	\frac{\fpits(x_t\mid\xs)}{\fpi_t(x_t)}\,\pis(\dd\xs) = \E_{\Xs\mid x_t}\!\left[\partial_t\log\fpits(x_t\mid\Xs)\right],
\end{align*}
and with similar calculations $\frac{\Delta \fpi_t(x_t)}{\fpi_t(x_t)} = \mathbb{E}_{\Xs | x_t} \left[\frac{\Delta \fpits(x_t|\Xs)}{\fpits(x_t|\Xs)}\right]$ so $- \partial_t \log \fpi_t (x_t) - \alpha \frac{\Delta \fpi_t}{\fpi_t} = \E_{\Xs | x_t}\left[\Psi_t(x_t,\Xs)\right]$.
We also have (as standardly used in SM),
 $\nabla \log \fpi_t(x_t) = \E_{\Xs|x_t} \left[\nabla \log \fpits (x_t|\Xs) \right]$. 
Hence, 
\begin{align*}
    S_{\fpi_t} v \ (x_t)   &= \nabla \log \fpi_t(x_t) \cdot v(x_t) + \nabla \cdot v (x_t)  \\
    &= \E_{\Xs|x_t} \left[\nabla \log \fpits (x_t|\Xs) \right]  \cdot  v (x_t) + \nabla \cdot v (x_t) \\
    &= \E_{\Xs|x_t} \left[\nabla \log \fpits (x_t|\Xs)   \cdot  v (x_t) + \nabla \cdot v (x_t)\right] \\
    &= \E_{\Xs|x_t} \left[ (S_{\fpits} v) (x_t|\Xs) \right].
\end{align*}
Therefore, by Jensen's inequality, the objective can be written and upper-bounded as 
\begin{align*}
    &\E_{\fX_t \sim \fpi_t}  \left[\left( S_{\fpi_t} v \ (\fX_t) +  \partial_t \log \fpi_t(\fX_t) + \alpha \frac{\Delta \fpi_t(\fX_t)}{\fpi_t(\fX_t)}\right)^2 \right] \\ 
  & = \E_{\fX_t \sim \fpi_t}  \left[ \left(\E_{\Xs|\fX_t} \left[S_{\fpits} v \ (\fX_t|\Xs) -  \Psi_t(\fX_t,\Xs)\right]\right)^2 \right] \label{eq:before_jensen}\\
  & \le \E_{\fX_t \sim \fpi_t}  \left[ \E_{\Xs|\fX_t} \left[(S_{\fpits} v (\fX_t|\Xs) -  \Psi_t(\fX_t,\Xs))^2\right] \right] \\
    &= \E_{\Xs,\varepsilon_t} \left[\left( S_{\fpits} v \ 
    (\Xs e^{-t} + \sigma_t \varepsilon_t|\Xs) - \Psi_t(\Xs e^{-t} + \sigma_t \varepsilon_t,\Xs)\right)^2 \right].
\end{align*}
 The identities \eqref{eq:conditional_space_score_ou} and \eqref{eq:conditional_time_score_ou} follow by direct computation from the Gaussian kernel in \eqref{eq : OU process}.
\\

\section{Additional details for \Cref{sec:stein transport generative} }
\label{app:additional details}

\subsection{Solution in an RKHS for Stein transport}\label{sec: proof rkhs closd form sol}
We provide here the proof for \Cref{prop:rkhs_closed_form_sol}. 
Applying the representer theorem (Theorem 3 in \cite{nusken2024stein}) to $u'_j(v) = S_{\fpits} v(\Xs^{(j)} e^{-t} + \sigma_t \varepsilon_t^{(j)} |\Xs^{(j)})$ and $y_j = \Psi_t(\Xs^{(j)} e^{-t} + \sigma_t \varepsilon_t^{(j)},\Xs^{(j)})$ we obtain a solution to (\ref{eq:discret_pb}) which is, following the proof of Appendix A.1.1 in \cite{nusken2024stein}:
\begin{gather*}
    \vsol[t] = \frac1n \sum_{j=1}^n \phi_j \left(k(.,\fX_t^{(j)}) \nabla \log \fpits(\fX_t^{(j)}|\Xs^{(j)}) + \nabla_2 k(.,\fX_t^{(j)}) \right) \\
    \text{s.t} \quad (\frac1n \Xi_t + \lambda I_{n}) \phi = \bm{\Psi}_t.
\end{gather*}
The previous expression can be simplified using that 
\begin{align*}
  \nabla \log \fpits (\fX_t^{(j)}|\Xs^{(j)}) &= -\frac{\fX_t^{(j)} - e^{-t} \Xs^{(j)}}{\sigma_t^2} = \frac{-\varepsilon_t^{(j)}}{\sigma_t}.
\end{align*}

\subsection{Solution for vectorised Stein transport}\label{sec:vectorization}

Let $\Xs$ be a sample from the data distribution. We now detail the different objects appearing in the surrogate objective.
A noised sample can be written as:
\begin{equation*}
\fX_t := \Xs e^{-t} + \sigma_t \varepsilon_t
\end{equation*}
The conditional Stein operator (evaluated at a noised sample) can be written as:
\begin{equation*}
S_{\fpits} v (\fX_t,\Xs) = (\nabla \cdot v)(\fX_t) - \frac{\varepsilon_t}{\sigma_t} \cdot v(\fX_t).
\end{equation*}
The directional conditional Stein operator (evaluated at a noised sample) is:
\begin{equation*}
S^\coo_{\fpits} v^\coo (\fX_t|\Xs) = (\partial_\coo v^\coo)(\fX_t) - \frac{\varepsilon_{t}^{\coo}}{\sigma_t}  v^{\coo}(\fX_t), \qquad \coo = 1,\ldots, d.
\end{equation*}
We have
\begin{equation*}
\sum_{\coo=1}^d S^\coo_{\fpits} v^{\coo} (\fX_t|\Xs) = S_{\fpits} v (\fX_t|\Xs).
\end{equation*}
The Stein target, evaluated at the noised sample, is
\begin{align*}
\Psi_t(\fX_t,\Xs)
&= -\partial_t \log \fpits(\fX_{t}|\Xs) - \alpha \frac{\Delta \fpits(\fX_{t}|\Xs)}{\fpits(\fX_{t}|\Xs)} \\
&= \frac{e^{-t}}{\sigma_t} \langle \Xs, \varepsilon_t \rangle
+ \frac{e^{-2t}+\alpha}{\sigma_t^2}\bigl(d-\|\varepsilon_t\|^2\bigr).
\end{align*}
We also introduce the directional term:
\begin{equation*}
 \Psi_t^{\; \coo} (\fX_{t},\Xs) = \frac{e^{-t}}{\sigma_{t}}\, \Xs^{\coo}\varepsilon_{t}^{\coo}
+\frac{e^{-2t}+\alpha}{\sigma_{t}^{2}}\bigl(1-(\varepsilon_{t}^{\coo})^{2}\bigr), \qquad \coo=1,\ldots,d.
\end{equation*}
so that
\begin{equation*}
\sum_{\coo=1}^d \Psi_t^{\; \coo}  (\fX_{t},\Xs) =\Psi_t(\fX_t,\Xs)
\end{equation*}
Hence the surrogate Stein objective can be written as:
\begin{equation*}
\E_{\Xs,\varepsilon_t} \left[\left( S_{\fpits} v (\fX_{t}|\Xs) -\Psi_t(\fX_t,\Xs) \right)^2 \right] = \E_{\Xs,\varepsilon_t} \left[\left( \sum_{\coo=1}^d \left( S^{\coo}_{\fpits} v^{\coo} (\fX_{t}|\Xs)- \Psi_t^{\; \coo}  (\fX_{t},\Xs)  \right) \right)^2 \right]
\end{equation*}
and the vectorised Stein objective can be written as:
\begin{equation*}
\sum_{\coo=1}^d
\E_{\Xs,\varepsilon_t} \left[\left( S^{\coo}_{\fpits} v^{\coo} (\fX_{t}|\Xs) - \Psi_t^{\coo}(\fX_{t},\Xs)  \right)^2 \right].
\end{equation*}
Below, we provide the closed-form minimiser for the empirical regularised version of the vectorised Stein objective.
\begin{proposition}\label{prop: rkhs closed form sol vdst}
The unique minimiser of \eqref{eq:vec pb} in the RKHS $\mathcal{H}$ is given by
\begin{gather*}
\vsol[t]^\coo
=
\frac{1}{n}
\sum_{j=1}^{n}
\phi^{\coo, j}
\left(
- k(\cdot,\fX_{t}^{(j)}) \frac{\varepsilon^{\coo,(j)}_{t}}{\sigma_{t}}
+
\frac{\partial k}{\partial_{2} x^{\coo}}(\cdot,\fX_{t}^{(j)})
\right),
\\
\text{s.t} \qquad
\left(
\frac{1}{n}\Xi_t^{\coo}
+
\lambda I_{n}
\right)\phi^{\coo}
=
\bm{\Psi}_t^{\coo},
\end{gather*}
where $\bm{\Psi}_t^{\coo} = \bigl(\Psi_t^{\coo}(\fX_{t}^{(j)},\Xs^{(j)})\bigr)_{j=1}^{n}$.
Writing $x_i=\fX_t^{(i)}$ and $\varepsilon_i=\varepsilon_t^{(i)}$, the directional Gram matrix has entries
\begin{align*}
(\Xi_t^{\coo})_{ij}
&= \frac{\varepsilon_i^{\coo}\varepsilon_j^{\coo}}{\sigma_t^2}k(x_i,x_j)
+\partial_{1\coo}\partial_{2\coo}k(x_i,x_j) \\
&\quad-\frac{\varepsilon_i^{\coo}}{\sigma_t}\partial_{2\coo}k(x_i,x_j)
-\frac{\varepsilon_j^{\coo}}{\sigma_t}\partial_{1\coo}k(x_i,x_j).
\end{align*}
Here, $\partial_{1\coo}$ and $\partial_{2\coo}$ differentiate the $\coo$-th coordinate of the first and second kernel arguments, respectively.
The full Gram matrix in \Cref{prop:rkhs_closed_form_sol} satisfies $\Xi_t=\sum_{\coo=1}^d\Xi_t^{\coo}$; each coordinate problem uses its own $\Xi_t^{\coo}$.
\end{proposition}
\section{Additional details on the algorithms}
\label{app:pseudo code}

\subsection{Vectorised  Stein Transport (VST)}\label{sec:vdst}
The VST algorithm is as follows.

\begin{algorithm}[H]
\centering
\begin{algorithmic}[1]
\REQUIRE time grid $\{0=t_0<t_{1}<\cdots<t_{m} = T\}$, training samples $(\Xs^{(j)})_{j=1}^{n}$, number of generated samples $p$, regularisation parameter $\lambda > 0$, stochastic parameter $\alpha\ge0$.
\ENSURE synthetic samples $(\bX_{T}^{(r)})_{r=1}^p$.
\STATE Initialize $\bX_0^{(r)}\sim \gamma_d$ for $r=1,\dots, p$.
\FOR{$i = 0$ to $m-1$}
\STATE Simulate noised training samples $\fX_{T - t_{i}}^{(j)} = \Xs^{(j)} e^{-(T-t_{i})} + \sigma_{T-t_{i}} \varepsilon_{T - t_{i}}^{(j)}, \quad \varepsilon_{T-t_i}^{(j)}\sim\gamma_d$, for $j=1,\ldots,n$.
    \STATE For each coordinate $\ell=1,\ldots,d$, solve the system with $\Xi_{T-t_i}^{\ell}$ and $\bm{\Psi}_{T-t_i}^{\ell}$ in Proposition \ref{prop: rkhs closed form sol vdst}; combine the scalar fields into $\vsol[T-t_i]$.
\STATE Evolve synthetic samples: $\bX_{ t_{i+1}}^{(r)}= \bX_{t_{i}}^{(r)} -(t_{i+1}-t_{i})\vsol[T - t_i](\bX_{t_{i}}^{(r)}) +\sqrt{2\alpha(t_{i+1}-t_{i})}\eta_{t_{i}}^{(r)}$, $\eta_{t_{i}}^{(r)}\sim\gamma_{d}$.
\ENDFOR
\end{algorithmic}
\caption{Vectorised  Stein Transport (VST)}
\label{alg:VDST}
\end{algorithm}

\subsection{Algorithms: SM and PF}\label{sec:sm_algo}
We provide the algorithms for SM and PF as follows. 

\begin{algorithm}[H]
\centering
\begin{algorithmic}[1]
\REQUIRE time grid $\{0=t_0<t_{1}<\cdots<t_{m} = T\}$, training samples $(\Xs^{(j)})_{j=1}^{n}$, number of generated samples $p$, regularisation parameter $\lambda > 0$.
\ENSURE synthetic samples $(\bX_{T}^{(r)})_{r=1}^p$.
\STATE Initialize $\bX_0^{(r)}\sim \gamma_d$ for $r=1,\dots, p$.
\FOR{$i = 0$ to $m-1$}
\STATE Simulate $\fX_{T - t_{i}}^{(j)} = \Xs^{(j)} e^{-(T-t_{i})} + \sigma_{T-t_{i}} \varepsilon_{T - t_{i}}^{(j)}, \quad \varepsilon_{T-t_i}^{(j)}\sim\gamma_d$, for $j=1,\ldots,n$.
    \STATE Solve the linear system in \eqref{eq:sm_linear_system} at forward time $T - t_{i}$, return the score estimate $\hat s_{T-t_i,\lambda}$.
    \STATE Evolve synthetic samples:  $\bX_{ t_{i+1}}^{(r)}= \bX_{t_{i}}^{(r)} +(t_{i+1}-t_{i})(\bX_{t_{i}}^{(r)} + 2{\hat s_{T-t_i,\lambda}}(\bX_{t_{i}}^{(r)}) )+\sqrt{2(t_{i+1}-t_{i})}\eta_{t_{i}}^{(r)}$, $\eta_{t_{i}}^{(r)}\sim\gamma_{d}$.
\ENDFOR
\end{algorithmic}
\caption{Kernel Score Matching (SM)}
\label{alg:SM}
\end{algorithm}

\begin{algorithm}[H]
\centering
\begin{algorithmic}[1]
\REQUIRE time grid $\{0=t_0<t_{1}<\cdots<t_{m} = T\}$, training samples $(\Xs^{(j)})_{j=1}^{n}$, number of generated samples $p$, regularisation parameter $\lambda > 0$.
\ENSURE synthetic samples $(\bX_{T}^{(r)})_{r=1}^p$.
\STATE Initialize $\bX_0^{(r)}\sim \gamma_d$ for $r=1,\dots, p$.
\FOR{$i = 0$ to $m-1$}
\STATE Simulate $\fX_{T - t_{i}}^{(j)} = \Xs^{(j)} e^{-(T-t_{i})} + \sigma_{T-t_{i}} \varepsilon_{T - t_{i}}^{(j)}, \quad \varepsilon_{T-t_i}^{(j)}\sim\gamma_d$, for $j=1,\ldots,n$.
    \STATE Solve the linear system in \eqref{eq:sm_linear_system} at forward time $T - t_{i}$, return the {score estimate $\hat s_{T-t_i,\lambda}$}.
    \STATE Evolve synthetic samples:  $\bX_{ t_{i+1}}^{(r)}= \bX_{t_{i}}^{(r)} +(t_{i+1}-t_{i})(\bX_{t_{i}}^{(r)} + {\hat s_{T-t_i,\lambda}}(\bX_{t_{i}}^{(r)}) )$.
\ENDFOR
\end{algorithmic}
\caption{Kernel Probability Flow (PF)}
\label{alg:PF}
\end{algorithm}

\section{Proof of \Cref{thm: rate ST}}\label{app:proofs rate}

This section is devoted to the proofs of \Cref{thm: rate ST} and \Cref{corr:convergence rate}. It consists of five subsections. The first is a collection of small results useful for proving \Cref{thm: rate ST}. The second contains two lemmas that provide bounds for classical ridge regression but are adapted to the case where the kernel is unbounded. The third is the proof of \cref{thm: rate ST}. The fourth section proves \Cref{corr:convergence rate}. The fifth section provides a comparison with the case of score matching.

Throughout this section, we will use the pairs of random variables $(\fX_t,\Xs)$, $(\fX_t,\varepsilon_t)$, and $(\Xs,\varepsilon_t)$ interchangeably, choosing the one that best suits the situation, given that all three pairs provide the same information.

\subsection{Auxiliary results}\label{sec:intermediary results}
To simplify notation, define the random variable $z_t = (\fX_t, \Xs)$ with law $\pi_{z_t} = \pi_{\fX_t,\Xs}$ and recall that $\Psi_t(z_t) = - \partial_t\log\fpits(\fX_t|\Xs) - \alpha \frac{\Delta \fpits (\fX_t|\Xs)}{\fpits (\fX_t|\Xs)}$.
\\

Recall that the domain of $S_{\fpits}$ is 
\begin{equation}
\label{eq:def W}
\dspi = \{v \in L^2(\fpi_t) : \nabla v \in L^2(\fpi_t)\},
\end{equation}
equipped with the norm 
\begin{equation}
\label{eq:def W norm}
\|v\|_{W^{1,2}(\fpi_t)} = \left( \|v\|^2_{L^2(\fpi_t)} + \sum_{i=1}^d \|\nabla v_i \|^2_{L^2(\fpi_t)} \right)^{\frac12}
.
\end{equation}
The following lemmas are necessary intermediate results in the proof for \Cref{thm: rate ST}. 
\subsubsection{Conditional Stein RKHS and kernel}\label{sec: def of tiH and tik}
The following proposition states that the space induced by the action of $S_{\fpits} $ on $\cH^d$ is an RKHS not only over the variable $\fX_t$ but also over the pair $z_t = (\fX_t, \Xs)$. The corresponding kernel is very similar to the Stein kernel in $\fX_t$, but it also takes into account the variable $\Xs$ in which it is affine. 

\begin{proposition}\label{prop: stein conditional rkhs} Suppose \Cref{asspt:regularity of k} holds.
 The space  $\tiH = S_{\fpits} \cH^d = \{S_{\fpits} v, \ v \in \cH^d \}$  is an RKHS on $\R^d \times \R^d$ with kernel 
  $$\tik(z_t,z_t') =  \langle r_{z_t}, r_{z_t'} \rangle_{\cH^d}, \quad r_{z_t} = \nabla \log \fpits(\fX_t|\Xs) k(.,\fX_t) + \nabla_2 k(.,\fX_t).$$ Moreover, $\forall v \in \cH^d$ and $z_t = (\fX_t, \Xs) \in \R^d \times \R^d$, $$S_{\fpits} v(\fX_t,\Xs) = \langle v, r_{z_t} \rangle_{\cH^d}.$$
\end{proposition}
\begin{proof} This result can be shown by following the same outline of the proof of Theorem 1 in \cite{oates2017control} for the RKHS with Stein kernel. By \citet[Lemma~4.34 and Corollary~4.36]{steinwart2008support}, \Cref{asspt:regularity of k} implies that every $f\in\cH$ is continuously differentiable and, for every $x\in\R^d$ and coordinate $\ell$,
\[
\partial_{2\ell}k(\cdot,x)\in\cH,
\qquad
\partial_\ell f(x)=\langle f,\partial_{2\ell}k(\cdot,x)\rangle_{\cH}.
\]
Consequently, $\nabla_2k(\cdot,x)\in\cH^d$. The conditional Gaussian density $\fpits$ is smooth and strictly positive for $t>0$, so $\nabla\log\fpits(\fX_t|\Xs)$ is well defined. Thus $\tiH$ is well defined and $r_{z_t}\in\cH^d$.

For $v\in \cH^d$, $z_t=(\fX_t,\Xs) \in \R^d \times \R^d$
\begin{align*}
    S_{\fpits} v (\fX_t,\Xs) &= \langle v(\fX_t), \nabla {\log\fpits}(\fX_t|\Xs) \rangle + \nabla \cdot v (\fX_t) \\
    &= \langle v, \nabla {\log\fpits} (\fX_t|\Xs) k(.,\fX_t)  \rangle_{\cH^d} + \langle v, \nabla_2 k(.,\fX_t) \rangle_{\cH^d} \\
    &= \langle v , r_{z_t} \rangle_{\cH^d}.
\end{align*}
In this three-line calculation, the second equality uses the ordinary and derivative reproducing properties coordinatewise, and the final equality follows from the definition of $r_{z_t}$. In particular,
\[
\nabla\cdot v(\fX_t)
=\sum_{i=1}^d\langle v_i,\partial_{2i}k(\cdot,\fX_t)\rangle_{\cH}
=\langle v,\nabla_2k(\cdot,\fX_t)\rangle_{\cH^d}.
\]
Hence,
\begin{equation*}
    \tiH = S_{\fpits} \cH^d = \left\{g:\R^{2d}\to\R \ \text{such that } g(z_t) = \langle v, r_{z_t} \rangle_{\cH^d}, \; v \in \cH^d \right\}.
\end{equation*}
Now let us endow $\tiH$ with a Hilbert space structure. For $g \in \tiH$, let 
\begin{equation*}
    \|g\|_{\tiH} = \inf_{v \in \cH^d} \{\|v\|_{\cH\revnew{{}^d}}, \quad \text{such that }\ S_{\fpits} v = g \}.
\end{equation*}
We conclude using Theorem 4.21 in \cite{steinwart2008support}, which ensures that with this structure, $\tiH$ is an RKHS with kernel 
\begin{equation*}
    \tik (z_t,z_t') = \langle r_{z_t}, r_{z_t'} \rangle_{\cH^d}.\qedhere
\end{equation*}
\end{proof}

\subsubsection{The conditional Stein kernel $\tik$ is bounded in expectation and with high probability}

\begin{lemma}\label{lem: tail chi2}
    Let $U$ be a $\chi^2$ random variable with $d$ degrees of freedom. For $l \ge 2d$, 
    \begin{equation*}\mathbb{P}(U > l) \le e^{-\frac{(l-2d)}{3}}.
    \end{equation*}
\end{lemma}
\begin{proof}
From \cite{laurent2000adaptive}, Lemma 1, 
\begin{equation*}
\mathbb{P}\!\left(U\ge d+  2\sqrt{dx}+2x\right)\le e^{-x}. 
\end{equation*}
If we choose $x = \frac{(l-2d)}{3}$, then $d+  2\sqrt{dx}+2x \le l$ so $$\mathbb{P}(U > l) \le \mathbb{P}(U > d+  2\sqrt{dx}+2x) \le e^{-\frac{(l-2d)}{3}}.$$
\end{proof}

\begin{lemma}\label{lem:bound-tik-zz}
Fix $t>0$ and suppose \Cref{asspt:regularity of k} holds. Then
\begin{align*}
\E[\tik(z_t,z_t)]
&\le 2d\kB\left(1+\frac{d}{\sigma_t^2}\right),\\
\E[\tik(z_t,z_t)^2]
&\le 8d^2\kB^2\left(1+\frac{d(d+2)}{\sigma_t^4}\right).
\end{align*}
Moreover, for every $B>0$,
\begin{equation*}
\mathbb P\!\left(\tik(z_t,z_t)>B^2\right)
\le \exp(d)\exp\!\left[
-\frac{\sigma_t^2}{3}\left(\frac{B^2}{2d\kB}-1\right)\right].
\end{equation*}
\end{lemma}
\begin{proof}
Write $x=\fX_t$ and
\[
b(z_t)=\nabla\log\fpits(\fX_t\mid\Xs)
=\frac{e^{-t}\Xs-\fX_t}{\sigma_t^2}
=-\frac{\varepsilon_t}{\sigma_t},
\qquad \varepsilon_t\sim\cN(0,I_d).
\]
By \Cref{prop: stein conditional rkhs},
$r_{z_t}=b(z_t)k(\cdot,x)+\nabla_2k(\cdot,x)$ and
$\tik(z_t,z_t)=\|r_{z_t}\|_{\cH^d}^2$.
The ordinary and derivative reproducing identities give
\[
\|k(\cdot,x)\|_{\cH}^2=k(x,x)\le\kB,
\qquad
\|\nabla_2k(\cdot,x)\|_{\cH^d}^2
=\sum_{j=1}^d\partial_{1j}\partial_{2j}k(x,x)\le d\kB.
\]
Thus, using $\|u+v\|^2\le2\|u\|^2+2\|v\|^2$ in $\cH^d$,
\begin{align*}
\tik(z_t,z_t)
&\le 2\|b(z_t)k(\cdot,x)\|_{\cH^d}^2
   +2\|\nabla_2k(\cdot,x)\|_{\cH^d}^2\\
&\le 2\kB\bigl(\|b(z_t)\|^2+d\bigr)\\
&\le 2d\kB\left(1+\frac{\|\varepsilon_t\|^2}{\sigma_t^2}\right).
\end{align*}
This bound does not assume that $\nabla_2k(x,x)$ vanishes.
Set $U=\|\varepsilon_t\|^2\sim\chi_d^2$. Since
$\E U=d$ and $\E U^2=d(d+2)$, the first moment bound follows immediately.
For the second, use $(1+a)^2\le2(1+a^2)$ for $a\ge0$ to obtain
\[
\E[\tik(z_t,z_t)^2]
\le8d^2\kB^2\left(1+\frac{\E U^2}{\sigma_t^4}\right).
\]
For the tail, put
$\ell_B=\sigma_t^2\bigl(B^2/(2d\kB)-1\bigr)$.
The pointwise bound implies
$\mathbb P(\tik(z_t,z_t)>B^2)\le\mathbb P(U>\ell_B)$.
If $\ell_B\ge2d$, \Cref{lem: tail chi2} gives
\[
\mathbb P(U>\ell_B)
\le\exp\!\left(-\frac{\ell_B-2d}{3}\right)
\le\exp(d)\exp(-\ell_B/3).
\]
If $\ell_B<2d$, the last expression exceeds $1$, so it still bounds
$\mathbb P(U>\ell_B)$. This proves the stated bound for every $B>0$.
\end{proof}

\subsubsection{The conditional Stein operator is continuous}\label{sec:densenessHtilde}

\begin{lemma}\label{lem: gaussian integral ineq}
    If $\nu$ is a standard Gaussian measure on $\R^d$  and $f \in W^{1,2}(\nu) $, there exists $C >0$ independent of $f$ such that $\| x \cdot f \|_{L^2(\nu)}^2 \le C \left({\|f\|_{L^2(\nu)}^2} + \int  \|Jf(x)\|_{F}^2 \ \dd\nu(x)\right)$  where $(x \cdot f) : x \rightarrow x^T f(x)  $ and $Jf$ is the Jacobian matrix of $f$.
\end{lemma}
\begin{proof}
    First, take $f\in C_c^\infty(\R^d;\R^d)$. By Cauchy-Schwarz and integration by parts,
    \begin{align*}
    \| x \cdot f \|_{L^2(\nu)}^2 &= \int \left(x^T f(x)\right)^2 \dd \nu(x) \\
    & \le  \int \|x\|^2 \|f(x)\|^2 \dd \nu(x) \\
    & =  \frac1{(2\pi)^{d/2}} \int\left(x e^{-\|x\|^2/2}\right)^T  \left(x \|f(x)\|^2 \right) \dd x \\
    & =  \int \nabla \cdot \left( x \|f(x)\|^2\right) \dd \nu(x).
    \end{align*}
The divergence term is 
\begin{align*}
    \nabla \cdot \left(x \|f(x)\|^2\right) &= d\|f(x)\|^2 + 2 x^T Jf(x)\revnew{{}^\top}  f(x), 
\end{align*}
where $Jf$ is the Jacobian matrix of $f$. Integrating the first term gives 
\begin{equation*}
    \int  d\|f(x)\|^2 \dd \nu(x) =  d\|f\|_{L^2(\nu)}^2,
\end{equation*}The second term satisfies $x^T Jf(x)\revnew{{}^\top}  f(x) \le \|x\| \|Jf(x)\|_{op}\|f(x)\| \le \|Jf(x)\|_{F} \|x\| \|f(x)\| $ where $\|.\|_{op}$ denotes the operator norm and $\|.\|_{F}$ denotes the Frobenius norm. Using Young's inequality, $ab \le \frac{a^2}{2} + \frac{b^2}{2}$ applied to $a = 2 \|Jf(x)\|_{F}$ and $b =  \|x\| \|f(x)\|$,
\begin{align*}
    2 \int x^T Jf(x)\revnew{{}^\top} f(x) \dd \nu(x) &\le  \int  2 \|Jf(x)\|_{F} \|x\| \|f(x)\| \dd\nu(x) \\
    &\le 2 \int   \|Jf(x)\|_{F}^2 \ \dd\nu(x)\ + \frac12 \int  \|x\|^2 \|f(x)\|^2 \dd\nu(x).
\end{align*}
Gathering everything gives
\begin{align*}& \int \|x\|^2 \|f(x)\|^2 \dd \nu(x) \le  d\|f\|_{L^2(\nu)}^2 +  2\int  \|Jf(x)\|_{F}^2 \ \dd\nu(x) + \frac12 \int  \|x\|^2 \|f(x)\|^2 \dd\nu(x)  \\
&\Leftrightarrow \int \|x\|^2 \|f(x)\|^2 \dd \nu(x) \le 2 \left( d\|f\|_{L^2(\nu)}^2 + 2\int  \|Jf(x)\|_{F}^2 \ \dd\nu(x)\right).
\end{align*}
So,
 $$\| x \cdot f \|_{L^2(\nu)}^2 \le C \left( \|f\|_{L^2(\nu)}^2 + \int  \|Jf(x)\|_{F}^2 \dd\nu(x)\right),$$ 
 where $C = \max \{ 2d, 4\}$. For general $f \in W^{1,2}(\nu)$, approximate by a sequence $f_k \subset  C_c^\infty(\R^d;\R^d)$  and apply Fatou's lemma to $x \mapsto |x \cdot f_k(x)|^2$.
\end{proof}

 \begin{proposition}\label{prop : S_pi continuity}
    For every fixed $t>0$, the conditional Stein operator $S_{\fpits} : \dspi \rightarrow L^2(\pi_{z_t})$ is continuous.
\end{proposition}
\begin{proof}
    As $S_{\fpits}$ is linear, it is enough to prove that $\sup_{v \in \dspi, \|v \|_{\dspi} = 1} \| S_{\fpits} v \|_{L^2(\pi_{z_t})} < + \infty$. Indeed, let $v \in \dspi$.
\begin{align*}
     \| S_{\fpits} v \|^2_{L^2(\pi_{z_t})} & =  \int (S_{\fpits} v (x_t,\xs))^2 \ \dd \pi_{\fX_t,\Xs}(x_t,\xs)   \\
     & = \int \left(\langle \nabla \log \fpits(x_t|\xs), v(x_t) \rangle + \nabla\cdot v(x_t) \right)^2 \ \dd \pi_{\fX_t,\Xs}(x_t,\xs) \\
     & \le 2 \int \langle \nabla \log \fpits(x_t|\xs), v(x_t) \rangle^2  \ \dd \pi_{\fX_t,\Xs}(x_t,\xs) + 2\int  \left(\nabla\cdot v(x_t)\right)^2  \ \dd \fpi_{t}(x_t).\\
\end{align*}
Recalling that $\fX_t = e^{-t} \Xs + \sigma_t \varepsilon_t$, with $\varepsilon_t \sim \pi_{\varepsilon} = \cN(0,I_d)$,
and that $\Xs$ and $\varepsilon_t$ are independent, we have $\nabla \log \fpits(x_t|\xs) = \frac{-\varepsilon_t}{\sigma_t}$. A change of variables from $(x_t, \xs) \sim \pi_{\fX_t,\Xs}$ to $(\xs, \varepsilon_t) \sim \pi_{\star,\varepsilon} = \pi_\star \otimes \pi_{\varepsilon}$ gives
\begin{align*}
 & \int \langle \nabla \log \fpits(x_t|\xs), v(x_t) \rangle^2  \ \dd \pi_{\fX_t,\Xs}(x_t,\xs) = \int \int \left\langle \frac{\varepsilon_t}{\sigma_t}, v(e^{-t} \xs + \sigma_t \varepsilon_t) \right\rangle^2  \ \dd \pi_{\varepsilon}(\varepsilon_t) \dd \pi_{\star}(\xs).  \\
\end{align*}
For $\pi_\star$-almost every $\xs$, set
$f_{\xs}(\varepsilon_t)=v(e^{-t}\xs+\sigma_t\varepsilon_t)\in W^{1,2}(\pi_{\varepsilon})$.
By the chain rule, $Jf_{\xs}(\varepsilon_t)=\sigma_t Jv(e^{-t}\xs+\sigma_t\varepsilon_t)$.
Applying \Cref{lem: gaussian integral ineq}, with $C_d=\max\{2d,4\}$, gives
\begin{align*}
&\int\left\langle\frac{\varepsilon_t}{\sigma_t},f_{\xs}(\varepsilon_t)\right\rangle^2
\dd\pi_{\varepsilon}(\varepsilon_t) \\
&\quad\le\frac{C_d}{\sigma_t^2}\left(
\|f_{\xs}\|_{L^2(\pi_{\varepsilon})}^2
+\int\|Jf_{\xs}(\varepsilon_t)\|_F^2\dd\pi_{\varepsilon}(\varepsilon_t)\right).
\end{align*}
Here $C_d$ is independent of $\xs$ and $t$. Integrating over $\pi_\star$ and using
$\|Jf_{\xs}(\varepsilon_t)\|_F^2=\sigma_t^2\|Jv(e^{-t}\xs+\sigma_t\varepsilon_t)\|_F^2$, we obtain
\begin{align*}
&\int\langle\nabla\log\fpits(x_t|\xs),v(x_t)\rangle^2
\dd\pi_{\fX_t,\Xs}(x_t,\xs) \\
&\quad\le\frac{C_d}{\sigma_t^2}\|v\|_{L^2(\fpi_t)}^2
+C_d\int\|Jv(x_t)\|_F^2\dd\fpi_t(x_t).
\end{align*}
Combining this with $(\nabla\cdot v)^2\le d\|Jv\|_F^2$ yields
\begin{align*}
\|S_{\fpits}v\|_{L^2(\pi_{z_t})}^2
&\le\frac{2C_d}{\sigma_t^2}\|v\|_{L^2(\fpi_t)}^2
+2(C_d+d)\int\|Jv(x_t)\|_F^2\dd\fpi_t(x_t) \\
&\le C_t'\|v\|_{\dspi}^2,
\end{align*}
where $C_t'=\max\{2C_d/\sigma_t^2,\,2(C_d+d)\}<\infty$ for every fixed $t>0$.

\end{proof}

\subsubsection{The conditional Stein RKHS $\tiH$ is dense in the image of $S_{\fpits}$}

\begin{proposition}\label{prop: H tilde density}
    Suppose \Cref{asspt:regularity of k} and \Cref{asspt:H^d dense in W12} hold. Then $\tiH$ is dense in $S_{\fpits} \dspi$.
\end{proposition}
\begin{proof}
Let $g \in S_{\fpits} \dspi$. By definition, there exists $v \in \dspi$ such that $g = S_{\fpits} v$. As $\cH^d$ is dense in $\dspi$, there is a sequence $(v_n)_{n \geq 1} \subseteq \cH^d$ which converges to $v$. For $n\geq 1$, denote $g_n = S_{\fpits} v_n \in \tiH$. By continuity of $S_{\fpits}$ established in \Cref{prop : S_pi continuity}, the sequence $(g_n)_{n\geq1}$ converges to $g$. Thus, $\tiH$ is dense in $S_{\fpits} \dspi$. 
\end{proof}

\subsubsection{Orthogonal decomposition of the Stein target ($\Psi_t$) and resulting properties}
In this section we introduce the orthogonal decomposition  of $\Psi_t$ in $L^2(\pi_{z_t}) = \overline{\tiH} \overset{\bot}{\oplus} \tiH^{\bot}$: $\Psi_t = h_t + h_t^{\bot}$ with $h_t \in \overline{\tiH}$ and $h_t^{\bot} \in \tiH^{\bot}$.
\begin{proposition}\label{prop : inf of L^ST_c}
    Suppose Assumption~\ref{asspt:Xstar second moment finite}, \Cref{asspt:regularity of k} and \Cref{asspt:H^d dense in W12} hold. Then $\inf_{v \in \dspi} \fR^c_{t}(v) = \|h_t^{\bot}\|^2_{L^2(\pi_{z_t})}$.
\end{proposition}
\begin{proof}
   We can write 
    \begin{align*}
       \inf_{v \in \dspi} \fR^c_{t}(v) &=  \inf_{v \in \dspi} \|S_{\fpits} v - \Psi_t \| ^2_{L^2(\pi_{z_t})} \\
       &= \inf_{g \in S_{\fpits} \dspi} \|g - \Psi_t \| ^2_{L^2(\pi_{z_t})} \\
       &= \inf_{g \in S_{\fpits} \dspi} \|g - (h_t + h_t^{\bot}) \| ^2_{L^2(\pi_{z_t})}.
    \end{align*}
      By \Cref{prop: H tilde density}, $\tiH$ is dense in $S_{\fpits} \dspi$. As $\tiH$ is included in $S_{\fpits} \dspi$, we have in fact $\overline{\tiH} = \overline{S_{\fpits} \dspi}$  and finally
      \begin{equation*}
          \inf_{v \in \dspi} \fR^c_{t}(v) = \inf_{g \in \overline{\tiH}} \|g - (h_t + h_t^{\bot}) \| ^2_{L^2(\pi_{z_t})} = \|h_t^{\bot}\|^2_{L^2(\pi_{z_t})}.
      \end{equation*}
    
\end{proof}

\begin{lemma}[Control of the orthogonal component]\label{lemma: bound E h^T^2}
Fix $t>0$ and suppose \Cref{asspt:regularity of k} and
\Cref{asspt:Xstar second moment finite} hold. Then
\begin{equation*}
\E[h_t^{\bot}(z_t)^2]
\le 2d\frac{(e^{-2t}+\alpha)^2}{\sigma_t^4}
   +\frac{e^{-2t}}{\sigma_t^2}\E[\|\Xs\|^2].
\end{equation*}
\end{lemma}
\begin{proof}
We first verify that the Stein target is square-integrable. Write
\[
a_t=\frac{e^{-2t}+\alpha}{\sigma_t^2},\qquad
\beta_t=\frac{e^{-t}}{\sigma_t},\qquad
U=\|\varepsilon_t\|^2,
\]
where $\varepsilon_t\sim\cN(0,I_d)$ is independent of $\Xs$.
The explicit conditional target is
\[
\Psi_t(z_t)=-a_t(U-d)+\beta_t\langle\varepsilon_t,\Xs\rangle.
\]
Since $U\sim\chi_d^2$, independence and Gaussian symmetry give
\begin{align*}
\E[(U-d)^2]&=2d,\\
\E[\langle\varepsilon_t,\Xs\rangle^2\mid\Xs]&=\|\Xs\|^2,\\
\E[(U-d)\langle\varepsilon_t,\Xs\rangle\mid\Xs]&=0.
\end{align*}
The last equality follows because, for each fixed value of $\Xs$,
the integrand is odd in $\varepsilon_t$.
Expanding the square and conditioning on $\Xs$ therefore yields
\begin{align*}
\E[\Psi_t(z_t)^2]
&=2da_t^2+\beta_t^2\E[\|\Xs\|^2]\\
&=2d\frac{(e^{-2t}+\alpha)^2}{\sigma_t^4}
  +\frac{e^{-2t}}{\sigma_t^2}\E[\|\Xs\|^2]<\infty.
\end{align*}
Thus $\Psi_t\in L^2(\pi_{z_t})$ by
\Cref{asspt:Xstar second moment finite}.

Now use the orthogonal decomposition
$\Psi_t=h_t+h_t^{\bot}$ in $L^2(\pi_{z_t})$.
Here the closure of $\tiH$ is taken in $L^2(\pi_{z_t})$.
Since $h_t\in\overline{\tiH}$ and
$h_t^{\bot}\in\tiH^{\bot}=(\overline{\tiH})^{\bot}$,
continuity of the inner product gives
$\langle h_t,h_t^{\bot}\rangle_{L^2(\pi_{z_t})}=0$.
Pythagoras' identity implies
\begin{equation}\label{eq: bound h^T < psi}
\E[h_t^{\bot}(z_t)^2]
=\E[\Psi_t(z_t)^2]-\E[h_t(z_t)^2]
\le\E[\Psi_t(z_t)^2].
\end{equation}
Combining this with the computed second moment proves the claim.
This argument does not require $h_t\in\tiH$ or an exact representation
$h_t=S_{\fpits}v$.
\end{proof}

\subsubsection{Solving Stein transport in $\tiH$}\label{sec:solving st in tiH}

We prove the result in the non-vectorised case, as the notation is simpler and the derivations are similar for the vectorised case.
\begin{proposition}[Stein transport in noise-augmented coordinates]\label{prop:noise augmentation non vec} Suppose \Cref{asspt:regularity of k} holds. Problem  \eqref{eq:discret_pb} is equivalent to
\begin{equation}\label{eq:ST augmented}
\frac{1}{n} \sum_{j=1}^n \left(g(z_t^{(j)}) - \Psi_t(z_t^{(j)}) \right)^2 + \lambda \| g \|^2_{\tiH},
\end{equation}
in the sense that the unique minimisers of \eqref{eq:discret_pb} and  {\eqref{eq:ST augmented}} are related via $\hat{g}_\lambda((\fX_t,\Xs)) = S_{\fpits}  \vsol[t](\fX_t\mid\Xs).$ 
\end{proposition}
\begin{proof}
By \Cref{prop: stein conditional rkhs}, $S_{\fpits} v(\fX_t\mid\Xs) = \langle v, r_{z_t} \rangle_{\cH^d}$.
The objective \eqref{eq:discret_pb} can now be written in the form 
\[
\frac1n\sum_{j=1}^n\big(\langle v, r_{z_t^{(j)}} \rangle_{\cH^d}-\Psi_t(z_t^{(j)})\big)^2+\lambda\|v\|_{\cH^d}^2,
\]
with unique minimiser
\begin{equation*}
\vsol[t] =\sum_{j=1}^n c_j\,r_{z_t^{(j)}}(\cdot),
\end{equation*}
for some coefficients $c\in\mathbb R^n$. The claim now follows from
\begin{equation*}
S_{\fpits}(\vsol[t])(\fX_t\mid\Xs) =\sum_{j=1}^n c_j\,\langle r_{z_t^{(j)}},r_{z_t}\rangle_{{\cH}^d} =\sum_{j=1}^n c_j\,\tik(z_t^{(j)},z_t),
\end{equation*}
noting that the coefficients $c$ solve 
\begin{equation*}
(\widetilde K+n\lambda I)c=\bm{\Psi_t}, \qquad \widetilde K_{j\ell}=\tik(z_t^{(j)},z_t^{(\ell)}),\quad \bm{\Psi}_{t,j}=\Psi_t(z_t^{(j)}).\qedhere
\end{equation*}
\end{proof}
This proposition immediately implies part (b) of \Cref{lem:var_targets}.
\\

For the vectorised objective, each $v^{\coo}:\R^d\to\R$ is scalar-valued but depends on the full input.
We use the same augmented variable $z_t=(\fX_t,\Xs)$, equivalently $(\Xs,\varepsilon_t)$ with the full noise vector.
For $z=(x,x_\star)$, write $\varepsilon_t(z)=(x-e^{-t}x_\star)/\sigma_t$ and define the directional feature and kernel
\begin{align*}
r_{t,z}^{\coo}(\cdot)
&=\partial_{2\coo}k(\cdot,x)-\frac{\varepsilon_t^{\coo}(z)}{\sigma_t}k(\cdot,x), \\
\widetilde{k}_t^{\coo}(z,z')
&=\langle r_{t,z}^{\coo},r_{t,z'}^{\coo}\rangle_{\cH}.
\end{align*}
Let $\widetilde{\mathcal H}_t^{\coo}$ be the RKHS associated with $\widetilde{k}_t^{\coo}$.
In particular, $(\Xi_t^{\coo})_{ij}=\widetilde{k}_t^{\coo}(z_t^{(i)},z_t^{(j)})$ for the matrix in \Cref{prop: rkhs closed form sol vdst}.
\begin{proposition}[Vectorised Stein transport in noise-augmented coordinates]
\label{prop:noise augmentation vect} Suppose \Cref{asspt:regularity of k} holds. For each $\coo=1,\ldots,d$, problem \eqref{eq:vec pb} is equivalent to
\begin{equation}
\label{eq:ST augmented vect}
\frac{1}{n} \sum_{j=1}^n \left(g^{\coo}(z_t^{(j)}) - \Psi_t^{\coo}(z_t^{(j)}) \right)^2
+ \lambda \Vert g^{\coo} \Vert^2_{\widetilde{\mathcal H}_t^{\coo}},
\end{equation}
in the sense that the unique minimisers of \eqref{eq:vec pb} and \eqref{eq:ST augmented vect} satisfy
\begin{equation*}
(g^{\coo})^*(z_t)=S^{\coo}_{\fpits}(v^{\coo})^*(\fX_t|\Xs).
\end{equation*}
\end{proposition}
\begin{proof}
The derivative reproducing property gives $S^{\coo}_{\fpits}f(x|x_\star)=\langle f,r_{t,z}^{\coo}\rangle_{\cH}$.
The feature-map construction equips $\widetilde{\mathcal H}_t^{\coo}$ with the norm
\begin{equation*}
\|g\|_{\widetilde{\mathcal H}_t^{\coo}}
=\inf\{\|f\|_{\cH}: g(z)=\langle f,r_{t,z}^{\coo}\rangle_{\cH}\ \text{for all }z\}.
\end{equation*}
Thus the objectives agree when $f$ is the minimum-norm preimage of $g$, yielding the claimed correspondence.
\end{proof}

From Propositions \ref{prop:noise augmentation non vec} and \ref{prop:noise augmentation vect}, part (b) of Proposition \ref{lem:var_targets} follows: the target $\Psi_t$ is a deterministic function of the augmented input $z_t$, equivalently of $(\Xs,\varepsilon_t)$, so its conditional variance is zero.

For part (a), using $\fX_t=e^{-t}\Xs+\sigma_t\varepsilon_t$, we obtain
\[
\operatorname{Cov}\!\left(-\frac{\varepsilon_t}{\sigma_t}\,\middle|\,\fX_t\right)
=\frac{e^{-2t}}{\sigma_t^4}\operatorname{Cov}(\Xs\mid\fX_t).
\]
Thus the target generally retains conditional randomness. Since the Gaussian likelihood is strictly positive, the conditional law of
$X_\star$ given $\vec{X}_t=x$ has the same support as $\pi_\star$, so the
covariance above vanishes exactly when that support consists of a single point. If $\Xs\sim\mathcal N(0,I_d)$, the joint Gaussian conditioning formula gives
$\operatorname{Cov}(\Xs\mid\fX_t)=\sigma_t^2 I_d$, hence
\[
\operatorname{Cov}\!\left(-\frac{\varepsilon_t}{\sigma_t}\,\middle|\,\fX_t\right)
=\frac{e^{-2t}}{1-e^{-2t}}I_d
\sim\frac{1}{2t}I_d\qquad\text{as }t\to0.
\]
This proves the stated $\mathcal O(t^{-1})$ growth (in operator norm).

\subsection{Kernel ridge regression estimates}\label{sec: KRR estimates}

This section collects the kernel ridge regression estimates that constitute the main technical ingredients in the proof of \Cref{thm: rate ST}.

\revnew{Write $\mathbb P_n=\pi_{z_t}^{\otimes n}$ for the law of the training sample $(z_t^{(1)},\ldots,z_t^{(n)})$. For each fixed $f\in L^2(\pi_{z_t})$, we choose a measurable representative,\footnote{\revnew{Recall that an element of $L^2(\pi_{z_t})$ is an equivalence class of measurable functions that agree $\pi_{z_t}$-almost everywhere; a representative is any function in this class.}} still denoted $f$, and evaluate it at the training inputs. Then $\mathcal S_{n,\lambda}f$ is a random element of $\widetilde{\mathcal H}_t$. Any other representative gives the same fitted function $\mathbb P_n$-almost surely, since the training inputs almost surely avoid the set where the two representatives differ. Consequently, the expectations considered below do not depend on this choice.}

Throughout this section we consider the kernel ridge regression operator
\begin{equation*}
\mathcal S_{n,\lambda}:L^2(\pi_{z_t})\to\revnew{L^2(\mathbb P_n;\tiH)},
\end{equation*}
defined by
\begin{equation*}
\mathcal S_{n,\lambda}f = (\widehat\Sigma_{\tik}+\lambda I)^{-1} \left( \frac1n\sum_{i=1}^n f(z^{(i)})\tik(\cdot,z^{(i)}) \right).
\end{equation*}
where $\widehat\Sigma_{\tik} = \frac1n \sum_{i=1}^n \tik(.,z^{(i)}) \otimes \tik(.,z^{(i)})$ is the empirical covariance operator.

\revnew{\paragraph{Notation.} For $g\in\tiH$, let $Jg=[g]_{\pi_{z_t}}$ denote its equivalence class in $L^2(\pi_{z_t})$. Whenever an RKHS function appears in an $L^2(\pi_{z_t})$ norm or inner product, we implicitly apply $J$; its RKHS norm always refers to the original function. We write $Jg$ explicitly when the distinction matters.}

Since the conditional Stein transport problem can be rewritten as a kernel ridge regression problem over the RKHS $\tiH$, our analysis follows the standard operator-theoretic approach for KRR. \revnew{A key additional difficulty is that $\tik$ is generally unbounded, so the bounded-kernel estimates used below require an extension.}

\revnew{To extend these bounded-kernel estimates to the conditional Stein kernel, we introduce a truncation argument.} For a threshold $B>0$, define the localized event
\[E_B=\{z_t\in\mathbb R^{2d}:\ \tik(z_t,z_t)\le B^2\}, \]
and split the covariance operator as
\begin{equation*}
\Sigma_{\tik} = \Sigma_{\le B}+\Sigma_{>B},
\end{equation*}
where
\begin{equation*}
\Sigma_{\le B}= \E\!\left[
 \tik(\cdot,z_t)\otimes\tik(\cdot,z_t)\, \mathbf 1_{E_B} (z_t)\right], \qquad \Sigma_{>B} = \E\!\left[ \tik(\cdot,z_t)\otimes\tik(\cdot,z_t)\, \mathbf{1}_{E_B^c}(z_t) \right].
\end{equation*}

We also introduce the tail quantity
\begin{equation*}
\rho_B= \E\!\left[ \tik(z_t,z_t)\mathbf 1_{E_B^c}(z_t) \right],
\end{equation*}
which measures the contribution of the unbounded part of the kernel, together with
\begin{equation*}
a_B = 1+\frac{B^2}{n\lambda}.
\end{equation*}

Finally, for any $r\in L^2(\pi_{z_t})$, define
\begin{equation*}
  \tau_B(r)
=
\E\!\left[
r(z_t)^2\mathbf 1_{E_B^c}(z_t)
\right],  
\end{equation*}
which satisfies $\tau_B(r)\to0$ as $B\to\infty$ by dominated convergence.

The next two lemmas provide error bounds respectively for RKHS targets and arbitrary $L^2(\pi_{z_t})$ targets. \revnew{The proofs adapt the expectation-based kernel ridge regression analysis in \citet[Sections~7.6.2--7.6.5]{bach2024learning}. In particular, the independent-sample and rank-one inverse argument follows Lemma~7.1 therein, attributed to \citet{mourtada2022elementary}; we add truncation and tail estimates to handle the unbounded Stein kernel.}
\begin{lemma}\label{lem:bias rkhs}
For every $g\in\tiH$,
\begin{equation}
    \E\norm{\mathcal S_{n,\lambda}g-g}_{L^2(\pi_{z_t})}^2 \le \lambda a_B^2
    \langle g, (\Sigma_{\tik}+\lambda I)^{-1}\Sigma_{\tik} g\rangle_{\tiH} +
    \rho_B\norm{g}_{\tiH}^2.
    \label{eq:5.1}
\end{equation}
In particular,
\begin{equation}
    \E\norm{\mathcal S_{n,\lambda}g-g}_{L^2(\pi_{z_t})}^2
    \le
    (\lambda a_B^2+\rho_B)\norm{g}_{\tiH}^2.
    \label{eq:5.2}
\end{equation}
\end{lemma}

\begin{proof}
For $g\in\tiH$, $\frac1n\sum_{i=1}^n g(z_t^{(i)})\tik(.,z_t^{(i)})
= \widehat\Sigma_{\tik} g$. Hence
\[
    \mathcal S_{n,\lambda}g
    = (\widehat\Sigma_{\tik} + \lambda I)^{-1}\widehat\Sigma_{\tik} g
    = (\widehat\Sigma_{\tik} + \lambda I)^{-1}((\widehat\Sigma_{\tik} + \lambda I)-\lambda I)g
    = g-\lambda (\widehat\Sigma_{\tik} + \lambda I)^{-1}g.
\]
Thus
\[
    \mathcal S_{n,\lambda}g-g
    = -\lambda (\widehat\Sigma_{\tik} + \lambda I)^{-1}g.
\]
Therefore,
\[
\begin{aligned}
    &\E\norm{\mathcal S_{n,\lambda}g-g}_{L^2(\pi_{z_t})}^2 =
    \lambda^2\E\langle g,(\widehat\Sigma_{\tik} + \lambda I)^{-1}\Sigma_{\tik} (\widehat\Sigma_{\tik} + \lambda I)^{-1}g \rangle_{\tiH} \\
    &=
    \lambda^2\E\langle g, (\widehat\Sigma_{\tik} + \lambda I)^{-1}\Sigma_{\le B}(\widehat\Sigma_{\tik} + \lambda I)^{-1}g \rangle_{\tiH}
    +
    \lambda^2\E\langle g, (\widehat\Sigma_{\tik} + \lambda I)^{-1}\Sigma_{>B}(\widehat\Sigma_{\tik} + \lambda I)^{-1}g \rangle_{\tiH}.
\end{aligned}
\]
For the bounded part, introduce an independent sample $z_t^{(n+1)}$ and set
\[
\phi_i=\tik(\cdot,z_t^{(i)}),\qquad
A=\widehat\Sigma_{\tik}+\lambda I,\qquad
C_{n+1}=\frac1n\sum_{i=1}^{n+1}\phi_i\otimes\phi_i.
\]
The normalization remains $1/n$: adding the extra sample does not change the
regularization term $n\lambda I$ in the unnormalised system. Thus
$C_{n+1}+\lambda I=A+n^{-1}\phi_{n+1}\otimes\phi_{n+1}$.
Write $R=(C_{n+1}+\lambda I)^{-1}$ and
$c=n^{-1}\langle\phi_{n+1},A^{-1}\phi_{n+1}\rangle_{\tiH}$.
The rank-one inverse identity gives
\[
A^{-1}\phi_{n+1}=(1+c)R\phi_{n+1}.
\]
On $E_B(z_t^{(n+1)})$, we have
$0\le c\le B^2/(n\lambda)$, so $1+c\le a_B$.
Denoting the bounded contribution by $Q_B$, independence of the extra sample yields
\begin{align*}
Q_B
&:=\lambda^2\E\langle g,A^{-1}\Sigma_{\le B}A^{-1}g\rangle_{\tiH}\\
&=\lambda^2\E\left[
  \langle g,A^{-1}\phi_{n+1}\rangle_{\tiH}^2
  \1_{E_B}(z_t^{(n+1)})\right]\\
&\le\lambda^2a_B^2\E\left[
  \langle g,R\phi_{n+1}\rangle_{\tiH}^2
  \1_{E_B}(z_t^{(n+1)})\right]\\
&\le\lambda^2a_B^2\E\langle g,R\phi_{n+1}\rangle_{\tiH}^2.
\end{align*}
Since $R$ is symmetric in all $n+1$ samples, exchangeability gives
\begin{align*}
\E\langle g,R\phi_{n+1}\rangle_{\tiH}^2
&=\frac1{n+1}\E\sum_{i=1}^{n+1}\langle g,R\phi_i\rangle_{\tiH}^2\\
&=\frac{n}{n+1}\E\langle g,RC_{n+1}Rg\rangle_{\tiH}.
\end{align*}
By spectral calculus,
$RC_{n+1}R\preceq\lambda^{-1}(C_{n+1}+\lambda I)^{-1}C_{n+1}$.
Writing $\kappa=(n+1)/n$ and $\Sigma=\Sigma_{\tik}$, we therefore obtain
\[
Q_B\le\frac{\lambda a_B^2}{\kappa}
\left\langle g,\left(I-\lambda\E(C_{n+1}+\lambda I)^{-1}\right)g\right\rangle_{\tiH}.
\]
Since $\E C_{n+1}=\kappa\Sigma$, Jensen's inequality for inversion gives
\[
\E(C_{n+1}+\lambda I)^{-1}\succeq(\kappa\Sigma+\lambda I)^{-1}.
\]
For completeness, this follows by applying the variational identity
$\langle u,M^{-1}u\rangle=\sup_v\{2\langle u,v\rangle-\langle v,Mv\rangle\}$
to $M=C_{n+1}+\lambda I$ and interchanging expectation and supremum in the
inequality direction, for each fixed $u\in\tiH$.
Consequently,
\begin{align*}
Q_B
&\le\frac{\lambda a_B^2}{\kappa}
\left\langle g,\left(I-\lambda(\kappa\Sigma+\lambda I)^{-1}\right)g\right\rangle_{\tiH}\\
&=\lambda a_B^2\langle g,(\kappa\Sigma+\lambda I)^{-1}\Sigma g\rangle_{\tiH}\\
&\le\lambda a_B^2\langle g,(\Sigma+\lambda I)^{-1}\Sigma g\rangle_{\tiH}.
\end{align*}
The last inequality follows by spectral calculus from
$s/(\kappa s+\lambda)\le s/(s+\lambda)$ for $s\ge0$ and $\kappa\ge1$.

For the tail part, use $\Sigma_{>B}\preceq \rho_B I$ and $(\widehat\Sigma_{\tik} + \lambda I)^{-1}\preceq \lambda^{-1}I$:
\[
\begin{aligned}
    \lambda^2\E\langle g,(\widehat\Sigma_{\tik} + \lambda I)^{-1}\Sigma_{>B}(\widehat\Sigma_{\tik} + \lambda I)^{-1}g \rangle_{\tiH}
    &\le
    \lambda^2\rho_B\E\norm{(\widehat\Sigma_{\tik} + \lambda I)^{-1}g}_{\tiH}^2 \\
    &\le
    \rho_B\norm{g}_{\tiH}^2.
\end{aligned}
\]
This proves \eqref{eq:5.1}.  Since
$0\preceq(\Sigma_{\tik}+\lambda I)^{-1}\Sigma_{\tik}\preceq I$, \eqref{eq:5.2} follows.
\end{proof}

\begin{lemma}\label{lem:bias L2}
For every $r\in L^2(\pi_{z_t})$,
\begin{equation}
\begin{aligned}\label{eq:bias l2 eq1}
    \E\norm{\mathcal S_{n,\lambda}r-r}_{L^2(\pi_{z_t})}^2
    &\le
    a_B^2\norm{r}_{L^2(\pi_{z_t})}^2
    +2\tau_B(r)
    +\frac{2\rho_B}{\lambda}\norm{r}_{L^2(\pi_{z_t})}^2.
\end{aligned}
\end{equation}
Consequently,
\begin{equation}
    \E\norm{\mathcal S_{n,\lambda}r-r}_{L^2(\pi_{z_t})}^2
    \le 3
    \left(a_B^2+\frac{\rho_B}{\lambda}\right)
    \norm{r}_{L^2(\pi_{z_t})}^2.
    \label{eq:5.5}
\end{equation}
\end{lemma}

\begin{proof}
Let $ r_i:=r(z_t^{(i)})$ and define
\begin{equation*}
G_n:=\sum_{i=1}^n\tik(.,z_t^{(i)})\otimes\tik(.,z_t^{(i)})+n\lambda I, \qquad  b_n:=\sum_{i=1}^n r_i\tik(.,z_t^{(i)}).
\end{equation*}
With this notation, we have $\mathcal S_{n,\lambda}r = G_n^{-1}b_n$. Let $z_t^{(n+1)}$ be an independent ghost point, and define also
\begin{equation*}
    \widetilde G := G_n+\tik(.,z_t^{(n+1)})\otimes\tik(.,z_t^{(n+1)}), \qquad \widetilde b := b_n+r_{n+1}\tik(.,z_t^{(n+1)}),
\end{equation*}
and $ \widetilde r := \widetilde G^{-1}\widetilde b\in\tiH$.
Equivalently, $\widetilde r$ is the KRR solution on the $n+1$ samples with regularisation parameter $n\lambda$ in the unnormalised objective:
\begin{equation}
    \widetilde r  =\arg\min_{g\in\tiH} \left\{
        \sum_{i=1}^{n+1}(g(z_t^{(i)})-r_i)^2  +n\lambda\norm{g}_{\tiH}^2 \right\}.
    \label{eq:5.6}
\end{equation}
Let
\begin{equation*}
    s:=\mathcal S_{n,\lambda}r(z_t^{(n+1)})  =\langle G_n^{-1}b_n, \tik(.,z_t^{(n+1)})\rangle_{\tiH}, \quad  c:=\langle \tik(.,z_t^{(n+1)}),G_n^{-1}\tik(.,z_t^{(n+1)})\rangle_{\tiH}.
\end{equation*}
We can show that 
\begin{equation*}
    \widetilde r(z_t^{(n+1)}) = s+\frac{c}{1+c}(r_{n+1}-s) = \frac{s+cr_{n+1}}{1+c}.
\end{equation*}
Therefore, $s-r_{n+1} = (1+c)(\widetilde r(z_t^{(n+1)})-r_{n+1})$. On the localised event $E_B(z_t^{(n+1)})$, since $G_n\succeq n\lambda I$,
\begin{equation*}
    c\le\frac{\tik(z_t^{(n+1)},z_t^{(n+1)})}{n\lambda} \le\frac{B^2}{n\lambda},
\end{equation*}
so $1+c\le a_B$. We split the population test error according to the ghost event.  First,
\begin{equation*}
\begin{aligned}
&\E\left[ (\mathcal S_{n,\lambda}r(z_t^{(n+1)})-r_{n+1})^2 \1_{E_B}(z_t^{(n+1)}) \right]  \le a_B^2
    \E\left[(\widetilde r(z_t^{(n+1)})-r_{n+1})^2\right].
\end{aligned}
\end{equation*}
By exchangeability of $z_t^{(1)},\ldots,z_t^{(n+1)}$,
\begin{equation*}
    \E\left[(\widetilde r(z_t^{(n+1)})-r_{n+1})^2\right]
    =
    \E\left[\frac1{n+1}\sum_{i=1}^{n+1}
    (\widetilde r(z_t^{(i)})-r_i)^2\right].
\end{equation*}
Testing the objective \eqref{eq:5.6} at $g=0$ gives
\[
    \sum_{i=1}^{n+1}(\widetilde r(z_t^{(i)})-r_i)^2
    +n\lambda\norm{\widetilde r}_{\tiH}^2
    \le
    \sum_{i=1}^{n+1}r_i^2.
\]
Then we have $ \E\left[(\widetilde r(z_t^{(n+1)})-r_{n+1})^2\right] \le  \norm{r}_{L^2(\pi_{z_t})}^2$,
and thus
\begin{equation}
\begin{aligned}
&\E\left[
    (\mathcal S_{n,\lambda}r(z_t^{(n+1)})-r_{n+1})^2
    \1_{E_B}(z_t^{(n+1)}) \right] \le a_B^2\norm{r}_{L^2(\pi_{z_t})}^2.
\end{aligned}
\label{eq:5.8}
\end{equation}

On the tail event $E_B^c(z_t^{(n+1)})$, use $(u-v)^2\le2u^2+2v^2$:
\[
\begin{aligned}
&\E\left[
    (\mathcal S_{n,\lambda}r(z_t^{(n+1)})-r_{n+1})^2
    \1_{E_B^c}(z_t^{(n+1)})
\right] \le
    2\tau_B(r)
    +2\E\left[
        \mathcal S_{n,\lambda}r(z_t^{(n+1)})^2
        \1_{E_B^c}(z_t^{(n+1)})
    \right].
\end{aligned}
\]
Conditioning on $z_t^{(1)},\ldots,z_t^{(n)}$ and using the tail operator bound,
\[
\begin{aligned}
&\E_{z_t^{(n+1)}}\left[
        \mathcal S_{n,\lambda}r(z_t^{(n+1)})^2
        \1_{E_B^c}(z_t^{(n+1)})
        \mid z_t^{(1)},\ldots,z_t^{(n)}
    \right] =
    \langle \mathcal S_{n,\lambda}r, \Sigma_{>B}\mathcal S_{n,\lambda}r\rangle_{\tiH}
    \le
    \rho_B\norm{\mathcal S_{n,\lambda}r}_{\tiH}^2.
\end{aligned}
\]
It remains to bound the RKHS norm of $\mathcal S_{n,\lambda}r$.  Since $\mathcal S_{n,\lambda}r$ minimises
\[
    g\mapsto
    \sum_{i=1}^n(g(z_t^{(i)})-r_i)^2+n\lambda\norm{g}_{\tiH}^2,
\]
testing against $g=0$ gives $ n\lambda\norm{\mathcal S_{n,\lambda}r}_{\tiH}^2 \le \sum_{i=1}^n r_i^2$. Thus $
    \E\norm{\mathcal S_{n,\lambda}r}_{\tiH}^2
    \le
    \frac{\norm{r}_{L^2(\pi_{z_t})}^2}{\lambda}$.
Consequently,
\begin{equation}
\begin{aligned}
&\E\left[
    (\mathcal S_{n,\lambda}r(z_t^{(n+1)})-r_{n+1})^2
    \1_{E_B^c}(z_t^{(n+1)})
\right]  \le
    2\tau_B(r)
    +\frac{2\rho_B}{\lambda}\norm{r}_{L^2(\pi_{z_t})}^2.
\end{aligned}
\label{eq:5.9}
\end{equation}
Adding \eqref{eq:5.8} and \eqref{eq:5.9} proves \Cref{eq:bias l2 eq1}.  Since $a_B\ge1$ and $\tau_B(r)\le\norm{r}_{L^2(\pi_{z_t})}^2$, \eqref{eq:5.5} follows.
\end{proof}

\subsection{Proof of \Cref{thm: rate ST}}

Recall that $\tiH = S_{\fpits} \cH^d = \{S_{\fpits} v, \ v \in \cH^d \}$ is an RKHS of kernel $\tik$ given in \Cref{prop: stein conditional rkhs}. In this section we use the notation $z_t = (\fX_t, \Xs)\in \R^{2d}$ and $\pi_{z_t}$ for the joint distribution. Here, $\Psi_t$ denotes the Stein target defined above. Let $\Psi_t = h_t + h_t^{\bot}$ be the orthogonal decomposition of $\Psi_t$ in $L^2(\pi_{z_t}) = \overline{\tiH} \overset{\bot}{\oplus} \tiH^{\bot}$.
\\

The proof is composed of four steps. We first reformulate the problem as a kernel ridge regression problem. We then decompose the excess risk into an RKHS approximation term and an orthogonal component. These two terms are bounded separately before choosing the truncation level.

\paragraph{Step 1.} By Proposition~\ref{prop:noise augmentation non vec},
\begin{equation*}
\fR_t^c(\hat v_\lambda) =\|\hat g_\lambda-\Psi_t\|_{L^2(\pi_{z_t})}^2,
\end{equation*}
where $\hat g_\lambda = \cS_{n,\lambda}\Psi_t$, and $\cS_{n,\lambda}$ denotes the kernel ridge regression operator introduced in \Cref{sec: KRR estimates}.

\paragraph{Step 2.} 
Using the orthogonal decomposition $\Psi_t=h_t+h_t^\perp$, we obtain
\begin{align}
\notag
  & \E \ \fR^c_{t}(\vsol[t]) = \E \ \|\hat{g}_\lambda - \Psi_t \|_{L^2(\pi_{z_t})}^2  \\
 & = \E \ \left\|\cS_{n,\lambda} \Psi_t - \Psi_t \right\|^2_{L^2(\pi_{z_t})} \notag
  \\
  &= \E \ \left\|\cS_{n,\lambda} h_t - h_t + \cS_{n,\lambda} h_t^{\bot} - h_t^{\bot} \right\|^2_{L^2(\pi_{z_t})}\label{eq:orthogonal1} \\
  &= \E \ \left[\left\|\cS_{n,\lambda} h_t - h_t + \cS_{n,\lambda} h_t^{\bot} \right\|^2_{L^2(\pi_{z_t})} \right]  + \left\| h_t^{\bot} \right\|^2_{L^2(\pi_{z_t})}\label{eq:orthogonal2} .
\end{align}
The passage from \eqref{eq:orthogonal1} to \eqref{eq:orthogonal2} uses
orthogonality to the $L^2(\pi_{z_t})$-closure of $\tiH$.
Indeed, almost surely both $\cS_{n,\lambda}h_t$ and
$\cS_{n,\lambda}h_t^{\bot}$ belong to $\tiH$, while
$h_t\in\overline{\tiH}$. Hence
$\cS_{n,\lambda}h_t-h_t+\cS_{n,\lambda}h_t^{\bot}$ lies in
$\overline{\tiH}$ and is orthogonal to
$h_t^{\bot}\in(\overline{\tiH})^{\bot}$.
\\

By \Cref{prop : inf of L^ST_c} we directly have that $\inf_{v \in W^{1,2}(\fpi_t)} \fR^c_{t} (v) = \| h_t^{\bot} \|_{L^2(\pi_{z_t})}^2$, so the term $\| h_t^{\bot} \|^2_{L^2(\pi_{z_t})}$ is cancelled by  $\inf_{v \in W^{1,2}(\fpi_t)} \fR^c_{t} (v)$.

\paragraph{Step 3.} We can split the remaining term in two parts 
\begin{align*}
    E \ \left[\left\|\cS_{n,\lambda} h_t - h_t + \cS_{n,\lambda} h_t^{\bot} \right\|^2_{L^2(\pi_{z_t})} \right]
  &\leq    2 \E \left[ \left\|\cS_{n,\lambda} h_t - h_t \right\|^2_{L^2(\pi_{z_t})} \right]+ 2 \E \left[ \left\|\cS_{n,\lambda} h_t^{\bot} \right\|^2_{L^2(\pi_{z_t})} \right], 
\end{align*}
using Young's inequality: $(a+b)^2 \leq 2a^2 + 2b^2$. It remains to bound separately the two terms. 
\\

Let $B>0$ be a truncation level and recall the notation introduced in \Cref{sec: KRR estimates}: $E_B=\{z_t\in\mathbb R^{2d}:\ \tik(z_t,z_t)\le B^2\}$, $\rho_B
=\E\!\left[
\tik(z_t,z_t)\mathbf 1_{E_B^c}(z_t) \right]$, $a_B=1+\frac{B^2}{n\lambda}$ and for $r\in L^2(\pi_{z_t})$, define
$\tau_B(r)=\E\!\left[r(z_t)^2\mathbf 1_{E_B^c}(z_t) \right]$.
\paragraph{Step 3.1.} We first control $\E \left[ \left\|\cS_{n,\lambda} h_t - h_t \right\|^2_{L^2(\pi_{z_t})} \right]$.  The idea is to use that since $h_t$ is in the $L^2(\pi_{z_t})$-closure of $\tiH$, for every $\varepsilon_t > 0$  we can find $g \in \tiH$ such that $\|g - h_t \|_{L^2(\pi_{z_t})} \le \varepsilon_t$. 
For any such $g \in \tiH$ define $r := h_t - g$. We can decompose
\begin{equation*}
\cS_{n,\lambda} h_t - h_t = \left(\cS_{n,\lambda} g - g \right) + \left( \cS_{n,\lambda} r - r  \right).
\end{equation*} Applying $\|u+v\|^2\le2\|u\|^2+2\|v\|^2$, followed by \Cref{lem:bias rkhs} and \Cref{lem:bias L2} to the two terms, gives
\begin{align*}
   \E \| \cS_{n,\lambda} h_t - h_t \|_{L^2(\pi_{z_t})}^2 &\le 2(\lambda a_B^2+\rho_B)\norm{g}_{\tiH}^2 + 6 \left(a_B^2+\frac{\rho_B}{\lambda}\right)
    \norm{r}_{L^2(\pi_{z_t})}^2 \\
     &\le 6 \left(a_B^2+\frac{\rho_B}{\lambda}\right) \left(\norm{h_t-g}_{L^2(\pi_{z_t})}^2 + \lambda \norm{g}_{\tiH}^2 \right).
\end{align*}
As this inequality is true for every $g \in \tiH$ we finally get 
\begin{equation*}
    \E \| \cS_{n,\lambda} h_t - h_t \|_{L^2(\pi_{z_t})}^2 \le 6\left(a_B^2+\frac{\rho_B}{\lambda}\right) \inf_{g \in \tiH} \left\{\norm{h_t-g}_{L^2(\pi_{z_t})}^2 + \lambda \norm{g}_{\tiH}^2 \right\}.
\end{equation*}

\paragraph{Step 3.2.} It remains to bound $\E \left[ \left\|\cS_{n,\lambda} h_t^{\bot} \right\|^2_{L^2(\pi_{z_t})} \right]$. The term $\cS_{n,\lambda} h_t^{\bot}$ belongs to $\tiH$ while $h_t^{\bot} \in \tiH^{\bot}$, by orthogonality we have 
\begin{align*}
   \E  \left\|\cS_{n,\lambda} h_t^{\bot} - h_t^{\bot} \right\|^2_{L^2(\pi_{z_t})}  &= \E \left[ \left\|\cS_{n,\lambda} h_t^{\bot}  \right\|^2_{L^2(\pi_{z_t})} \right]  + \left\| h_t^{\bot} \right\|^2_{L^2(\pi_{z_t})},
\end{align*}
Applying \Cref{eq:bias l2 eq1} in \Cref{lem:bias L2} to $\E  \left\|\cS_{n,\lambda} h_t^{\bot} - h_t^{\bot} \right\|^2_{L^2(\pi_{z_t})}$ we get 
\begin{align*}
   \E \left[ \left\|\cS_{n,\lambda} h_t^{\bot}  \right\|^2_{L^2(\pi_{z_t})} \right] &=  \E  \left\|\cS_{n,\lambda} h_t^{\bot} - h_t^{\bot} \right\|^2_{L^2(\pi_{z_t})} - \left\| h_t^{\bot} \right\|^2_{L^2(\pi_{z_t})} \\
   & \le a_B^2\norm{h_t^{\bot}}_{L^2(\pi_{z_t})}^2
    +2\tau_B(h_t^{\bot})
    +\frac{2\rho_B}{\lambda}\norm{h_t^{\bot}}_{L^2(\pi_{z_t})}^2 - \left\| h_t^{\bot} \right\|^2_{L^2(\pi_{z_t})} \\
    &= \left(a_B^2 - 1 + \frac{2\rho_B}{\lambda} \right) \norm{h_t^{\bot}}_{L^2(\pi_{z_t})}^2 + 2\tau_B(h_t^{\bot}),
    \\
\end{align*}
and 
\begin{equation*}
    \E \left[ \left\|\cS_{n,\lambda} h_t^{\bot}  \right\|^2_{L^2(\pi_{z_t})} \right] \le 3 \left(\left(a_B^2 - 1\right) +\frac{\rho_B}{\lambda}\right)
    \norm{h_t^{\bot}}_{L^2(\pi_{z_t})}^2 + 2\tau_B(h_t^{\bot}).
\end{equation*}
By \Cref{lemma: bound E h^T^2}, $\norm{h_t^{\bot}}_{L^2(\pi_{z_t})}^2 \le c_t = 2d \frac{(e^{-2t}+\alpha)^2}{\sigma_t^4} + \frac{e^{-2t}}{\sigma_t^2}\E[\|\Xs\|^2]$
so finally
\begin{equation*}
   \E \left[ \left\|\cS_{n,\lambda} h_t^{\bot}  \right\|^2_{L^2(\pi_{z_t})} \right] \le 3 \left(\left(a_B^2 - 1\right) +\frac{\rho_B}{\lambda}\right)
    c_t +2\tau_B(h_t^{\bot}). 
\end{equation*}

Combining all the steps we get for every $B >0$

\begin{equation}\label{eq:bound B not fixed}
\begin{aligned}
\E \left[ \fR^c_{t}(\vsol[t])
    - \inf_{v \in \dspi} \fR^c_{t}(v) \right]
&\le 12\left(a_B^2+\frac{\rho_B}{\lambda}\right)
    \inf_{g \in \tiH}
    \left\{
        \norm{h_t-g}_{L^2(\pi_{z_t})}^2
        + \lambda \norm{g}_{\tiH}^2
    \right\} \\
&\quad
    + 6\left(
        \left(a_B^2-1\right)+\frac{\rho_B}{\lambda}
    \right)c_t
    + 4\tau_B(h_t^{\bot}).
\end{aligned}
\end{equation}

\paragraph{Step 4.} It remains to choose the truncation level $B$.
By Cauchy--Schwarz,
\[
\rho_B
\le \E[\tik(z_t,z_t)^2]^{1/2}\mathbb P(E_B^c)^{1/2}.
\]
By H\"older's inequality, with $q>1$ from \Cref{asspt:h ortho L2q},
\[
\tau_B(h_t^{\bot})
\le \E\!\left[|h_t^{\bot}(z_t)|^{2q}\right]^{1/q}
       \mathbb P(E_B^c)^{(q-1)/q}
=\|h_t^{\bot}\|_{L^{2q}(\pi_{z_t})}^2
       \mathbb P(E_B^c)^{(q-1)/q}.
\]
For $0<\lambda\le e^{-1}$, choose
\[
B_\lambda^2
=\frac{12dq\kB}{\sigma_t^2(q-1)}\log(1/\lambda).
\]
Then \Cref{lem:bound-tik-zz} yields
\begin{align*}
\mathbb P(E_{B_\lambda}^c)
&\le \exp(d)\exp\!\left[
-\frac{\sigma_t^2}{3}\left(\frac{B_\lambda^2}{2d\kB}-1\right)\right]\\
&=\exp(d+\sigma_t^2/3)\lambda^{2q/(q-1)}.
\end{align*}
Moreover, the second moment estimate in \Cref{lem:bound-tik-zz} gives
\[
\E[\tik(z_t,z_t)^2]^{1/2}
\le \sqrt{8}\,d\kB
\left(1+\frac{d(d+2)}{\sigma_t^4}\right)^{1/2}<\infty.
\]
Consequently, for fixed $t>0$ and fixed problem parameters,
\[
\frac{\rho_{B_\lambda}}{\lambda}\lesssim\lambda^{1/(q-1)},
\qquad
\tau_{B_\lambda}(h_t^{\bot})\lesssim\lambda^2,
\]
where the implicit constants do not depend on $n$ or $\lambda$.
Finally,
\[
a_{B_\lambda}
=1+\frac{12dq\kB}{\sigma_t^2(q-1)}
      \frac{\log(1/\lambda)}{\lambda n}.
\]
Writing $c_{t,q}=12dq\kB/(\sigma_t^2(q-1))$, we obtain
\begin{align*}
a_{B_\lambda}^2-1
&=c_{t,q}\frac{\log(1/\lambda)}{\lambda n}
 \left(2+c_{t,q}\frac{\log(1/\lambda)}{\lambda n}\right)\\
&\lesssim\frac{\log(1/\lambda)}{\lambda n}
 \left(1+\frac{\log(1/\lambda)}{\lambda n}\right).
\end{align*}
Thus the larger constants in \Cref{lem:bound-tik-zz} leave the powers of
$n$ and $\lambda$ in the resulting bound unchanged.

Finally, by applying the above to \eqref{eq:bound B not fixed}, 
\begin{align*}
     &\E \left[ \fR^c_{t}(\vsol[t]) - \inf_{v \in \dspi} \fR^c_{t}(v) \right] \\ &\lesssim \left(\left(1 + \frac{\log(1/\lambda)}{\lambda n } \right)^2+ \lambda^{1/(q-1)} \right) \inf_{g \in \tiH} \left\{\norm{h_t-g}_{L^2(\pi_{z_t})}^2 + \lambda \norm{g}_{\tiH}^2 \right\} \\
     & + \frac{\log(1/\lambda)}{\lambda n } \left(2 + \frac{\log(1/\lambda)}{\lambda n } \right) +  \left(\lambda^{1/(q-1)} + \lambda^2\right) .
\end{align*}

\subsection{Convergence rate: Proof of \Cref{corr:convergence rate}}\label{sec:proof conv rate}

Recall that $T: L^2(\pi_{z_t}) \rightarrow L^2(\pi_{z_t})$, $u \rightarrow {\int u(z)\tik(\cdot,z)\,\dd\pi_{z_t}(z)}$ is the integral operator in $L^2(\pi_{z_t})$ associated with $\tik$. For $r > 0$, $[\tiH]^r = \text{Range}(T^r)$ so if $g \in [\tiH]^r$, there exists $u \in L^2(\pi_{z_t})$ such that $g = T^r u$.

To prove \cref{corr:convergence rate}, it remains to control the term
\begin{equation*}
A(h_t,\lambda)= \inf_{g\in\tiH} \left\{ \|h_t -\revnew{J}g\|_{L^2(\pi_{z_t})}^2 + \lambda \|g\|_{\tiH}^2 \right\}.
\end{equation*}
To this end, we assume that $h_t$ belongs to an interpolation space between
$\tiH$ and $L^2(\pi_{z_t})$.

\begin{lemma}\label{lem:bound A}
 Suppose that for $ 0<r \le \frac12$, $h_t \in [\tiH]^r$. Then
\begin{equation*}
  A(h_t,\lambda)=O(\lambda^{2r}).  
\end{equation*}
\end{lemma}

\begin{proof}

\revnew{The aim is to express the approximation error and the RKHS penalty in the same spectral coordinates, so that we can minimise one coefficient at a time. We must first account for RKHS functions that vanish $\pi_{z_t}$-almost everywhere: they do not affect the approximation error, but they can increase the RKHS penalty. Removing these components leaves the infimum unchanged and makes the spectral formula for the RKHS norm valid.

Recall the canonical map $J:\tiH\to L^2(\pi_{z_t})$, $g\mapsto[g]_{\pi_{z_t}}$. Its kernel consists of the RKHS functions that are zero $\pi_{z_t}$-almost everywhere. Decompose $g=g_1+g_0$, where $g_1\in(\ker J)^\perp$ and $g_0\in\ker J$, with orthogonality in $\tiH$. Then
\[
Jg=Jg_1,\qquad
\|g\|_{\tiH}^2=\|g_1\|_{\tiH}^2+\|g_0\|_{\tiH}^2.
\]
Thus we may restrict the infimum defining $A(h_t,\lambda)$ to $g\in(\ker J)^\perp$.

If $\operatorname{supp}(\pi_\star)=\mathbb R^d$, then, for $t>0$, $\pi_{z_t}$ has full support on $\mathbb R^{2d}$. Under Assumption~\ref{asspt:regularity of k}, the kernel $\tik$ is continuous, and hence so are all functions in $\tiH$. Consequently, $\ker J=\{0\}$, and no restriction is needed in this case. The argument above also covers target distributions without full support.

We now express both the approximation error and the RKHS penalty in spectral coordinates, which will allow us to minimise the objective coefficient by coefficient.

The integral operator satisfies $T=JJ^*$. It is self-adjoint, positive and trace-class, hence compact, since $\operatorname{tr}(T)=\E[\tik(z_t,z_t)]<\infty$. Let $(\mu_j,e_j)_j$ be its positive eigenpairs, with $(e_j)_j$ an orthonormal basis of $(\ker T)^\perp$. All sums below terminate if $T$ has finite rank.

To relate these $L^2$ coordinates to the RKHS norm, define
\[
f_j:=\frac{J^*e_j}{\sqrt{\mu_j}}.
\]
These vectors form an orthonormal basis of $(\ker J)^\perp$ in $\tiH$, and satisfy
\[
Jf_j=\frac{JJ^*e_j}{\sqrt{\mu_j}}=\sqrt{\mu_j}\,e_j.
\]
For $g\in(\ker J)^\perp$, write $g=\sum_j a_j f_j$ in this RKHS basis. Applying $J$ gives
\[
Jg=\sum_j a_j\sqrt{\mu_j}\,e_j.
\]
Thus, if $g_j:=\langle Jg,e_j\rangle_{L^2(\pi_{z_t})}$ denotes the coefficient in the $L^2$ basis, then $g_j=a_j\sqrt{\mu_j}$. Consequently,
\[
g=\sum_j\frac{g_j}{\sqrt{\mu_j}}f_j,
\qquad
\|g\|_{\tiH}^2=\sum_j a_j^2=\sum_j\frac{g_j^2}{\mu_j}.
\]
By the source assumption, there exists $u\in L^2(\pi_{z_t})$ such that $h_t=T^r u$. Hence $h_t\in(\ker T)^\perp$, so we may write $h_t=\sum_j h_j e_j$ and obtain
\[
\|h_t-Jg\|_{L^2(\pi_{z_t})}^2=\sum_j(h_j-g_j)^2.
\]
}

Therefore,
\begin{equation*}
A(h_t,\lambda) = \inf_{(g_j)} \sum_{j \ge 1} \left( (h_j-g_j)^2 +\lambda\frac{g_j^2}{\mu_j} \right).
\end{equation*}
The minimiser can be computed for each $j$ and is
$g_j=\frac{\mu_j}{\mu_j+\lambda}h_j$. By replacing $g_j$ in the previous equation we get
\begin{equation*}
A(h_t,\lambda) = \sum_{j \ge 1} \frac{\lambda}{\mu_j+\lambda}h_j^2.
\end{equation*}
Since $h_t=T^r u$, we have
$h_j=\mu_j^r u_j$ \revnew{with $u_j=\langle u,e_j\rangle_{L^2(\pi_{z_t})}$}. Hence
\begin{equation*}
A(h_t,\lambda) = \sum_{j \ge 1} \frac{\lambda\mu_j^{2r}}{\mu_j+\lambda}u_j^2.
\end{equation*}
With $0<r\le 1/2$,
$ \frac{\lambda\mu_j^{2r}}{\mu_j+\lambda} = \lambda^{2r} \frac{(\mu_j/\lambda)^{2r}}{1+\mu_j/\lambda} \le C_r\lambda^{2r}$,
where $C_r=\sup_{t\ge0} \frac{t^{2r}}{1+t}<\infty$. Therefore,
\begin{equation*}
A(h_t,\lambda) \le C_r\lambda^{2r}\|u\|_{L^2(\pi_{z_t})}^2.
\end{equation*}
This proves the result.
\end{proof}

Recalling that the bound of \Cref{thm: rate ST} is \begin{align*}
     &\E \left[ \fR^c_{t}(\vsol[t]) - \inf_{v \in \dspi} \fR^c_{t}(v) \right] \\ &\lesssim \underbrace{\left(\left(1 + \frac{\log(1/\lambda)}{\lambda n } \right)^2+ \lambda^{1/(q-1)} \right) \inf_{g \in \tiH} \left\{\norm{h_t-g}_{L^2(\pi_{z_t})}^2 + \lambda \norm{g}_{\tiH}^2 \right\}}_{=A} \\
     & + \underbrace{\frac{\log(1/\lambda)}{\lambda n } \left(2 + \frac{\log(1/\lambda)}{\lambda n } \right)}_{=B} +  \underbrace{\left(\lambda^{1/(q-1)} + \lambda^2\right)}_{=C},
\end{align*}
set $\lambda=n^{-1/2}$ and let $n\to\infty$. Then $u_n=\log(1/\lambda)/(n\lambda)=(\log n)/(2\sqrt n)\to0$. The factor multiplying $A(h_t,\lambda)$ is bounded, so \Cref{lem:bound A} gives $A=O(n^{-r})$. Also $B=u_n(2+u_n)=O((\log n)/\sqrt n)$. We can easily suppose that $q \le 2$. Indeed if \Cref{asspt:h ortho L2q} is satisfied for $q >2$ then it is also satisfied for any $\revnew{1<}q' < q$ by the inclusion of $L^{2q}(\pi_{z_t})$ in $L^{2q'}(\pi_{z_t})$. Under this hypothesis, $\lambda^{1/(q-1)} = O(\lambda)$ and so $C = O(\lambda) = O(n^{-1/2})$.

Since $(\log n)/\sqrt n=o(n^{-r})$ for $0<r<1/2$, the final rate is
\begin{equation*}
    \E \left[ \fR^c_{t}(\vsol[t]) - \inf_{v \in \dspi} \fR^c_{t}(v) \right] = O\left(\frac1{n^r}\right).
\end{equation*}

\subsection{Comparing rates of convergence with kernel score matching}\label{sec: conv rates sm}
In this section, we establish a result similar to \Cref{corr:convergence rate} for the score estimator. The two bounds give the same exponent $r$ for their respective excess risks under their respective source conditions. 
Let $\hat s_{t,\lambda}=(s_t^{1,*},\ldots,s_t^{d,*})$ collect the coordinate minimisers of \eqref{eq:sm kernel_main}.
\begin{theorem}\label{thm : SM rate} Suppose there exists $R > 0$ such that $\|k(.,x)\|_{\cH} \leq R$ for all $x \in \R^d$. Then, 
\begin{equation}
\begin{aligned}
&\E \left[ \cL^{SM}_{c}(\hat s_{t,\lambda}) - \inf_{s \in L^2(\fpi_t)} \cL^{SM}_{c}(s) \right] \\
&\quad\leq \frac{d}{\sigma_t^2} \frac{R^2}{\lambda n}\left(2+ \frac{R^2}{\lambda n}\right) \\
&\qquad+3\left(1+ \frac{R^2}{\lambda n}\right)^2 \inf_{s \in \cH^d} \left\{ \|s - s^* \|_{L^2(\fpi_t)}^2 + \lambda \|s\|_{\cH^d}^2\right\}.
\end{aligned}
\end{equation}
\end{theorem}
\begin{proof} 
\revnew{This proof follows a similar  structure and do the same decomposition as in the proof of \Cref{thm: rate ST}, but is simpler, given that the regression kernel is assumed to be bounded.}
The proof otherwise follows a similar outline to that of Stein Transport. We will therefore skip over certain details and focus only on the points that differ between the two proofs. For clarity, the step numbers correspond to those in Stein Transport. Since the kernel is bounded in Score Matching, there is no Step 4 in this proof. Unlike in \Cref{thm: rate ST}, where we integrated over the pair $z_t = (\fX_t,\Xs)$, here we will use the pair $(\fX_t,\varepsilon_t)$, which is more convenient here, and we write $\pi_{\fX_t,\varepsilon_t}$ for the coupling distribution and $\fpi_{t|\varepsilon_t}$ for the conditional distribution of $\fX_t|\varepsilon_t$.

\paragraph{Step 1.} Write $Y_t=-\varepsilon_t/\sigma_t=\nabla\log\fpits(\fX_t|\Xs)$. The denoising identity gives
$s^*(\fX_t)=\E[Y_t\mid\fX_t]=\nabla\log\fpi_t(\fX_t)$ \cite{vincent2011connection}.
Thus $Y_t-s^*(\fX_t)$ is orthogonal to every square-integrable function of $\fX_t$, and
\begin{align*}
&\E\left[\cL^{SM}_c(\hat s_{t,\lambda})-\inf_{s\in L^2(\fpi_t)}\cL^{SM}_c(s)\right] \\
&\qquad=\E\left[\|\hat s_{t,\lambda}-Y_t\|_{L^2(\pi_{\fX_t,\varepsilon_t})}^2
-\|s^*-Y_t\|_{L^2(\pi_{\fX_t,\varepsilon_t})}^2\right] \\
&\qquad=\E\|\hat s_{t,\lambda}-s^*\|_{L^2(\fpi_t)}^2.
\end{align*}

\paragraph{Step 2.} Let  $\hat{\Sigma} = \frac1n \sum_{i=1}^n k(\cdot,\fX_t^{(i)}) \otimes k(\cdot,\fX_t^{(i)})$. Define $\cT_{n,\lambda} : L^2(\pi_{\fX_t,\varepsilon_t}) \rightarrow \revnew{L^2(\mathbb P_n;L^2(\fpi_t))}$ such that for $s \in L^2(\pi_{\fX_t,\varepsilon_t})$, $\cT_{n,\lambda} s =  (\hat{\Sigma} + \lambda I)^{-1} \frac1n \sum_{i=1}^n s(\fX_t^{(i)},\varepsilon_t^{(i)}) k(.,\fX_t^{(i)})$.  The minimiser of \Cref{eq:sm kernel_main} is written
\begin{align*}
  \hat s_{t,\lambda} &= (\hat{\Sigma} + \lambda I)^{-1} \frac1n \sum_{i=1}^n \left(-\frac{\varepsilon_t^{(i)}}{\sigma_t}\right) k(.,\fX_t^{(i)}) \\
  &= (\hat{\Sigma} + \lambda I)^{-1} \frac1n \sum_{i=1}^n s^*(\fX_t^{(i)}) k(.,\fX_t^{(i)}) + (\hat{\Sigma} + \lambda I)^{-1} \frac1n \sum_{i=1}^n \delta(\fX_t^{(i)},\varepsilon_t^{(i)} )k(.,\fX_t^{(i)}) \\
  &= \cT_{n,\lambda} s^* + \cT_{n,\lambda} \delta, 
\end{align*}
where $\delta(\fX_t,\varepsilon_t) = -\varepsilon_t/\sigma_t-s^*(\fX_t)$, $\E[\delta(\fX_t,\varepsilon_t)|\fX_t] = 0 $ and $s^*$ is seen as a function in $L^2(\pi_{\fX_t,\varepsilon_t})$ that is constant in the variable $\varepsilon_t$. Then
\begin{align*}
   \E\left[ \| \hat s_{t,\lambda} - s^*\|_{L^2(\fpi_t)}^2 \right] &=    \E\left[ \|\cT_{n,\lambda} s^* - s^* + \cT_{n,\lambda} \delta \|_{L^2(\fpi_t)}^2 \right].
\end{align*}

\paragraph{Step 3.} Conditionally on the training inputs $\mathcal X=(\fX_t^{(i)})_{i=1}^n$, the term $\cT_{n,\lambda}s^*-s^*$ is deterministic and
\[
\E[\cT_{n,\lambda}\delta\mid\mathcal X]
=(\hat\Sigma+\lambda I)^{-1}\frac1n\sum_{i=1}^n
\E[\delta(\fX_t^{(i)},\varepsilon_t^{(i)})\mid\mathcal X]k(.,\fX_t^{(i)})=0.
\]
Consequently, the expected cross-term vanishes and
\begin{equation*}
\E\|\hat s_{t,\lambda}-s^*\|_{L^2(\fpi_t)}^2
=\E\|\cT_{n,\lambda}s^*-s^*\|_{L^2(\fpi_t)}^2
+\E\|\cT_{n,\lambda}\delta\|_{L^2(\fpi_t)}^2.
\end{equation*}

\paragraph{Step 3.1.} Bound on $\E\left[ \|\cT_{n,\lambda} s^* - s^* \|_{L^2(\fpi_t)}^2 \right]$. Set $a=1+R^2/(n\lambda)$. Since $k(x,x)\le R^2$, taking $B=R$ removes both tail terms. For any $s\in\cH^d$, apply \Cref{eq:bias l2 eq1} to $s^*-s$ and \Cref{lem:bias rkhs} to $s$, coordinate by coordinate. Using $\|u+v\|^2\le2\|u\|^2+2\|v\|^2$ gives
\[
\E\|\cT_{n,\lambda}s^*-s^*\|_{L^2(\fpi_t)}^2
\le2a^2\bigl(\|s-s^*\|_{L^2(\fpi_t)}^2+\lambda\|s\|_{\cH^d}^2\bigr).
\]
Taking the infimum and enlarging the numerical constant to $3$ yields
\begin{equation*}
   \E\left[ \|\cT_{n,\lambda} s^* - s^* \|_{L^2(\fpi_t)}^2 \right] \le 3 \left( 1 + \frac{R^2}{\lambda n} \right)^2  \inf_{s \in \cH^d} \left\{ \|s - s^* \|_{L^2(\fpi_t)}^2 + \lambda \|s\|_{\cH^d}^2 \right\}.
\end{equation*}
\begin{remark}
    Here we apply \Cref{lem:bias L2}  and \Cref{lem:bias rkhs} to $k$, $\cH^d$ and $\cT_{n,\lambda}$ instead of $\tik$, $\tiH$ and $\cS_{n,\lambda}$ but we can see that the proof fits this change well.
\end{remark}

\paragraph{Step 3.2} Bound on $\E\left[ \| \cT_{n,\lambda} \delta \|_{L^2(\fpi_t)}^2 \right]$. We can equivalently bound $\E\left[ \| \cT_{n,\lambda} \delta \|_{L^2(\pi_{\fX_t,\varepsilon_t})}^2 \right]$ as $ \| \cT_{n,\lambda} \delta \|_{L^2(\fpi_t)}^2  =  \| \cT_{n,\lambda} \delta \|_{L^2(\pi_{\fX_t,\varepsilon_t})}^2$. We can then prove that $\cT_{n,\lambda} \delta$ and $\delta$ are orthogonal in $L^2(\pi_{\fX_t,\varepsilon_t})$:
\begin{align*}
    \langle \cT_{n,\lambda} \delta, \delta \rangle_{L^2(\pi_{\fX_t,\varepsilon_t})} &= \E_{\fX_t} \left\langle \left(\cT_{n,\lambda} \delta\right) (\fX_t), \E \left[ \delta(\fX_t,\varepsilon_t) | \fX_t\right] \right\rangle = 0.
\end{align*}
So as in the proof of \Cref{thm: rate ST}, $ \| \cT_{n,\lambda} \delta \|_{L^2(\pi_{\fX_t,\varepsilon_t})}^2 = \| \cT_{n,\lambda} \delta - \delta\|_{L^2(\pi_{\fX_t,\varepsilon_t})}^2 - \| \delta \|_{L^2(\pi_{\fX_t,\varepsilon_t})}^2$. Applying \Cref{eq:bias l2 eq1} of \Cref{lem:bias L2}, 
\begin{align*}
     \E \left[ \| \cT_{n,\lambda} \delta \|_{L^2(\fpi_t)}^2 \right] &= \E \left[ \| \cT_{n,\lambda} \delta - \delta\|_{L^2(\pi_{\fX_t,\varepsilon_t})}^2 - \| \delta \|_{L^2(\pi_{\fX_t,\varepsilon_t})}^2 \right] \\ &\le \left(\left(1 + \frac{R^2}
{\lambda n} \right)^2 - 1 \right) \| \delta \|_{L^2(\pi_{\fX_t,\varepsilon_t})}^2 = \frac{R^2}
{\lambda n} \left(2 + \frac{R^2}
{\lambda n}\right) \| \delta \|_{L^2(\pi_{\fX_t,\varepsilon_t})}^2, \end{align*}
and $ \| \delta \|_{L^2(\pi_{\fX_t,\varepsilon_t})}^2 = \Tr \E_{\fX_t} \left[\mathrm{Var} [\frac{\varepsilon_t}{\sigma_t} | \fX_t] \right] \le \Tr \mathrm{Var} \left[\frac{\varepsilon_t}{\sigma_t} \right] = \frac{d}{\sigma_t^2}$.
This concludes the proof.
\end{proof}

\begin{corollary}\label{corr:convergence rate sm}
Suppose the assumptions of \Cref{thm : SM rate} hold. In addition suppose that $\nabla \log \fpi_t \in [\cH^d]^r$ for $0 < r < \frac12$. Then, if we choose $\lambda = \frac{1}{n^{1/2}}$,
\begin{equation*}
 \E \left[ \cL^{SM}_{c}(\hat s_{t,\lambda}) - \inf_{s \in L^2(\fpi_t)} \cL^{SM}_{c}(s) \right]=O\!\left(\frac{1}{n^r}\right).
\end{equation*}
\end{corollary}

\section{Experimental details}
\label{app:experimental details}

\subsection{Licenses} \label{sec:assets license}
The following assets were used in this work.

\begin{itemize}
    \item \texttt{NumPyro}\\
    Apache-2.0 License\\
    \url{https://github.com/pyro-ppl/numpyro.git}

    \item \texttt{ucimlrepo}\\
    MIT license\\
    \url{https://github.com/uci-ml-repo/ucimlrepo.git}
\end{itemize}

\subsection{Experimental compute resources}\label{sec: resources for computation}
The experiments were conducted on the King's College London HPC system using A100/H100 GPUs with 80 GB of allocated memory.

\subsection{Computational cost}
\label{app:computational_cost}

We discuss the computational cost of the proposed Stein transport methods, distinguishing the cost of fitting the velocity fields from the cost of generating new samples. Throughout, $n$ denotes the number of training samples, $d$ the data dimension, $m$ the number of time-discretisation steps, and $p$ the number of generated samples, following the notation of Algorithms \ref{alg:DST} and \ref{alg:VDST}.

\paragraph{Fitting cost.}
For standard Stein transport (DST and SST), this amounts to computing the $n\times n$ matrix $\Xi_t$ and solving the linear system in \eqref{eq:rkhs_linear_system}. Assuming direct dense linear algebra, assembling $\Xi_t$ requires $\mathcal{O}(n^2d)$ operations for kernels whose values and derivatives can be evaluated in $\mathcal{O}(d)$ time, while solving the system costs $\mathcal{O}(n^3)$. Over $m$ time steps, the total fitting cost is therefore $\mathcal{O}\bigl(m(n^2d+n^3)\bigr)$. For the vectorised variants (VDST and VSST), the regression problem decomposes into $d$ independent scalar problems, as described in Proposition \ref{prop: rkhs closed form sol vdst}. Each coordinate requires solving an $n\times n$ linear system. Using separate dense factorisations, the total fitting cost is $\mathcal{O}\bigl(m(n^2d+dn^3)\bigr)$, where the matrix assembly cost assumes that pairwise kernel quantities are shared across coordinates.

\paragraph{Inference latency.}
Sample generation proceeds by discretising the learned reverse dynamics over the same $m$ time steps. By the representer representation in \eqref{eq:rkhs_solution}, evaluating the velocity field at a new point requires computing kernel values and derivatives against the $n$ noised training samples. For kernels with $\mathcal{O}(d)$ evaluation cost, this requires $\mathcal{O}(nd)$ operations per generated sample and time step, for both standard and vectorised Stein transport. Consequently, generating $p$ samples has an overall cost of $\mathcal{O}(mpnd)$. As a smoke test of inference latency, we conducted a small-scale timing experiment on an Apple M5 MacBook Pro. We measured the time required to generate 32 samples for Bayesian logistic regression on the Breast Cancer dataset ($d=30$) and the Gaussian mixture experiment ($d=10$), both using $n=50$ training samples and $m=200$ time-discretisation steps. The corresponding runtimes were approximately 25 ms and 21 ms, respectively.

\subsection{Details of experiments for Gaussian Mixtures and additional results}
\label{sec:details_mog}

\paragraph{Gaussian mixture target.} 
The target distribution is $\pis := \frac{1}{4}\sum_{i=1}^{4} \mathcal{N}\!\left(\mu_{i},\, 0.5^{2} I_{10}\right)$  where the component means $\{\mu_i\}_{i=1}^4$ are drawn independently and uniformly from $[-5,5]^{10}$.

\paragraph{OU path setup.} 
In this experiment, we set $t_{799} = 8.0$, and use a uniformly spaced time grid $\{t_0,\ldots,t_{799}\}$.

\paragraph{Choice of kernel function.}
For SM, PF, DST, VDST, SST, and VSST, we employ a multi-scale inverse multiquadric (IMQ) kernel
\begin{equation}
    \label{eq:multi scaled IMQ kernel}
    k_{\mathrm{M\text{-}IMQ}}(x,y)
    =
    \frac{1}{5}\sum_{\ell=1}^{5}
    \left(1 + \frac{\|x - y\|^2}{\sigma_{\ell}^2}\right)^{-1/2}.
\end{equation}
For the KDE baseline, we use a multi-scale Gaussian kernel and sample directly from the resulting Gaussian mixture,
\begin{equation}
    \label{eq:multi scaled Gaussian kernel}
    k_{\mathrm{M\text{-}Gaussian}}(x,y)
    =
    \frac{1}{5}\sum_{\ell=1}^{5}
    \exp\left(-\frac{\|x - y\|^2}{2\sigma_{\ell}^2}\right).
\end{equation}

The bandwidths are selected adaptively for each $t \in [0,T]$ as
\[
\sigma_{\ell} = s\, q_{\alpha_{\ell}},
\quad
\alpha_{\ell} \in \{0.1, 0.25, 0.5, 0.75, 0.9\},
\quad
\ell = 1,\ldots,5,
\]
where $q_{\alpha_{\ell}}$ denotes the $\alpha_{\ell}$-quantile of the pairwise distances $\|X_t^i - X_t^j\|$ (excluding self-distances), and $s$ is a user-specified scaling factor.

\paragraph{Computation of maximum mean discrepancy (MMD).}
We evaluate the discrepancy between synthetic samples and reference samples using the maximum mean discrepancy (MMD). Given samples $X_1,\ldots,X_n$ and $Y_1,\ldots,Y_m$, and a positive definite kernel $k$, the squared MMD is defined as
\begin{equation}
    \label{eq:MMD computation}
    \mathrm{MMD}^2(X,Y)
    =
    \frac{1}{n^2}\sum_{a=1}^{n}\sum_{b=1}^{n} k(X_a, X_b)
    - \frac{2}{nm}\sum_{a=1}^{n}\sum_{b=1}^{m} k(X_a, Y_b)
    + \frac{1}{m^2}\sum_{a=1}^{m}\sum_{b=1}^{m} k(Y_a, Y_b).
\end{equation}
We report $\mathrm{MMD} = \sqrt{\mathrm{MMD}^2}$.

For all methods, MMD is computed using the multi-scale IMQ kernel in \eqref{eq:multi scaled IMQ kernel}. The scaling factor is fixed to $s=1$, and the bandwidth quantiles are determined from the pairwise distances between reference samples.

\paragraph{Grid search of hyperparameters.}
For each kernel-based method, we perform a grid search over the scaling factor and regularisation parameter,
\[
s \in \{0.5, 1.0, 1.5, 2.0, 2.5\},
\quad
\lambda \in \{10^{-1}, 10^{-2}, 10^{-3}, 10^{-4}, 10^{-5}\},
\]
for each $N_{\mathrm{train}}$.

In Figure \ref{fig:10dgm}, we compute the MMD between synthetic and reference samples for all hyperparameter configurations and report: (i) the minimum MMD over the grid for each training size; and (ii) the mean MMD over the grid with standard deviation error bars. For $N_{\mathrm{train}} = 970$, we additionally show kernel density estimates of the first five marginals using the configuration achieving the lowest MMD.

\begin{figure}[H]
    \centering
    
    \begin{subfigure}[t]{0.48\textwidth}
        \centering
        \includegraphics[width=\linewidth]{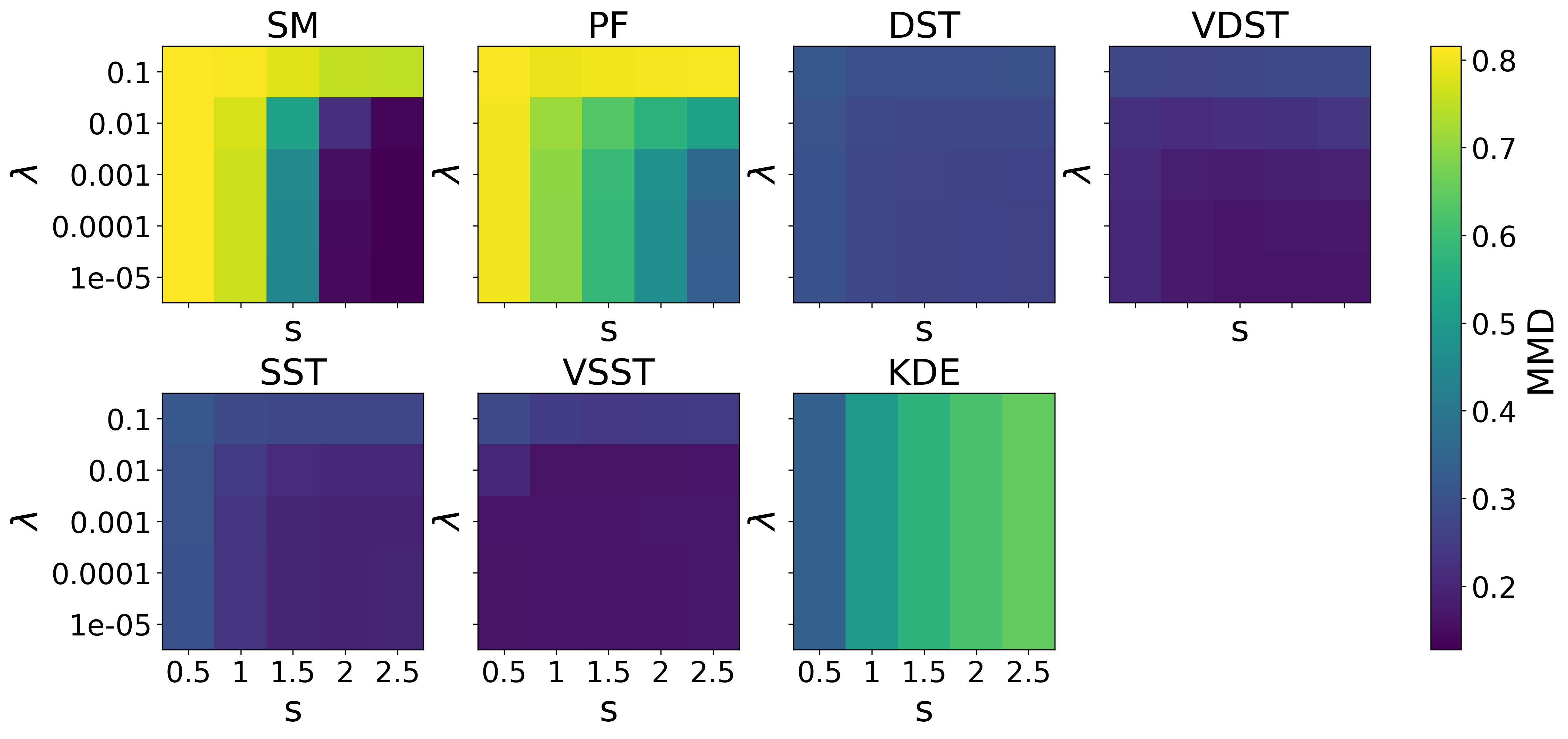}
        \caption{$N_{\mathrm{train}} = 40$}
        \label{fig:mmd_heatmap_10dgm_N_40}
    \end{subfigure}
    \hfill
    \begin{subfigure}[t]{0.48\textwidth}
        \centering
        \includegraphics[width=\linewidth]{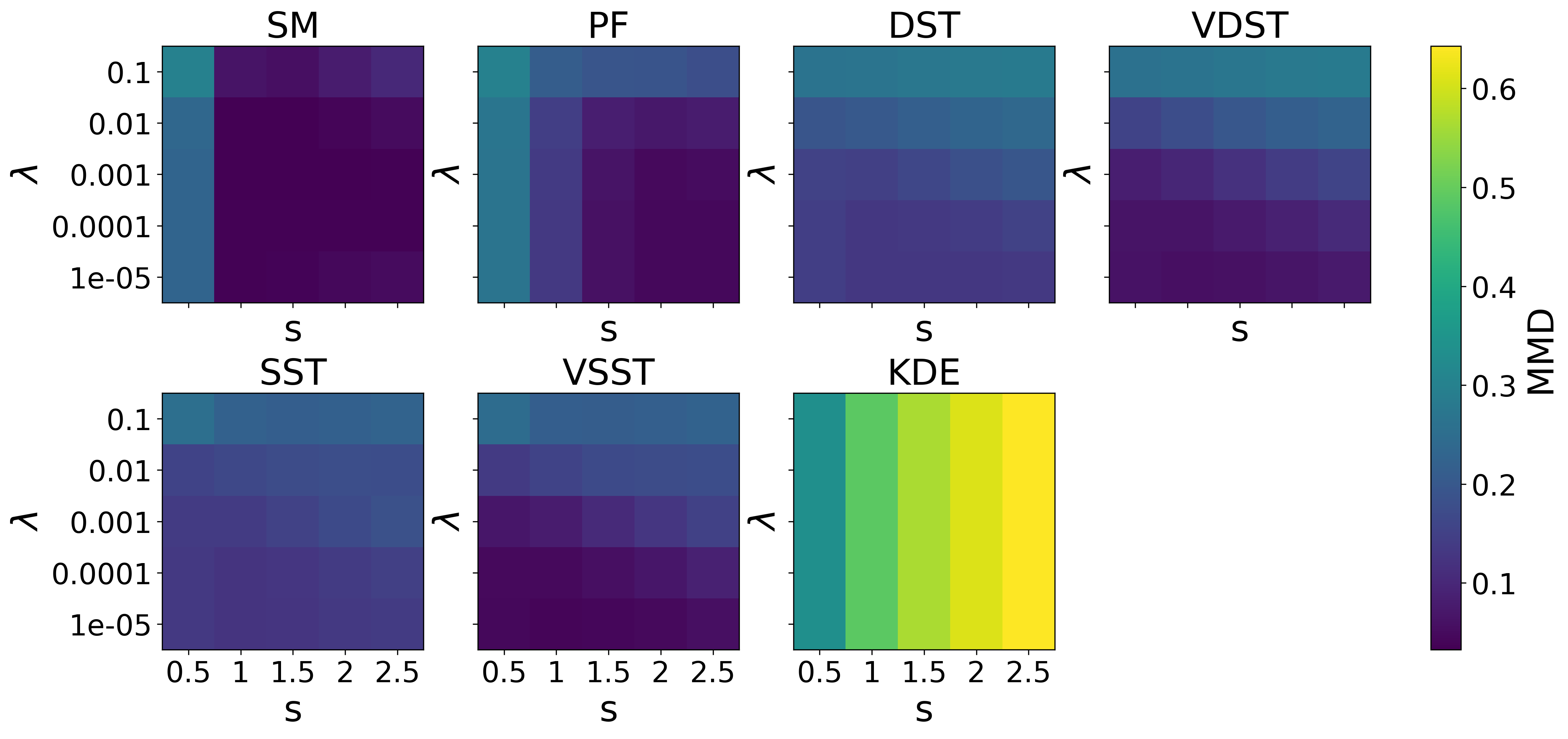}
        \caption{$N_{\mathrm{train}} = 970$}
        \label{fig:mmd_heatmap_10dgm_N_970}
    \end{subfigure}
    
    \caption{10-dimensional Gaussian Mixture. MMD values over the hyperparameter grid.}
    \label{fig:mmd_heatmap_10dgm}
\end{figure}

To illustrate hyperparameter sensitivity, Figure \ref{fig:mmd_heatmap_10dgm} shows MMD heatmaps over the parameter grid for $N_{\mathrm{train}} = 40$ and $N_{\mathrm{train}} = 970$.

\subsection{Details of experiments for posterior emulation and additional results}\label{sec:details_posterior_emulation}

\paragraph{Bayesian logistic regression setup.}
The dataset consists of input--label pairs
$\mathcal{D} := \{(u_i, w_i)\}_{i=1}^{n}$,
where $u_i \in \mathbb{R}^{d}$ denotes the covariates and $w_i \in \{0,1\}$ the binary labels. The likelihood is
\[
p(\mathcal{D} \mid x)
=
\prod_{i=1}^{n}
\sigma(u_i^{\top} x)^{\,w_i}
\bigl(1 - \sigma(u_i^{\top} x)\bigr)^{\,1 - w_i},
\]
where $\sigma(z) = (1 + e^{-z})^{-1}$ is the logistic sigmoid function.

Prior to inference, the covariates are standardised componentwise to have zero mean and unit variance,
\[
u_i
\leftarrow
\frac{u_i - \operatorname{mean}(u)}{\operatorname{std}(u)},
\qquad
i=1,\ldots,n.
\]

Posterior samples are generated using the No-U-Turn sampler (NUTS) implemented in \texttt{NumPyro}. The first $1{,}000$ iterations are discarded as burn-in, and the subsequent $2{,}000$ samples are retained as the reference dataset.

\paragraph{OU path setup.}
We set $t_{499}=8.0$ and use a uniformly spaced time grid $\{t_0,\ldots,t_{499}\}$ over $[0,8.0]$.

\paragraph{Prediction accuracy.}
Let $\mathbf{1}(A)$ denote the indicator function defined by
\[
\mathbf{1}(A)
=
\begin{cases}
1, & \text{if } A \text{ is true}, \\
0, & \text{otherwise}.
\end{cases}
\]

Given posterior samples $X_1,\ldots,X_M$, the predicted label is computed as
\[
\hat{w}_{i}
=
\mathbf{1}
\left(
\frac{1}{M}
\sum_{a=1}^{M}
\sigma(u_i^\top X_a)
>
0.5
\right).
\]

The prediction accuracy is then defined as
\[
\frac{1}{n}
\sum_{i=1}^{n}
\mathbf{1}(w_i = \hat{w}_i).
\]

\paragraph{Generation of test samples.}
The choice of kernel, MMD computation, and hyperparameter grid search follow the setup of the $10$-dimensional Gaussian mixture experiment (see Section \ref{sec:details_mog}).

In Figure \ref{fig:metric_bc}, we evaluate each method over the full hyperparameter grid and report: (i) the highest prediction accuracy and lowest MMD achieved for each training size; and (ii) the mean prediction accuracy and mean MMD over the grid, together with standard deviation error bars.

\begin{figure}[H]
    \centering
    
    \begin{subfigure}[t]{0.48\textwidth}
        \centering
        \includegraphics[width=\linewidth]{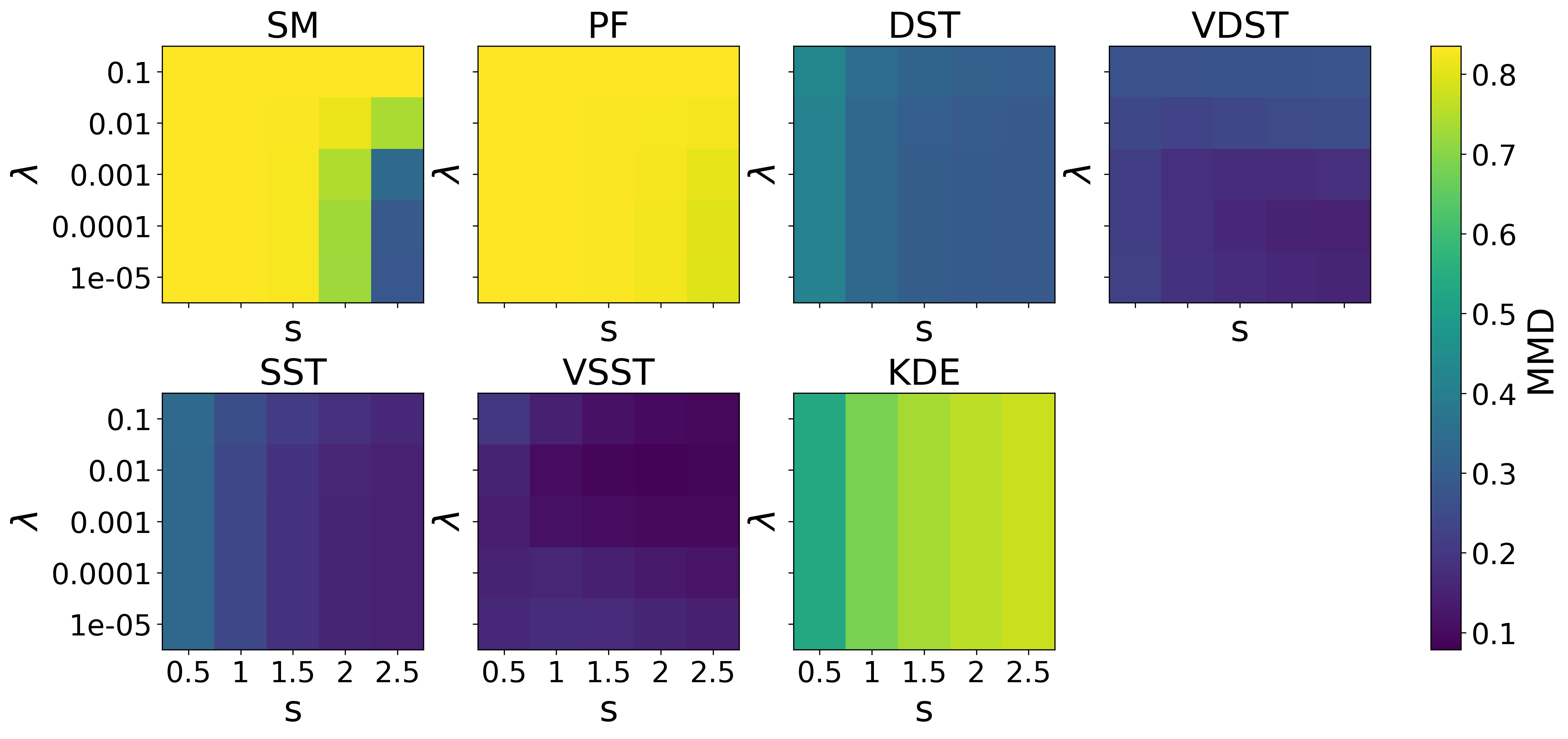}
        \caption{$N_{\mathrm{train}} = 40$}
        \label{fig:mmd_heatmap_bc_N_40}
    \end{subfigure}
    \hfill
    \begin{subfigure}[t]{0.48\textwidth}
        \centering
        \includegraphics[width=\linewidth]{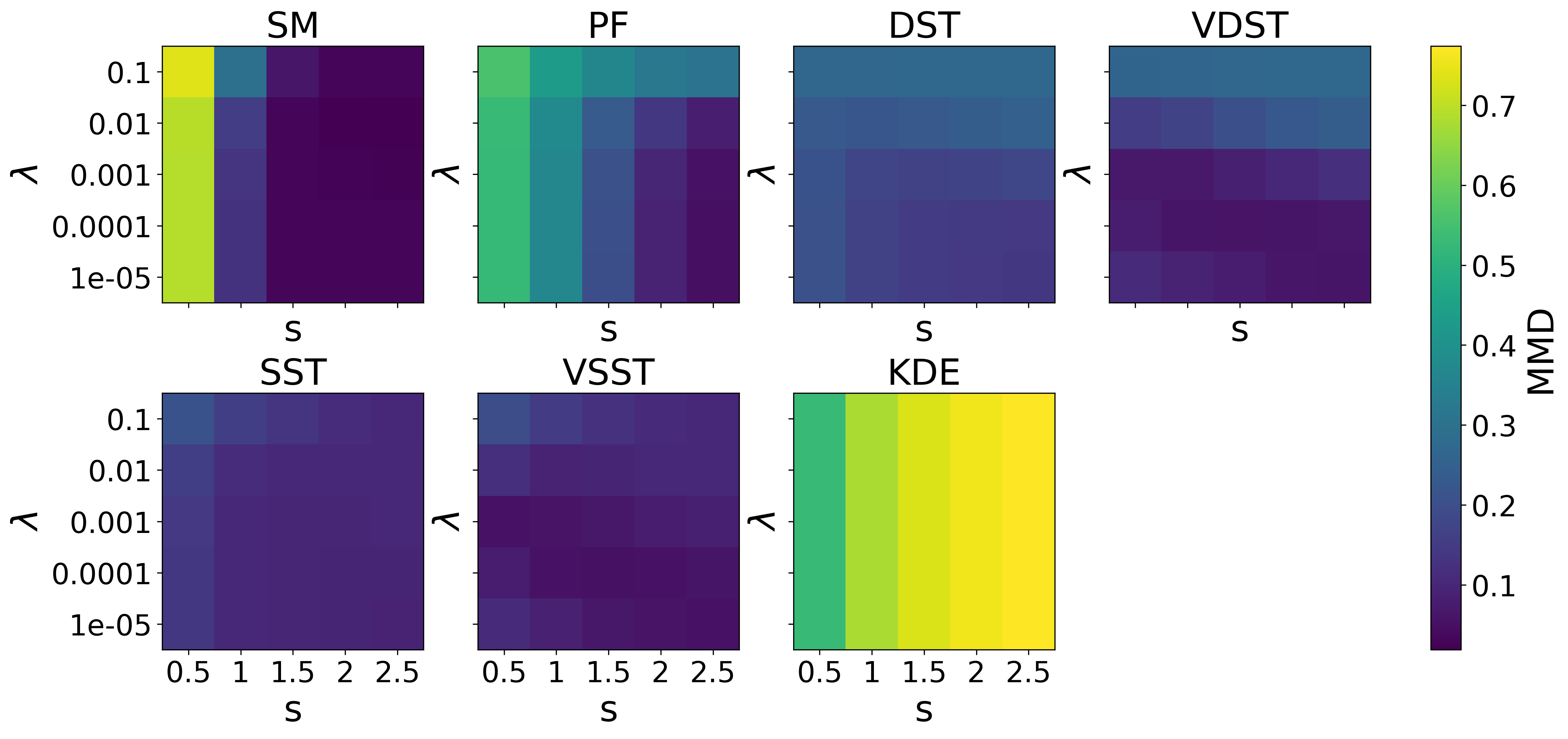}
        \caption{$N_{\mathrm{train}} = 970$}
        \label{fig:mmd_heatmap_bc_N_970}
    \end{subfigure}
    
    \caption{BLR on breast cancer data. MMD values over the hyperparameter grid.}
    \label{fig:mmd_heatmap_bc}
\end{figure}

Figure \ref{fig:mmd_heatmap_bc} shows MMD heatmaps over the parameter grid for $N_{\mathrm{train}} = 40$ and $N_{\mathrm{train}} = 970$.

\subsection{Details of experiments for Generative Data Augmentation and additional results }\label{sec:details expe data augmentation}

\paragraph{Dataset details.} The details of the four datasets are given in \Cref{tab:datasets}. Since the objective of this section is to perform data augmentation starting with small datasets, we used smaller samples from the California Housing (CAL) and Song Popularity (SON) datasets. The sample sizes used are listed in \Cref{tab:datasets}. For the Song Popularity dataset we removed a categorical feature, audio mode, as Stein transport only works on continuous features.

\begin{table}[H]
\centering
\begin{tabular}{c|c|c|c|c}
 \textbf{Dataset} & \textbf{Size} & \textbf{Features} & \textbf{Task} & \textbf{Source} \\
\hline
\textbf{YAC}  & 308 & 6 & Regression & UCI \\
\hline
\textbf{DIA}  & 442 & 10 & Regression & Scikit-learn\\
\hline
\textbf{CAL}  & 1500 & 8 & Regression & Scikit-learn\\
\hline
\textbf{SON}  & 1000 & 11 & Regression & Kaggle \\

\end{tabular}
\caption{Description of datasets}
\label{tab:datasets}
\end{table}

\paragraph{Choice and tuning of sampling methods and machine learning models.} As in~\citet{kotelnikov2023tabddpm}, we selected CTGAN and  TVAE~\citep{xu2019modeling}  as baselines because they are well-suited for small UCI tabular datasets with purely continuous features, offering greater training stability and lower overfitting risk than other architectures, and because their code is open-source.
All sampling methods have been tuned for each dataset by doing a grid search on the parameters. For VDST and SM the bandwidth scaling factor is chosen among $ s \in \{0.5,1.0,1.5,2.0,2.5,3.0\}$. The regularisation for VDST is fixed to $\lambda = 10^{-5}$ and for SM, $\lambda = 10^{-3}$. For CTGAN,
$\text{embedding\_dim} \in \{64,128\}$,
$\text{generator\_dim} \in \{(256,256),(128,128)\}$,
$\text{discriminator\_dim} \in \{(256,256),(128,128)\}$,
$\text{generator\_lr} \in \{10^{-4},2\times10^{-4}\}$,
$\text{discriminator\_lr} \in \{10^{-4},2\times10^{-4}\}$,
$\text{batch\_size} = 100$,
$\text{epochs} = 250$,
and $\text{pac} \in \{5,10\}$. For TVAE, the hyperparameters are chosen among:
$\text{embedding\_dim} \in \{32\}$,
$\text{compress\_dims} \in \{(64,32),(128,64)\}$,
$\text{decompress\_dims} \in \{(32,64),(64,128)\}$,
$\text{batch\_size} = 32$,
$\text{epochs} \in \{120,180\}$,
$\text{l2scale} \in \{5\times10^{-6},10^{-5}\}$,
and $\text{loss\_factor} \in \{1.5,2.5\}$.

The model to be trained to calculate the RMSE in the grid search is Random Forest. For all the models we use the scikit-learn default hyperparameters as done in \citet{manousakas2023usefulness}.

\paragraph{Additional details and results on generative data augmentation (first experiment).}
Following~\citet{manousakas2023usefulness}, the models we use are imported from the \texttt{sklearn} library with their default hyperparameters. For VDST and SM, the iterations are done for $t_1 = 0.01,..., t_{800} = 8.0$ with a uniform stepsize grid. Here we add the tables from the three other models, which confirm VDST performance in producing a synthetic dataset. As another measure of sampling method performance, we look at the Wasserstein distance between each synthetic training dataset and the true training dataset. We observe that in three of the four datasets, VDST has the minimum distance, while in the other dataset, SM minimizes the distance.

\begin{table}[H]
\centering

\begin{minipage}{0.48\textwidth}
\centering
\captionof{table}{RMSE Gradient Boosting}
\label{table:GB_2x2}
\resizebox{\textwidth}{!}{%
\begin{tabular}{lcccc}
\toprule
 & YAC & DIA & CAL & SON \\
\midrule
\rowcolor{rowblue}
\textbf{Real} 
& 0.81 {\scriptsize $\pm$ 0.16} 
& 60.27 {\scriptsize $\pm$ 3.58} 
& 0.42 {\scriptsize $\pm$ 0.02} 
& 15.68 {\scriptsize $\pm$ 0.92} \\
VDST  
& \textbf{3.89 {\scriptsize $\pm$ 1.09}} 
& \textbf{59.07 {\scriptsize $\pm$ 5.54}} 
& \textbf{0.44 {\scriptsize $\pm$ 0.01}} 
& 16.68 {\scriptsize $\pm$ 0.91} \\
SM   
& 4.75 {\scriptsize $\pm$ 1.55} 
& 60.11 {\scriptsize $\pm$ 3.93} 
& 0.48 {\scriptsize $\pm$ 0.03} 
& \textbf{16.26 {\scriptsize $\pm$ 0.83}} \\
CTGAN
& 17.90 {\scriptsize $\pm$ 2.65} 
& 82.57 {\scriptsize $\pm$ 8.57} 
& 0.83 {\scriptsize $\pm$ 0.07} 
& 16.81 {\scriptsize $\pm$ 0.81} \\
TVAE 
& 10.27 {\scriptsize $\pm$ 2.27} 
& 66.53 {\scriptsize $\pm$ 6.89} 
& 0.50 {\scriptsize $\pm$ 0.04} 
& 17.15 {\scriptsize $\pm$ 0.64} \\
\bottomrule
\end{tabular}}
\end{minipage}
\hfill
\begin{minipage}{0.48\textwidth}
\centering
\captionof{table}{RMSE Linear Regression}
\label{table:Linear}
\resizebox{\textwidth}{!}{%
\begin{tabular}{lcccc}
\toprule
 & YAC & DIA & CAL & SON \\
\midrule
\rowcolor{rowblue}
\textbf{Real} 
& 8.97 {\scriptsize $\pm$ 1.18} 
& 55.83 {\scriptsize $\pm$ 2.16} 
& 0.52 {\scriptsize $\pm$ 0.03} 
& 15.50 {\scriptsize $\pm$ 0.66} \\

VDST  
& \textbf{9.14 {\scriptsize $\pm$ 0.97}} 
& \textbf{57.34 {\scriptsize $\pm$ 3.23}} 
& 0.58 {\scriptsize $\pm$ 0.04} 
& \textbf{16.17 {\scriptsize $\pm$ 1.18}} \\

SM   
& 27.70 {\scriptsize $\pm$ 23.53} 
& 58.60 {\scriptsize $\pm$ 2.76} 
& \textbf{0.54 {\scriptsize $\pm$ 0.01}} 
& 16.25 {\scriptsize $\pm$ 0.34} \\

CTGAN
& 17.30 {\scriptsize $\pm$ 2.32} 
& 77.84 {\scriptsize $\pm$ 8.14} 
& 0.82 {\scriptsize $\pm$ 0.07} 
& 16.50 {\scriptsize $\pm$ 1.00} \\

TVAE 
& 10.26 {\scriptsize $\pm$ 2.33} 
& 59.83 {\scriptsize $\pm$ 3.30} 
& 0.57 {\scriptsize $\pm$ 0.04} 
& 18.01 {\scriptsize $\pm$ 1.87} \\

 \\
\bottomrule
\end{tabular}}
\end{minipage}

\begin{minipage}{0.48\textwidth}
\centering
\captionof{table}{RMSE Ridge Regression}
\label{table:Ridge_2x2}
\resizebox{\textwidth}{!}{%
\begin{tabular}{lcccc}
\toprule
 & YAC & DIA & CAL & SON \\
\midrule
\rowcolor{rowblue}
\textbf{Real} 
& 8.97 {\scriptsize $\pm$ 1.19} 
& 55.88 {\scriptsize $\pm$ 2.15} 
& 0.52 {\scriptsize $\pm$ 0.03} 
& 15.50 {\scriptsize $\pm$ 0.66} \\

VDST  
& \textbf{9.03 {\scriptsize $\pm$ 1.01}} 
& \textbf{57.32 {\scriptsize $\pm$ 3.02}}
& 0.58 {\scriptsize $\pm$ 0.04} 
& \textbf{16.16 {\scriptsize $\pm$ 1.18}} \\

SM   
& 27.70 {\scriptsize $\pm$ 23.53} 
& 58.59 {\scriptsize $\pm$ 2.76} 
& \textbf{0.54 {\scriptsize $\pm$ 0.01}} 
& 16.25 {\scriptsize $\pm$ 0.34} \\

CTGAN
& 17.29 {\scriptsize $\pm$ 2.32} 
& 77.83 {\scriptsize $\pm$ 8.13} 
& 0.82 {\scriptsize $\pm$ 0.07} 
& 16.50 {\scriptsize $\pm$ 1.00} \\

TVAE 
& 10.26 {\scriptsize $\pm$ 2.33} 
& 59.78 {\scriptsize $\pm$ 3.27} 
& 0.57 {\scriptsize $\pm$ 0.04} 
& 17.09 {\scriptsize $\pm$ 1.05} \\

 \\
\bottomrule
\end{tabular}}
\end{minipage}
\hfill
\begin{minipage}{0.48\textwidth}
\centering
\captionof{table}{Wasserstein distances}
\label{table:Wasserstein}
\resizebox{\textwidth}{!}{%
\begin{tabular}{lcccc}
\toprule
 & YAC & DIA & CAL & SON \\
\midrule
VDST  
& \textbf{11.66 {\scriptsize $\pm$ 0.14}} 
& \textbf{12.41 {\scriptsize $\pm$ 0.20}}
& 46.75 {\scriptsize $\pm$ 0.00} 
& \textbf{3.14 {\scriptsize $\pm$ 0.02}} \\

SM   
& 43.86 {\scriptsize $\pm$ 18.61} 
& 17.62 {\scriptsize $\pm$ 0.36}
& \textbf{46.74 {\scriptsize $\pm$ 0.01}} 
& 4.48 {\scriptsize $\pm$ 0.13} \\

CTGAN
& 13.79 {\scriptsize $\pm$ 1.02} 
& 20.95 {\scriptsize $\pm$ 0.43}
& 46.79 {\scriptsize $\pm$ 0.08} 
& 4.32 {\scriptsize $\pm$ 0.15} \\

TVAE 
& 12.57 {\scriptsize $\pm$ 0.32} 
& 15.25 {\scriptsize $\pm$ 0.26}
& 46.77 {\scriptsize $\pm$ 0.01} 
& 4.06 {\scriptsize $\pm$ 0.09} \\

\bottomrule
\end{tabular}}
\end{minipage}

\end{table}

\paragraph{Additional details and results on generative data augmentation (second experiment).} In this second experiment, for each dataset we took a subset of $N = 200$ samples. In contrast to the previous experiment, the train/test split is $50\%$ so the real training dataset $D_{train}$ is of size $N_{train} = 100$. Then we generated from the real training dataset, synthetic datasets of size $N_{synth} = 800$. Here iterations for VDST and SM are done from $t_1 = 0.01$ to $t_{800} = 15.0$ with constant step size between iterations. We also observe here that VDST is one of the best performing models
 but faces stiff competition from TVAE. However, it does not always outperform models trained on the real training dataset alone. For example, for the Yacht Hydrodynamics dataset, none of the synthetic datasets outperform any of the models on $D_{train}$.

\begin{figure}[H]
    \centering
    \includegraphics[width=\linewidth]{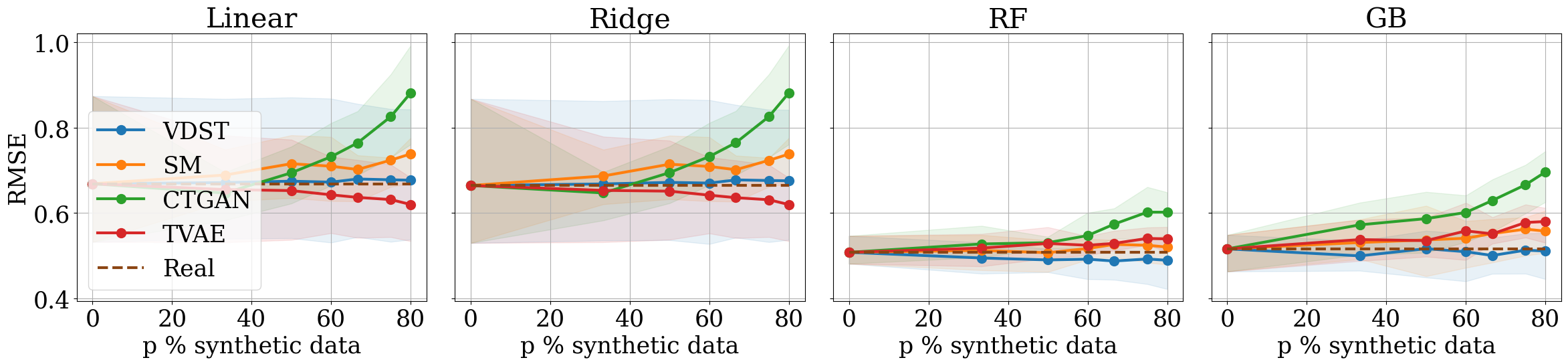}
    \caption{RMSE on (CAL) dataset.}
    \label{fig:expe2 ca}
\end{figure}

\begin{figure}[H]
    \centering
    \includegraphics[width=\linewidth]{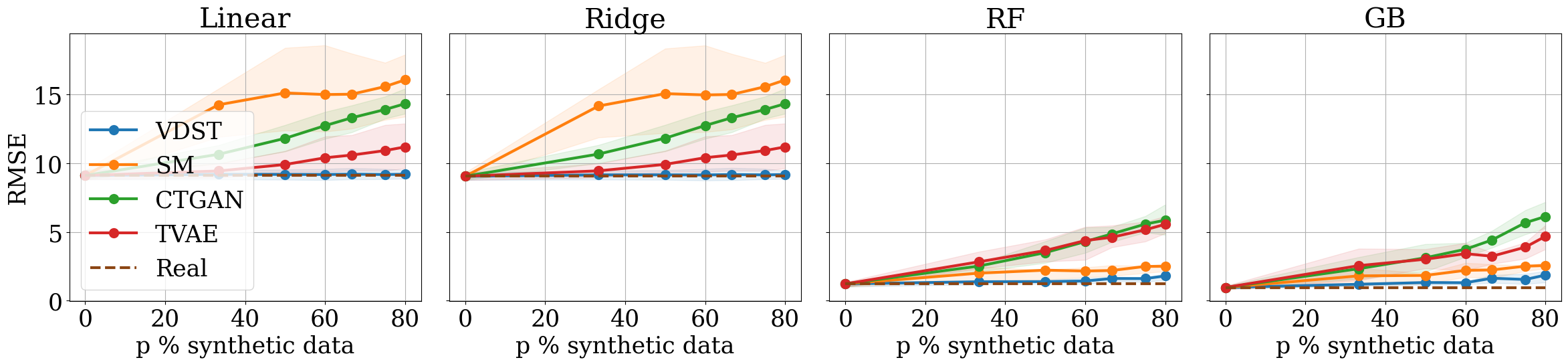}
    \caption{RMSE on (YAC) dataset.}
    \label{fig:expe2 yac}
\end{figure}

\begin{figure}[H]
    \centering
    \includegraphics[width=\linewidth]{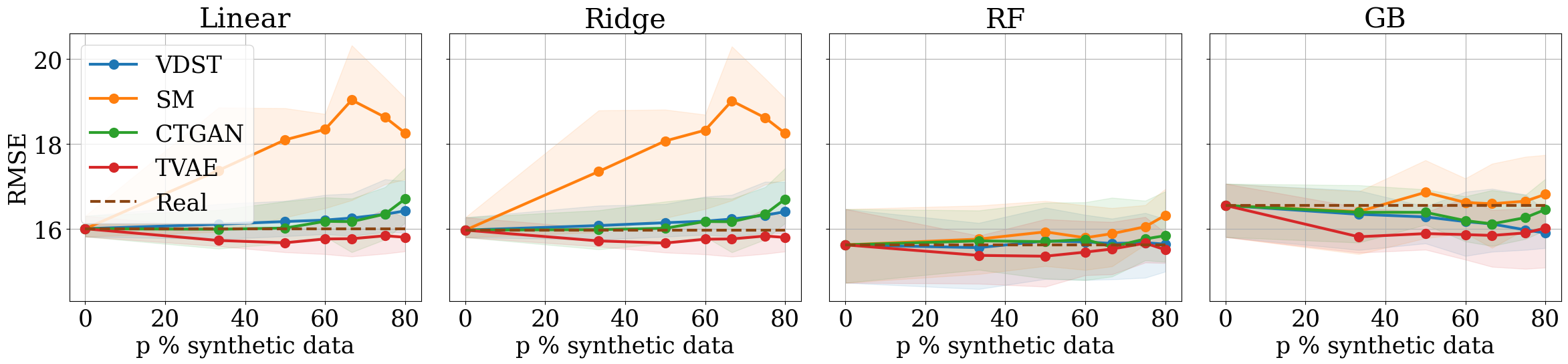}
    \caption{RMSE on (SON) dataset.}
    \label{fig:expe2 son}
\end{figure}

\newpage

\end{document}